\pdfoutput=1
\ifdefined\pdfsuppressptexinfo\pdfsuppressptexinfo=-1\fi
\documentclass{article}

\usepackage[utf8]{inputenc}
\usepackage[T1]{fontenc}
\usepackage{microtype}
\usepackage{graphicx}
\usepackage{subcaption}
\usepackage{booktabs}
\usepackage{array}
\usepackage{multirow}
\usepackage{makecell}
\usepackage{enumitem}
\usepackage{pifont}
\usepackage{needspace}
\usepackage{placeins}
\PassOptionsToPackage{hyphens}{url}
\PassOptionsToPackage{table,dvipsnames}{xcolor}

\usepackage{hyperref}

\let\SavedAddContentsLine\addcontentsline
  \usepackage[preprint]{icml2027}
  \let\addcontentsline\SavedAddContentsLine
  \makeatletter
  \renewcommand{\Notice@String}{\textit{Preprint.}}
  \makeatother

  \hypersetup{pdfsubject={Preprint}}

\makeatletter
\g@addto@macro{\UrlBreaks}{\do\_\do\-}
\makeatother
\renewcommand{\topfraction}{0.88}
\renewcommand{\bottomfraction}{0.85}
\renewcommand{\textfraction}{0.08}
\renewcommand{\floatpagefraction}{0.75}

\usepackage{amsmath}
\usepackage{amssymb}
\usepackage{mathtools}
\usepackage{amsthm}
\usepackage{bm}
\usepackage[capitalize,noabbrev]{cleveref}
\newcounter{algbox}[section]
\renewcommand{\thealgbox}{\thesection.\arabic{algbox}}
\crefname{algbox}{Algorithm}{Algorithms}
\Crefname{algbox}{Algorithm}{Algorithms}

\theoremstyle{plain}
\newtheorem{theorem}{Theorem}
\newtheorem{corollary}{Corollary}[theorem]
\newtheorem{proposition}{Proposition}[section]

\theoremstyle{definition}
\newtheorem{definition}{Definition}[section]

\theoremstyle{remark}
\newtheorem{remark}{Remark}[section]

\newcommand{\PaperTitle}{Think Long, Read Once: Reasoning Models Still Pay for the Size of Their Input}
\newcommand{\PaperRunningTitle}{Think Long, Read Once: Reasoning Models Still Pay for the Size of Their Input}

\newcommand{\PaperAuthorA}{Jiwei Fang}
\newcommand{\PaperAuthorB}{Zhirui Fang}
\newcommand{\PaperAuthorC}{Xiu Li}
\newcommand{\PaperAffilAKey}{thu}
\newcommand{\PaperAffiliationA}{Tsinghua University}
\newcommand{\PaperAffilBKey}{ntu}
\newcommand{\PaperAffiliationB}{Nanyang Technological University}
\newcommand{\PaperCorrName}{Xiu Li}
\newcommand{\PaperCorrEmail}{li.xiu@sz.tsinghua.edu.cn}
\newcommand{\PaperRepoURL}{https://github.com/Frevor/think-long-read-once}
\newcommand{\PaperProjectURL}{https://frevor.github.io/think-long-read-once/}
\newcommand{\PaperNotice}{}

\newcommand{\PaperCodeLink}{%
      \url{\PaperRepoURL}%
}

\newcommand{\seqlen}{L}
\newcommand{\ncand}{m}
\newcommand{\nnew}{N_{\mathrm{new}}}
\newcommand{\ndist}{n}
\newcommand{\nsamp}{N}
\newcommand{\nclust}{G}

\newcommand{\targetrow}{r^{*}}
\newcommand{\peakrow}{r_{\mathrm{peak}}}
\newcommand{\lsescore}{\tilde{B}}

\newcommand{\spreadratio}{\kappa}
\newcommand{\spreadhat}{\hat{\kappa}_{1\mathrm{k}}}
\newcommand{\margin}{\Delta_{\ncand}}
\newcommand{\marginlse}{\Delta_{\ncand}^{\mathrm{LSE}}}
\newcommand{\lsplit}{L_{\mathrm{split}}}

\newcommand{\qstat}{q_{\mathrm{stat}}}

\newcommand{\dq}{\Delta q}
\newcommand{\dk}{\Delta k}

\newcommand{\E}{\mathbb{E}}
\newcommand{\Prob}{\mathbb{P}}
\newcommand{\R}{\mathbb{R}}

\DeclareMathOperator{\LSE}{LSE}

\newcommand{\AUROC}{\mathrm{AUROC}}
\DeclareMathOperator{\sign}{sign}
\newcommand{\ind}{\mathbb{I}}
\newcommand{\pholm}{p_{\mathrm{Holm}}}
\newcommand{\pp}{\,\text{pp}}

\DeclareRobustCommand{\QwenFour}{\texorpdfstring{\textup{\mbox{\textsc{Qwen3-4B}}}}{Qwen3-4B}}
\DeclareRobustCommand{\QwenEight}{\texorpdfstring{\textup{\mbox{\textsc{Qwen3-8B}}}}{Qwen3-8B}}
\DeclareRobustCommand{\QwenFourteen}{\texorpdfstring{\textup{\mbox{\textsc{Qwen3-14B}}}}{Qwen3-14B}}
\DeclareRobustCommand{\QwenThirtyTwo}{\texorpdfstring{\textup{\mbox{\textsc{Qwen3-32B}}}}{Qwen3-32B}}
\DeclareRobustCommand{\Magistral}{\texorpdfstring{\textup{\mbox{\textsc{Magistral-24B}}}}{Magistral-24B}}
\DeclareRobustCommand{\LlamaEight}{\texorpdfstring{\textup{\mbox{\textsc{R1-Llama-8B}}}}{R1-Llama-8B}}
\DeclareRobustCommand{\GemmaFour}{\texorpdfstring{\textup{\mbox{\textsc{Gemma-4}}}}{Gemma-4}}

\newcommand{\ArmHigh}{\textup{\texttt{High}}}
\newcommand{\ArmPad}{\textup{\texttt{Uniform Row Padding}}}
\newcommand{\ArmRep}{\textup{\texttt{Balanced Row Repetition}}}
\newcommand{\ArmVan}{\textup{\texttt{Vanilla}}}
\newcommand{\ArmQO}{\textup{\texttt{Question-Only}}}
\newcommand{\ArmCT}{\textup{\texttt{Current-Table}}}
\newcommand{\ArmCP}{\textup{\texttt{Current-Prose}}}
\newcommand{\ArmTB}{\textup{\texttt{Trace-Before}}}
\newcommand{\ArmRF}{\textup{\texttt{ReRead-Full}}}
\newcommand{\ShortKV}{\textup{\texttt{ShortKV}}}
\newcommand{\ArmShortKV}{\textup{\texttt{ShortKV-Calib9}}}
\newcommand{\ArmUpperHalf}{\textup{\texttt{UpperHalf}}}
\newcommand{\thinktag}{\textup{\texttt{<think>}}}

\definecolor{RowHighlight}{HTML}{EDF3FA}
\definecolor{RowSummary}{HTML}{F3F4F6}
\definecolor{TraceHeaderBg}{HTML}{EDF3FA}
\definecolor{TraceFailHdr}{HTML}{EFEFF2}
\definecolor{TraceBodyBg}{HTML}{FAFAFB}
\definecolor{PassColor}{HTML}{1B7837}
\definecolor{FailColor}{HTML}{8C8C8C}

\newcommand{\yesmark}{\textcolor{PassColor}{\ding{51}}}
\newcommand{\nomark}{\textcolor{FailColor}{\ding{55}}}
\newcommand{\tblslash}{\hspace{0.9pt}\text{\textcolor{black!45}{/}}\hspace{0.9pt}}
\newcommand{\tighttimes}[1]{{\let\origtimes\times\def\times{\mathord{\origtimes}}#1}}

\IfFileExists{generated_numbers.tex}{
\newcommand{\NumFigOnePromptTok}{16{,}619}
\newcommand{\NumFigOneTargetPos}{12{,}344}

\newcommand{\NumTabOneEightBLowAcc}{100.0}
\newcommand{\NumTabOneEightBLowErr}{0.00}
\newcommand{\NumTabOneEightBHighAcc}{79.7}
\newcommand{\NumTabOneEightBHighErr}{4.78}
\newcommand{\NumTabOneEightBDropPP}{20.3}
\newcommand{\NumTabOneFourteenBLowAcc}{99.5}
\newcommand{\NumTabOneFourteenBLowErr}{0.00}
\newcommand{\NumTabOneFourteenBHighAcc}{89.1}
\newcommand{\NumTabOneFourteenBHighErr}{5.16}
\newcommand{\NumTabOneFourteenBDropPP}{10.4}
\newcommand{\NumTabOneThirtyTwoBLowAcc}{99.5}
\newcommand{\NumTabOneThirtyTwoBLowErr}{0.00}
\newcommand{\NumTabOneThirtyTwoBHighAcc}{87.0}
\newcommand{\NumTabOneThirtyTwoBHighErr}{2.54}
\newcommand{\NumTabOneThirtyTwoBDropPP}{12.5}
\newcommand{\NumTabOneMagLowAcc}{93.8}
\newcommand{\NumTabOneMagLowErr}{0.52}
\newcommand{\NumTabOneMagHighAcc}{69.8}
\newcommand{\NumTabOneMagHighErr}{9.36}
\newcommand{\NumTabOneMagDropPP}{24.0}
\newcommand{\NumIsoEightBHighAcc}{83.3}
\newcommand{\NumIsoEightBHighErr}{4.95}
\newcommand{\NumIsoEightBPadAcc}{99.0}
\newcommand{\NumIsoEightBPadErr}{0.00}
\newcommand{\NumIsoEightBRepAcc}{86.5}
\newcommand{\NumIsoEightBRepErr}{2.11}
\newcommand{\NumIsoFourteenBHighAcc}{85.4}
\newcommand{\NumIsoFourteenBHighErr}{8.57}
\newcommand{\NumIsoFourteenBPadAcc}{100.0}
\newcommand{\NumIsoFourteenBPadErr}{0.00}
\newcommand{\NumIsoFourteenBRepAcc}{95.8}
\newcommand{\NumIsoFourteenBRepErr}{2.11}
\newcommand{\NumIsoThirtyTwoBHighAcc}{85.4}
\newcommand{\NumIsoThirtyTwoBHighErr}{3.47}
\newcommand{\NumIsoThirtyTwoBPadAcc}{99.0}
\newcommand{\NumIsoThirtyTwoBPadErr}{0.53}
\newcommand{\NumIsoThirtyTwoBRepAcc}{97.9}
\newcommand{\NumIsoThirtyTwoBRepErr}{0.53}
\newcommand{\NumIsoThirtyTwoBHolmP}{0.0156}
\newcommand{\NumIsoMagHighAcc}{69.8}
\newcommand{\NumIsoMagHighErr}{9.36}
\newcommand{\NumIsoMagPadAcc}{89.6}
\newcommand{\NumIsoMagPadErr}{0.00}
\newcommand{\NumIsoMagRepAcc}{81.3}
\newcommand{\NumIsoMagRepErr}{1.06}
\newcommand{\NumTabOnePooledN}{384}
\newcommand{\NumTabOnePooledHighAcc}{81.0}
\newcommand{\NumTabOnePooledHighErr}{6.56}
\newcommand{\NumTabOnePooledPadAcc}{96.9}
\newcommand{\NumTabOnePooledPadGainPP}{15.9}
\newcommand{\NumTabOnePooledPadErr}{0.13}
\newcommand{\NumTabOnePooledPadHolmP}{\ensuremath{9.77\times 10^{-4}}}
\newcommand{\NumTabOnePooledRepAcc}{90.4}
\newcommand{\NumTabOnePooledRepUncapAcc}{97.2}
\newcommand{\NumTabOnePooledRepGainPP}{9.4}
\newcommand{\NumTabOnePooledRepErr}{1.46}
\newcommand{\NumTabOnePooledRepHolmP}{0.0029}

\newcommand{\NumBcuEightBGreedyThinkPct}{19.7}
\newcommand{\NumBcuEightBGreedyWilcP}{0.178}
\newcommand{\NumBcuEightBGreedyCoreBtRatio}{2.31}
\newcommand{\NumBcuEightBGreedyCoreBtP}{\ensuremath{9.30\times 10^{-4}}}
\newcommand{\NumBcuFourteenBThinkPct}{18.5}
\newcommand{\NumBcuEightBTsixThinkPct}{22.9}
\newcommand{\NumBcuEightBTsixWilcP}{0.0014}
\newcommand{\NumBcuThirtyTwoBThinkPct}{37.0}
\newcommand{\NumBcuMagThinkDropPct}{31.8}

\newcommand{\NumBcuEightBCoreBtRatio}{2.3}

\newcommand{\NumBcuThirtyTwoBCoreBtRatio}{3.1}
\newcommand{\NumBcuEightBCompFiveHundredPct}{15.4}
\newcommand{\NumBcuEightBCompOneKPct}{15.3}

\newcommand{\NumTailPeakMinTwoK}{4.7}
\newcommand{\NumTailPeakMaxTwoK}{11.3}

\newcommand{\NumRemNineModelPearsonR}{0.96}
\newcommand{\NumRemSixtyToOneKExtrapolR}{0.94}

\newcommand{\NumRemKappaMax}{1.070}

\newcommand{\NumRemPeakShareMax}{33.3}
\newcommand{\NumCrossTaskThirteenR}{0.805}
\newcommand{\NumPzeroBVanNegMarginK}{82}
\newcommand{\NumPzeroBVanNegMarginPct}{84.5}
\newcommand{\NumPzeroBNonVanN}{776}
\newcommand{\NumPzeroBNonVanAuroc}{0.976}
\newcommand{\NumPzeroBAllArmsAuroc}{0.970}
\newcommand{\NumPzeroBSigArmsCount}{7}

\newcommand{\NumPzeroBKonlyMwuP}{0.184}

\newcommand{\NumSecFiveVanAcc}{79.2}
\newcommand{\NumSecFiveVanErr}{6.91}
\newcommand{\NumSecFiveCtAcc}{94.5}

\newcommand{\NumSecFiveCtErr}{1.08}
\newcommand{\NumSecFiveCtRescued}{66}
\newcommand{\NumSecFiveCtHarmed}{7}
\newcommand{\NumSecFiveEightBTwoFourTCtAcc}{98.4}
\newcommand{\NumSecFiveEightBTwoFourTQoAcc}{83.9}

\newcommand{\NumSecFiveMagStepAcc}{84.4}
\newcommand{\NumSecFiveMagStepErr}{1.05}
\newcommand{\NumPzeroCSparseAcc}{84.1}
\newcommand{\NumPzeroCSparseGainPP}{4.9}
\newcommand{\NumPzeroCSparseErr}{3.90}
\newcommand{\NumPzeroCSparseRows}{4.0}
\newcommand{\NumPzeroCSparsePct}{0.35}
\newcommand{\NumPzeroCSparseRescued}{56}
\newcommand{\NumPzeroCSparseHarmed}{37}
\newcommand{\NumPzeroCSparseWilcP}{0.045}
\newcommand{\NumTabTwoN}{97}
\newcommand{\NumTabTwoG}{47}
\newcommand{\NumTabTwoNamedRows}{2.56}
\newcommand{\NumTabTwoNamedPct}{0.225}
\newcommand{\NumTabTwoNamedPctShort}{0.23}
\newcommand{\NumTabTwoVanMargin}{-1.82}
\newcommand{\NumTabTwoVanAttn}{14.3}
\newcommand{\NumTabTwoKvAcc}{86.6}

\newcommand{\NumTabTwoKvLeakFreeAcc}{89.1}
\newcommand{\NumTabTwoKvCapturePct}{94.4}
\newcommand{\NumTabTwoKvMargin}{+2.29}
\newcommand{\NumTabTwoKvAttn}{64.9}
\newcommand{\NumTabTwoLateKvAcc}{11.3}
\newcommand{\NumTabTwoLateKvMargin}{-4.61}
\newcommand{\NumTabTwoLateKvAttn}{7.2}
\newcommand{\NumTabTwoEarlyKvAcc}{23.7}
\newcommand{\NumTabTwoEarlyKvMargin}{-2.90}
\newcommand{\NumTabTwoEarlyKvAttn}{11.2}
\newcommand{\NumTabTwoEarlyKvLateKAcc}{50.5}
\newcommand{\NumTabTwoEarlyKvLateKMargin}{-0.35}
\newcommand{\NumTabTwoEarlyKvLateKAttn}{34.0}
\newcommand{\NumTabTwoKonlyAcc}{4.1}
\newcommand{\NumTabTwoKonlyMargin}{-5.07}
\newcommand{\NumTabTwoVonlyAcc}{6.2}
\newcommand{\NumTabTwoVonlyMargin}{-4.11}
\newcommand{\NumTabTwoTraceBeforeAcc}{87.6}
\newcommand{\NumTabTwoTraceBeforeMargin}{+1.45}
\newcommand{\NumTabTwoTraceBeforeAttn}{55.6}
\newcommand{\NumTabTwoTraceBeforeP}{0.625}
\newcommand{\NumTabTwoTraceBeforeMcnemarP}{1.000}
\newcommand{\NumTabTwoReReadFullAcc}{91.8}
\newcommand{\NumTabTwoReReadFullMargin}{+2.15}
\newcommand{\NumTabTwoReReadFullAttn}{65.9}
\newcommand{\NumTabTwoSplitEightB}{20}
\newcommand{\NumTabTwoSplitFourteenB}{23}
\newcommand{\NumTabTwoSplitThirtyTwoB}{45}
\newcommand{\NumTabTwoSplitMag}{18}
\newcommand{\NumTabTwoEightBKvAcc}{80.0}
\newcommand{\NumTabTwoFourteenBKvAcc}{80.0}
\newcommand{\NumTabTwoThirtyTwoBKvAcc}{90.9}
\newcommand{\NumTabTwoMagKvAcc}{96.0}
\newcommand{\NumTabTwoEightBLateKvAcc}{0.0}
\newcommand{\NumTabTwoFourteenBLateKvAcc}{0.0}
\newcommand{\NumTabTwoThirtyTwoBLateKvAcc}{45.5}
\newcommand{\NumTabTwoMagLateKvAcc}{4.0}
\newcommand{\NumTabTwoEightBEarlyKvAcc}{8.0}
\newcommand{\NumTabTwoFourteenBEarlyKvAcc}{4.0}
\newcommand{\NumTabTwoThirtyTwoBEarlyKvAcc}{63.6}
\newcommand{\NumTabTwoMagEarlyKvAcc}{24.0}
\newcommand{\NumTabTwoThirtyTwoBStaticVAcc}{9.1}
\newcommand{\NumTabTwoThirtyTwoBReversalPP}{54.5}
\newcommand{\NumTabTwoThirtyTwoBReversalP}{\ensuremath{4.88\times 10^{-4}}}
\newcommand{\NumTabTwoMagStaticVAcc}{96.0}
\newcommand{\NumTabTwoFourteenBStaticVAcc}{60.0}
\newcommand{\NumTabTwoEightBStaticVAcc}{32.0}
\newcommand{\NumTabTwoMagTraceBeforeAcc}{88.0}
\newcommand{\NumRevNamedLossPct}{67.4}
\newcommand{\NumRevMatchedLossPct}{0.75}
\newcommand{\NumEqFourTotal}{+1.87}
\newcommand{\NumEqFourPureK}{-4.15}
\newcommand{\NumEqFourPureQ}{-4.33}
\newcommand{\NumEqFourSynergy}{+10.35}

\newcommand{\NumEqFourSynergyMin}{+7.20}
\newcommand{\NumEqFourSynergyMax}{+12.34}

\newcommand{\NumEqFourMarginCrossInter}{+9.09}

\newcommand{\NumPonePooledTwentyAcc}{92.5}
\newcommand{\NumPonePooledTwentyEm}{75.9}
\newcommand{\NumPonePooledVanAcc}{57.5}
\newcommand{\NumPonePooledVanEm}{47.2}
\newcommand{\NumPonePooledDropPP}{35.0}
\newcommand{\NumPonePooledQoAcc}{74.1}
\newcommand{\NumPonePooledQoEm}{62.5}
\newcommand{\NumPonePooledCpAcc}{85.3}
\newcommand{\NumPonePooledCpEm}{70.6}
\newcommand{\NumPonePooledCpGainVanPP}{27.8}
\newcommand{\NumPonePooledCpGainQoPP}{11.3}
\newcommand{\NumPonePooledCpEmGainVanPP}{23.4}
\newcommand{\NumPonePooledCpVsQoRescued}{53}
\newcommand{\NumPonePooledCpVsQoHarmed}{17}
\newcommand{\NumPonePooledCpVsQoHolmP}{\ensuremath{1.41\times 10^{-4}}}
\newcommand{\NumPonePooledHopThreeQo}{86.9}
\newcommand{\NumPonePooledHopThreeCp}{96.6}
\newcommand{\NumPoneEightBTwentyAcc}{96.3}
\newcommand{\NumPoneEightBVanAcc}{37.5}
\newcommand{\NumPoneEightBQoAcc}{65.0}
\newcommand{\NumPoneEightBCpAcc}{91.3}
\newcommand{\NumPoneFourteenBTwentyAcc}{96.3}
\newcommand{\NumPoneFourteenBVanAcc}{58.8}
\newcommand{\NumPoneFourteenBQoAcc}{88.8}
\newcommand{\NumPoneFourteenBCpAcc}{96.3}
\newcommand{\NumPoneThirtyTwoBTwentyAcc}{95.0}
\newcommand{\NumPoneThirtyTwoBVanAcc}{72.5}
\newcommand{\NumPoneThirtyTwoBQoAcc}{88.8}
\newcommand{\NumPoneThirtyTwoBCpAcc}{91.3}
\newcommand{\NumPoneMagTwentyAcc}{82.5}
\newcommand{\NumPoneMagVanAcc}{61.3}
\newcommand{\NumPoneMagQoAcc}{53.8}
\newcommand{\NumPoneMagCpAcc}{62.5}
\newcommand{\NumPoneMagNonThreeFVanAcc}{63.0}
\newcommand{\NumPoneMagNonThreeFCpAcc}{77.8}
\newcommand{\NumPoneMagThreeFCollapseAcc}{30.8}
\newcommand{\NumPoneBcuPooledPct}{52.5}
\newcommand{\NumPoneBcuUncondPct}{93.6}
\newcommand{\NumPoneBcuQwenThreePct}{71.1}
\newcommand{\NumPoneBcuEightBPct}{63.0}
\newcommand{\NumPoneBcuFourteenBPct}{64.7}
\newcommand{\NumPoneBcuThirtyTwoBPct}{83.3}

\newcommand{\NumPoneBcuMagSignedPct}{-2.5}
\newcommand{\NumPoneEightBQoTflops}{945.6}
\newcommand{\NumPoneEightBQoOverVanX}{1.93}
\newcommand{\NumPoneFourteenBQoTflops}{1{,}612.6}
\newcommand{\NumPoneFourteenBQoOverVanX}{1.92}
\newcommand{\NumPoneThirtyTwoBQoTflops}{3{,}885.2}
\newcommand{\NumPoneThirtyTwoBQoOverVanX}{1.93}
\newcommand{\NumPoneMagQoTflops}{2{,}332.8}
\newcommand{\NumPoneMagQoOverVanX}{1.98}
\newcommand{\NumPonePooledVanTflops}{1{,}129.5}
\newcommand{\NumPonePooledQoTflops}{2{,}194.1}
\newcommand{\NumPonePooledQoOverVanX}{1.94}
\newcommand{\NumPonePooledCpTflops}{7{,}698.0}
\newcommand{\NumPonePooledCpOverQoX}{3.51}
\newcommand{\NumMusiqueHopThreeVanRec}{65.0}
\newcommand{\NumMusiqueHopThreeQoRec}{75.8}
\newcommand{\NumMusiqueHopThreeCtRec}{84.2}
\newcommand{\NumMusiqueHopThreeCtVsVanPP}{19.2}
\newcommand{\NumMusiqueHopThreeCtVsVanObuchP}{0.0016}
\newcommand{\NumMusiqueHopThreeCtVsQoPP}{8.3}
\newcommand{\NumMusiqueHopThreeCtVsQoMcNemarP}{0.041}
\newcommand{\NumMusiqueHopThreeCtVsQoObuchP}{0.068}
\newcommand{\NumMusiqueEmCt}{41.7}
\newcommand{\NumMusiqueEmQo}{40.8}

\newcommand{\NumPtwoACalibNineRecallPct}{95.9}

\newcommand{\NumPtwoACalibNineRepairPct}{82.5}

\newcommand{\NumPtwoACalibNineCapturePct}{95.2}
\newcommand{\NumPtwoAUpperHalfRepairPct}{48.5}
\newcommand{\NumPtwoACalibVsUpperPP}{34.0}
\newcommand{\NumPtwoABufMinTok}{591}
\newcommand{\NumPtwoABufMaxTok}{808}
\newcommand{\NumPtwoACompMinX}{23.9}
\newcommand{\NumPtwoACompMaxX}{37.3}
\newcommand{\NumPtwoBOnlineAcc}{83.1}
\newcommand{\NumPtwoBOnlineGainPP}{3.9}
\newcommand{\NumPtwoBOnlineWilcP}{0.0654}
\newcommand{\NumPtwoBOnlineObuchP}{0.0469}
\newcommand{\NumPtwoBOnlineErr}{3.57}
\newcommand{\NumPtwoBOnlineErrSwapP}{0.0049}
\newcommand{\NumPtwoBVanCapPct}{8.59}
\newcommand{\NumPtwoBOnlineCapPct}{4.17}

\newcommand{\NumPtwoBMeanEvents}{7.55}
\newcommand{\NumPtwoBCumSlotsPct}{5.48}
\newcommand{\NumPtwoBRescued}{51}
\newcommand{\NumPtwoBHarmed}{36}
\newcommand{\NumPtwoBEightBTotalTflops}{484.3}
\newcommand{\NumPtwoBEightBReencTflops}{73.5}
\newcommand{\NumPtwoBEightBReplayTflops}{77.2}
\newcommand{\NumPtwoBEightBVanTflops}{332.9}
\newcommand{\NumPtwoBEightBFullCtTflops}{1{,}497.4}
\newcommand{\NumPtwoBCheaperThanFullX}{3.1}

\newcommand{\NumPtwoBSameLenMinX}{1.19}
\newcommand{\NumPtwoBSameLenMaxX}{1.49}
\newcommand{\NumMajBlindTotal}{7}
\newcommand{\NumMajBlindCtCured}{6}
\newcommand{\NumMajBlindShortKvCured}{5}
\newcommand{\NumMajFourAcc}{87.50}
\newcommand{\NumMajFourTflops}{390.6}
\newcommand{\NumMajFourLinearTflops}{393.2}
\newcommand{\NumMajEightAcc}{88.54}
\newcommand{\NumMajEightTflops}{477.9}
\newcommand{\NumMajEightLinearTflops}{479.9}
\newcommand{\NumMajSixteenAcc}{88.54}
\newcommand{\NumMajSixteenTflops}{653.4}

\newcommand{\NumBOneSpanOneAcc}{3.1}
\newcommand{\NumBOneSpanOneK}{3}
\newcommand{\NumBOneSpanOneMargin}{-5.47}
\newcommand{\NumBOneSpanOneAttn}{2.1}
\newcommand{\NumBOneSpanEightAcc}{18.6}
\newcommand{\NumBOneSpanEightK}{18}
\newcommand{\NumBOneSpanEightMargin}{-3.75}
\newcommand{\NumBOneSpanEightAttn}{8.0}
\newcommand{\NumBOneSpanSixteenAcc}{19.6}
\newcommand{\NumBOneSpanSixteenK}{19}
\newcommand{\NumBOneSpanSixteenMargin}{-3.14}
\newcommand{\NumBOneSpanSixteenAttn}{10.6}
\newcommand{\NumBOneSpanThirtyTwoAcc}{28.9}
\newcommand{\NumBOneSpanThirtyTwoK}{28}
\newcommand{\NumBOneSpanThirtyTwoMargin}{-2.50}
\newcommand{\NumBOneSpanThirtyTwoAttn}{15.8}
\newcommand{\NumBOneSpanSixtyFourAcc}{50.5}
\newcommand{\NumBOneSpanSixtyFourK}{49}
\newcommand{\NumBOneSpanSixtyFourMargin}{-0.55}
\newcommand{\NumBOneSpanSixtyFourAttn}{34.7}
\newcommand{\NumBOneRrSpanOneAcc}{6.2}
\newcommand{\NumBOneRrSpanOneK}{6}
\newcommand{\NumBOneRrSpanOneMargin}{-4.66}
\newcommand{\NumBOneRrSpanOneAttn}{2.5}
\newcommand{\NumBOneRrSpanThirtyTwoAcc}{48.5}
\newcommand{\NumBOneRrSpanThirtyTwoK}{47}
\newcommand{\NumBOneRrSpanThirtyTwoMargin}{-1.25}
\newcommand{\NumBOneRrSpanThirtyTwoAttn}{23.6}
\newcommand{\NumBOneKvFullAcc}{86.6}
\newcommand{\NumBOneKvFullK}{84}
\newcommand{\NumBOneKvFullMargin}{+2.28}
\newcommand{\NumBOneKvFullAttn}{64.8}
\newcommand{\NumBOneRrFullAcc}{90.7}
\newcommand{\NumBOneRrFullK}{88}
\newcommand{\NumBOneRrFullMargin}{+2.15}
\newcommand{\NumBOneRrFullAttn}{65.9}
\newcommand{\NumBOneSpanOneDirSyn}{+0.35}
\newcommand{\NumBOneSpanOneRepSyn}{+10.00}
\newcommand{\NumBOneSpanOneDirShare}{3.4}
\newcommand{\NumBOneSpanOneRepShare}{96.6}
\newcommand{\NumBOneSpanEightDirSyn}{+2.41}
\newcommand{\NumBOneSpanEightRepSyn}{+7.94}
\newcommand{\NumBOneSpanSixteenDirSyn}{+3.13}
\newcommand{\NumBOneSpanSixteenRepSyn}{+7.21}
\newcommand{\NumBOneSpanThirtyTwoDirSyn}{+3.88}
\newcommand{\NumBOneSpanThirtyTwoRepSyn}{+6.47}
\newcommand{\NumBOneSpanSixtyFourDirSyn}{+6.29}
\newcommand{\NumBOneSpanSixtyFourRepSyn}{+4.06}
\newcommand{\NumBOneSpanSixtyFourDirShare}{60.8}
\newcommand{\NumBOneFullSyn}{+10.35}
\newcommand{\NumBOneMaxFiveTermErr}{\ensuremath{1.14\times 10^{-5}}}
\newcommand{\NumBOneSpanSixtyFourSavedPct}{84.3}
\newcommand{\NumBOneSpanSixtyFourRedX}{6.3}
\newcommand{\NumBOneEightBSpanSixtyFourAcc}{32.0}
\newcommand{\NumBOneEightBSpanSixtyFourSavedPct}{90.7}
\newcommand{\NumBOneFourteenBSpanSixtyFourAcc}{32.0}
\newcommand{\NumBOneFourteenBSpanSixtyFourSavedPct}{88.0}
\newcommand{\NumBOneThirtyTwoBSpanSixtyFourAcc}{45.5}
\newcommand{\NumBOneThirtyTwoBSpanSixtyFourSavedPct}{84.9}
\newcommand{\NumBOneThirtyTwoBRrFullAcc}{95.5}
\newcommand{\NumBOneMagSpanOneAcc}{12.0}
\newcommand{\NumBOneMagSpanSixtyFourAcc}{92.0}
\newcommand{\NumBOneMagSpanSixtyFourSavedPct}{69.5}

\newcommand{\NumBTwoPooledN}{52}
\newcommand{\NumBTwoEightBN}{29}
\newcommand{\NumBTwoFourteenBN}{23}
\newcommand{\NumBTwoMentionedParaPct}{6.6}
\newcommand{\NumBTwoMentionedTokPct}{6.9}
\newcommand{\NumBTwoShortKvParaPct}{5.6}
\newcommand{\NumBTwoShortKvTokPct}{6.6}
\newcommand{\NumBTwoShortKvBufTok}{688}
\newcommand{\NumBTwoPoolCalibROne}{19.2}
\newcommand{\NumBTwoPoolCalibRThree}{44.2}
\newcommand{\NumBTwoPoolCalibRFive}{51.9}
\newcommand{\NumBTwoPoolCalibRTen}{63.5}
\newcommand{\NumBTwoPoolUhRThree}{7.7}
\newcommand{\NumBTwoPoolUhRFive}{32.7}
\newcommand{\NumBTwoPoolWOneRThree}{3.8}
\newcommand{\NumBTwoPoolCalibVsUhRThreeX}{5.75}
\newcommand{\NumBTwoPoolCalibVsUhRThreeShortX}{5.8}
\newcommand{\NumBTwoPoolKOnlyHopRep}{21.2}
\newcommand{\NumBTwoPoolVOnlyHopRep}{23.1}
\newcommand{\NumBTwoPoolSparseKvHopRep}{32.7}
\newcommand{\NumBTwoPoolSparseKvK}{17}
\newcommand{\NumBTwoPoolShortKvHopRep}{26.9}
\newcommand{\NumBTwoPoolShortKvK}{14}
\newcommand{\NumBTwoPoolUhShortKvHopRep}{11.5}
\newcommand{\NumBTwoPoolUhShortKvK}{6}
\newcommand{\NumBTwoPoolReReadHopRep}{51.9}
\newcommand{\NumBTwoPoolReReadK}{27}
\newcommand{\NumBTwoPoolSparseCapturePct}{63.0}
\newcommand{\NumBTwoPoolShortKvVsUhX}{2.3}
\newcommand{\NumBTwoPoolRollbackN}{27}
\newcommand{\NumBTwoPoolRollbackMentPct}{66.7}
\newcommand{\NumBTwoPoolRollbackRandPct}{14.8}
\newcommand{\NumBTwoPoolRollbackRatioX}{4.50}
\newcommand{\NumBTwoEightBRollbackMentPct}{60.0}
\newcommand{\NumBTwoEightBRollbackRandPct}{15.6}
\newcommand{\NumBTwoFourteenBRollbackMentPct}{75.0}
\newcommand{\NumBTwoFourteenBRollbackRandPct}{13.9}
\newcommand{\NumBTwoPoolSparseSyn}{+2.23}
\newcommand{\NumBTwoPoolSparseTot}{+1.43}
\newcommand{\NumBTwoPoolShortKvSyn}{+2.19}
\newcommand{\NumBTwoPoolShortKvTot}{+0.92}

\newcommand{\NumBThreeEightBAcc}{66.3}
\newcommand{\NumBThreeEightBEm}{55.0}
\newcommand{\NumBThreeEightBFOne}{67.7}
\newcommand{\NumBThreeEightBHopThree}{70.0}
\newcommand{\NumBThreeEightBCap}{13.8}
\newcommand{\NumBThreeEightBEvents}{9.07}
\newcommand{\NumBThreeEightBTflops}{4{,}872.5}
\newcommand{\NumBThreeEightBOverCpX}{1.56}

\newcommand{\NumBThreeEightBVsQoDeltaPP}{+1.25}
\newcommand{\NumBThreeEightBCpVsIsoDeltaPP}{25.0}
\newcommand{\NumBThreeEightBCpVsIsoP}{\ensuremath{1.91\times 10^{-6}}}
\newcommand{\NumBThreeEightBCpVsIsoUncapDeltaPP}{15.9}
\newcommand{\NumBThreeEightBCpVsIsoUncapP}{\ensuremath{9.77\times 10^{-4}}}
\newcommand{\NumBThreeFourteenBAcc}{86.3}
\newcommand{\NumBThreeFourteenBEm}{72.5}
\newcommand{\NumBThreeFourteenBFOne}{86.0}
\newcommand{\NumBThreeFourteenBHopThree}{88.8}
\newcommand{\NumBThreeFourteenBCap}{2.5}
\newcommand{\NumBThreeFourteenBEvents}{5.31}
\newcommand{\NumBThreeFourteenBTflops}{5{,}185.3}
\newcommand{\NumBThreeFourteenBOverCpX}{1.37}

\newcommand{\NumBThreeFourteenBVsQoDeltaPP}{-2.50}
\newcommand{\NumBThreeFourteenBCpVsIsoDeltaPP}{10.0}
\newcommand{\NumBThreeFourteenBCpVsIsoP}{0.0386}

}{}

\icmltitlerunning{\PaperRunningTitle}

\begin{document}

\twocolumn[
  \icmltitle{\PaperTitle}

  \icmlsetsymbol{equal}{*}

  \begin{icmlauthorlist}
    \icmlauthor{\PaperAuthorA}{\PaperAffilAKey}
    \icmlauthor{\PaperAuthorB}{\PaperAffilBKey}
    \icmlauthor{\PaperAuthorC}{\PaperAffilAKey}
  \end{icmlauthorlist}

  \icmlaffiliation{\PaperAffilAKey}{\PaperAffiliationA}
  \icmlaffiliation{\PaperAffilBKey}{\PaperAffiliationB}
  \icmlcorrespondingauthor{\PaperCorrName}{\PaperCorrEmail}

  \icmlkeywords{Reasoning Models, Long Context, KV Cache, Softmax Dilution, Mechanistic Interpretability}

      \vskip 0.08in
    {\centering\small
      \href{\PaperRepoURL}{\raisebox{-0.18ex}{\includegraphics[height=1.55ex]{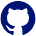}}\hspace{0.28em}Code}%
      \qquad
      \href{\PaperProjectURL}{\raisebox{-0.18ex}{\includegraphics[height=1.55ex]{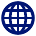}}\hspace{0.28em}Project Page}\par}
    \vskip 0.25in
]

\printAffiliationsAndNotice{\PaperNotice}

\begin{abstract}
Reasoning models spend substantial compute on long chains of thought yet freeze their input key-value cache after prefill, reading the prompt only once.
Across four reasoning models, adding candidate facts cuts multi-hop accuracy by $\NumTabOneFourteenBDropPP$--$\NumTabOneMagDropPP$ percentage points.
Controls matching length and target position recover $\NumTabOnePooledRepGainPP$--$\NumTabOnePooledPadGainPP$ points of pooled accuracy, showing the drop comes from candidate count rather than length.
Attention attribution and a Gaussian scaling law trace this decay to cumulative background dilution from many ordinary distractors outweighing the worst rival; once a distractor leads, uniform sharpening provably fails.
Refreshing all-layer keys and values on just the $\NumTabTwoNamedPctShort\%$ of rows mentioned mid-trace realigns queries and keys across layers and repairs $\NumTabTwoKvAcc\%$ of misreads at zero cache growth, versus only $\NumBOneSpanOneAcc\%$ for in-place overwrites without suffix replay.
Frozen-cache dilution and stateful refresh extend to Wikipedia prose; on non-templated \textsc{MuSiQue}, frozen retrieval heads route sparse paragraph repair without entity matching.
A training-free online probe shows that trigger lag and replay cost cap external patching, motivating native in-loop refresh during decoding.

\end{abstract}

\section{Introduction}
\label{sec:intro}

\begin{figure*}[t]
\centering
\IfFileExists{figures/fig1.pdf}{%
  \includegraphics[width=\textwidth]{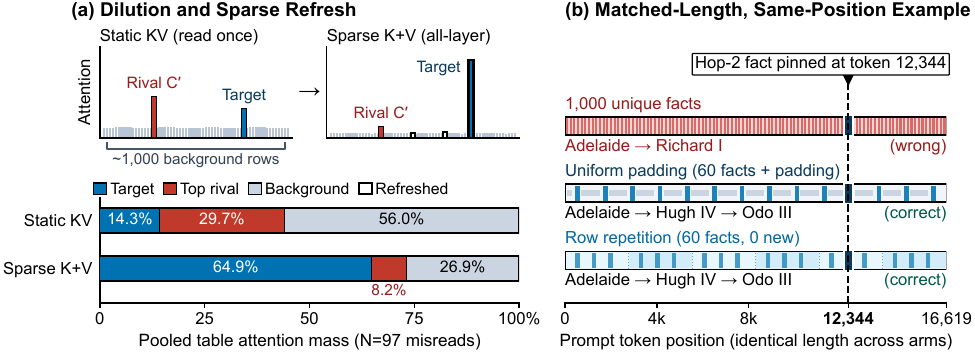}%
}{%
  \fbox{\parbox{0.96\textwidth}{\centering\vspace{2.4em}\textit{[Missing \texttt{figures/fig1.pdf}]}\vspace{2.4em}}}%
}
\caption{\textbf{The \emph{Think Long, Read Once} bottleneck and matched-length example.}
\textbf{(a)}~Attention schematic with refreshed rows outlined, and pooled nine-head, table-normalized mass on $\nsamp{=}\NumTabTwoN$ misreads across four models (\cref{sec:kv_channel}).
\textbf{(b)}~Equal-length \QwenFourteen{} case at $\NumFigOnePromptTok$ tokens, hop~2 at $\NumFigOneTargetPos$: both $60$-fact controls recover \emph{Odo III}, while the $1{,}000$-fact input fails.}
\label{fig:overview}
\end{figure*}

Reasoning models have transformed math and coding through long chains of thought \citep{wei2022chain,snell2025scaling,guo2025deepseekr1}.
On document-grounded tasks such as multi-hop question answering \citep{ho20202wiki,trivedi2022musique}, however, inference hides a structural asymmetry we call \emph{Think Long, Read Once}: decoding states evolve across thousands of tokens, while the input key-value (KV) cache stays frozen after prefill.
Along a multi-hop chain $A \to B \to C \to D$, the question reveals only anchor~$A$ at prefill; intermediate bridges $B$ and $C$ surface only \mbox{mid-chain}, after keys and values are locked in.
When the model later queries $B \to C$, it must search hundreds of stale prefill facts encoded before $B$ was known.

\Cref{fig:overview}b illustrates this bottleneck on \QwenFourteen{} with both prompt length and hop-2 target position held fixed.
Keeping $60$ unique facts while matching length via inert padding or cycled background rows preserves the full multi-hop chain, whereas replacing that table with $1{,}000$ distinct facts causes a hop-2 misread.
Inside retrieval heads, \cref{fig:overview}a further shows that no single rival drives static-KV misreads across four models: stale background rows absorb $56.0\%$ of table attention, nearly twice the worst rival, leaving just $\NumTabTwoVanAttn\%$ on the target.
Refreshing keys and values on only the few rows mentioned mid-trace restores target attention to $\NumTabTwoKvAttn\%$ and sharply suppresses the top rival without expanding the prefill KV cache.

Prior work links long-context decay to position and length \citep{liu2024lost,du2025context} or conflicts and distractors \citep{liu2026length,lee2026lost}.
Countermeasures use attention scaling \citep{peng2024yarn,nakanishi2025ssmax}, or prompt rereading and trace-conditioned re-encoding \citep{xu2024rereading,zou2026trace}.
Yet two core questions remain open.
First, why do frozen caches break once mid-chain bridges emerge even at matched length and position, and why can post-hoc sharpening not undo this dilution?
Second, how little of the input KV cache must be updated to restore lookup, what cross-layer attention mechanism enables repair, and what limits sparse refresh in free-text prose and online deployment?

We study both questions across four reasoning models on tables and prose, extending our scaling test to nine models in four families, with three contributions:

\begin{itemize}[leftmargin=1.15em,itemsep=3.5pt,topsep=3.5pt]
  \item \textbf{Diagnosis and scaling law (\cref{sec:scaling,sec:theory}).}
  Equal-length, target-pinned controls attribute decay to candidate count~$\ncand$, not prompt length; row-level attribution and our zero-parameter Gaussian law in \cref{thm:main} \citep[cf.][]{velickovic2025softmax} trace loss to background dilution, while \cref{cor:sharpening} proves uniform sharpening collapses target attention once a distractor leads.

  \item \textbf{Minimal all-layer $K{+}V$ repair channel (\cref{sec:kv_channel}).}
  Causal surgery shows that all-layer $K{+}V$ refresh on only the mentioned rows is sufficient and strongly localized at zero cache growth, matching a prepended-trace baseline, whereas single-side updates misalign subspaces and alignment builds across tokens.

  \item \textbf{Prose transfer and patching limits (\cref{sec:generalization}).}
  Dilution and stateful refresh extend to Wikipedia passages, and sparse $K{+}V$ paragraph repair transfers to non-templated \textsc{MuSiQue}; frozen retrieval heads \citep{wu2025retrieval} route without entity matching, while a training-free online probe exposes the trigger lag and recomputation cost capping post-hoc refresh.
\end{itemize}

\needspace{5\baselineskip}
\section{Experimental Setup}
\label{sec:setup}

\paragraph{Models and decoding.}
All primary experiments evaluate four unmodified open-weight reasoning models: \QwenEight{}, \QwenFourteen{}, \QwenThirtyTwo{} \citep{yang2025qwen3}, and \Magistral{} \citep{mistral2025magistral}.
Unless noted, questions on one table share a prefill cache and run independently under greedy BF16 decoding with a $3{,}072$-token budget---over $6\times$ mean solved length, never expanded by refresh.
To operate in a comparable non-saturated regime ($70\%$--$89\%$ accuracy), high-scale evaluations use $1{,}000$ rows for \textsc{Qwen3} and $2{,}000$ for \Magistral{}, with \QwenEight{} equal-length controls run at the $500$-row tier (\cref{app:scaling_stats}).

\paragraph{Benchmarks.}
Our primary suites extend 2-hop 2WikiMultiHopQA (2Wiki) dev chains \citep{ho20202wiki} with a third matching triple into templated 3-hop relation tables and Wikipedia passage pools.
The table suite spans $24$ disjoint tables for scaling, with $12$ held out for matched-length controls, while \cref{sec:kv_channel} harvests per-model hop-2+ misreads across an expanded table pool (\mbox{\cref{app:c-p0b-matrix}}).
The prose suite embeds $80$ such \mbox{questions} in $320$ disjoint Wikipedia passages each, paired in \cref{sec:generalization} with \mbox{general-domain} \textsc{MuSiQue} \citep{trivedi2022musique}.
For \cref{sec:theory}, we adapt \textsc{GraphWalks} \citep{openai2025graphwalks} into a dev split and $96$ nested BFS items from $60$ up to $2{,}000$ rows.
Here we evaluate nine models, adding \QwenFour{}, \textsc{DeepSeek-R1-Distill-Llama-8B} (\LlamaEight{}; \citealp{guo2025deepseekr1,grattafiori2024llama3}), and three \GemmaFour{} scales \citep{gemma2026gemma4}.

\paragraph{Metrics and statistical protocol.}
Deterministic \emph{final-answer accuracy} checks normalized exact match, date equivalence, or gold token-set containment within four extra tokens, alongside strict SQuAD exact match (EM) in \cref{app:d-p1}.
The \emph{hop-2+ first-lookup misread rate} is the fraction of first-pass post-hop-1 lookups retrieving a wrong value, parsed from explicit trace fact statements (\cref{app:a-parser}).
Because questions on one table share an entity pool, primary endpoints in \cref{tab:main_controls,tab:kv_matrix} and held-out suites are clustered by table or passage set \citep{miller2024adding} with Holm--Bonferroni correction \citep{holm1979simple}; descriptive checks use unadjusted cluster tests, with full confidence intervals (CIs) and $p$-values in the appendices.
\begin{table*}[t]
\centering
\caption{\textbf{Candidate-count scaling and equal-length, target-pinned controls on 2Wiki.} Single-question multi-hop accuracy and hop-2+ first-lookup misread rate (Acc\%\,/\,Err\%) across candidate scales and target-pinned $60$-fact controls.}
\label{tab:main_controls}
\footnotesize
\renewcommand{\arraystretch}{1.01}
\setlength{\tabcolsep}{2.3pt}
\begin{tabular}{@{}lccccc@{}}
\toprule
& \multicolumn{2}{c}{\textbf{Scaling Ladder} ($24$ Tables$^{\dagger}$)} & \multicolumn{3}{c}{\textbf{Equal-Length, Target-Pinned Controls} ($12$ Held-Out Tables)} \\
\cmidrule(lr){2-3}\cmidrule(lr){4-6}
Model (High Scale) & Low ($60$ Facts) & High & High (Ref.) & Uniform Padding & Balanced Repetition \\
\midrule
\QwenEight{} ($1\mathrm{k}$\,/\,$500$ ctrl) & $\NumTabOneEightBLowAcc\%\tblslash\NumTabOneEightBLowErr\%$ & $\NumTabOneEightBHighAcc\%^{**}\tblslash\NumTabOneEightBHighErr\%$ & $\NumIsoEightBHighAcc\%\tblslash\NumIsoEightBHighErr\%$ & $\NumIsoEightBPadAcc\%^{*}\tblslash\NumIsoEightBPadErr\%$ & $\NumIsoEightBRepAcc\%\tblslash\NumIsoEightBRepErr\%$ \\
\QwenFourteen{} ($1\mathrm{k}$) & $\NumTabOneFourteenBLowAcc\%\tblslash\NumTabOneFourteenBLowErr\%$ & $\NumTabOneFourteenBHighAcc\%^{**}\tblslash\NumTabOneFourteenBHighErr\%$ & $\NumIsoFourteenBHighAcc\%\tblslash\NumIsoFourteenBHighErr\%$ & $\NumIsoFourteenBPadAcc\%^{*}\tblslash\NumIsoFourteenBPadErr\%$ & $\NumIsoFourteenBRepAcc\%\tblslash\NumIsoFourteenBRepErr\%$ \\
\QwenThirtyTwo{} ($1\mathrm{k}$) & $\NumTabOneThirtyTwoBLowAcc\%\tblslash\NumTabOneThirtyTwoBLowErr\%$ & $\NumTabOneThirtyTwoBHighAcc\%^{**}\tblslash\NumTabOneThirtyTwoBHighErr\%$ & $\NumIsoThirtyTwoBHighAcc\%\tblslash\NumIsoThirtyTwoBHighErr\%$ & $\NumIsoThirtyTwoBPadAcc\%^{*}\tblslash\NumIsoThirtyTwoBPadErr\%$ & $\NumIsoThirtyTwoBRepAcc\%^{*}\tblslash\NumIsoThirtyTwoBRepErr\%$ \\
\Magistral{} ($2\mathrm{k}$)$^{\dagger}$ & $\NumTabOneMagLowAcc\%\tblslash\NumTabOneMagLowErr\%$ & $\NumTabOneMagHighAcc\%^{**}\tblslash\NumTabOneMagHighErr\%$ & $\NumIsoMagHighAcc\%\tblslash\NumIsoMagHighErr\%$ & $\NumIsoMagPadAcc\%^{*}\tblslash\NumIsoMagPadErr\%$ & $\NumIsoMagRepAcc\%\tblslash\NumIsoMagRepErr\%$ \\
\midrule
\rowcolor{RowSummary}\textbf{4-Model Pooled} ($\nclust{=}12, \nsamp{=}\NumTabOnePooledN$) & --- & --- & $\mathbf{\NumTabOnePooledHighAcc\%}\tblslash\mathbf{\NumTabOnePooledHighErr\%}$ & $\mathbf{\NumTabOnePooledPadAcc\%^{**}}\tblslash\mathbf{\NumTabOnePooledPadErr\%}$ & $\mathbf{\NumTabOnePooledRepAcc\%^{**}}\tblslash\mathbf{\NumTabOnePooledRepErr\%}$ \\
\bottomrule
\end{tabular}

\vspace{1pt}
\begin{minipage}{\textwidth}
\scriptsize
\emph{Notes.} \textsc{Qwen3} ladders use $24$ tables ($\nsamp{=}192$); ${}^{\dagger}$\Magistral{} and all equal-length controls use $12$ held-out tables ($\nsamp{=}96$/model; pooled $\nclust{=}12, \nsamp{=}\NumTabOnePooledN$).
Exact cluster Wilcoxon + Holm on Acc (${}^{*}\,\pholm < 0.05$, ${}^{**}\,\pholm < 0.01$): $4$-test ladder, $8$-test per-model, and $2$-test pooled controls (details in \cref{app:scaling_stats}).
\end{minipage}
\end{table*}

\section{Candidate-Count Scaling Decay}
\label{sec:scaling}\label{sec:scaling_iso}\label{sec:scaling_bcu}

As shown in \cref{tab:main_controls}, expanding candidate tables from $60$ to $1{,}000$--$2{,}000$ facts cuts single-question accuracy by $\NumTabOneFourteenBDropPP$--$\NumTabOneMagDropPP$ percentage points (pp) across all four reasoning models, accompanied by a sharp climb in hop-2+ lookup misreads.
Within \textsc{Qwen3}, scaling from $8\text{B}$ to $32\text{B}$ raises high-scale accuracy, but even \QwenThirtyTwo{} loses $\NumTabOneThirtyTwoBDropPP\pp$ at $1{,}000$ facts.

To disentangle candidate count~$\ncand$ from sequence length~$\seqlen$ and positional drift, we build two complementary $60$-fact controls on $12$ held-out tables with identical prompt length and aligned \mbox{hop-2} target positions (\cref{app:f-repro}).
\emph{\mbox{Uniform} row padding} expands each candidate fact with inert boilerplate, whereas \emph{balanced row repetition} cycles non-target rows without adjacent repeats to hold even the prompt vocabulary fixed.
Together, both controls rule out length drift and out-of-distribution filler artifacts at pinned target positions.
Limiting unique competitors lifts accuracy across all four models (\cref{tab:main_controls}): over the pooled high-load baseline, uniform padding restores $+\NumTabOnePooledPadGainPP\pp$, reaching near-ceiling accuracy across \textsc{Qwen3}, while balanced repetition still recovers $+\NumTabOnePooledRepGainPP\pp$ under fixed vocabulary.
In parallel, both controls slash pooled hop-2+ lookup misreads from $\NumTabOnePooledHighErr\%$ to $\NumTabOnePooledPadErr\%$--$\NumTabOnePooledRepErr\%$ at matched length and position.

This candidate-count decay generalizes across tasks and decoding settings.
On \textsc{GraphWalks}, scaling from $60$ to $2{,}000$ candidates cuts retrieval-head target top-$1$ win rate from $75.0\%$--$87.8\%$ to $33.1\%$--$52.5\%$ as mass shifts to diffuse background dilution (\cref{sec:theory}), tracking the 2Wiki misread climb.
On 2Wiki itself, the drop likewise persists under $T{=}0.6$ sampling, \texttt{NoWait} decoding \citep{wang2025nowait}, and an $8{,}192$-token limit, showing that high-scale errors are not merely budget truncations: lifting the cap raises pooled holdout accuracy by only $+0.5\pp$ while leaving hop-2+ misreads intact (\cref{app:a-controls}).
High-load failure therefore stems from candidate competition rather than prompt length, task format, or decoding configuration, with per-model tests and CIs in \cref{app:scaling_stats}.

Even on items solved at both scales, extra candidates shift thinking length in opposite directions across model families.
Greedy \textsc{Qwen3} lengthens traces by $\NumBcuFourteenBThinkPct\%$--$\NumBcuThirtyTwoBThinkPct\%$ with $\NumBcuEightBCoreBtRatio\times$--$\NumBcuThirtyTwoBCoreBtRatio\times$ more backtracking, while stateful refresh trims this trace inflation.
Conversely, \Magistral{} shortens traces by $\NumBcuMagThinkDropPct\%$, echoing the contraction in \citet{rodionov2026reasoningshift} but driven by unique candidates rather than length (\cref{fig:bcu}, \cref{app:a-bcu}).
Because trace-length shifts flip sign across families while hop-2+ lookup decay is shared across models, diagnosing this bottleneck requires inspecting retrieval-head attention and the frozen prefill KV cache (\cref{sec:theory,sec:kv_channel}).

\section{Why Static KV Fails}
\label{sec:theory}

\begin{figure*}[t]
\centering
\IfFileExists{figures/fig2.pdf}{%
  \includegraphics[width=\textwidth]{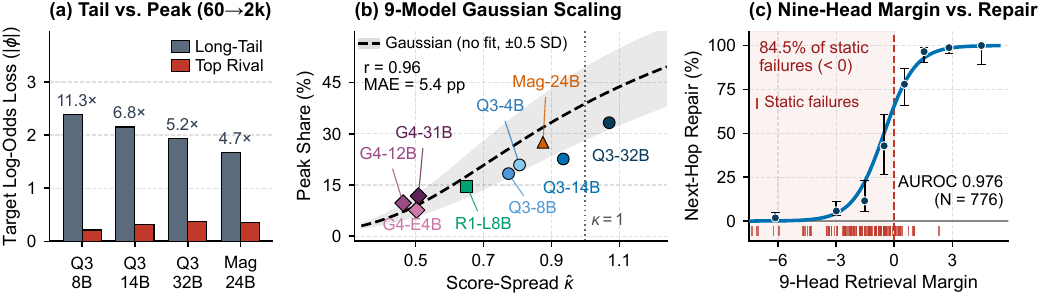}%
}{%
  \fbox{\parbox{0.96\textwidth}{\centering\vspace{2.4em}\textit{[Missing \texttt{figures/fig2.pdf}]}\vspace{2.4em}}}%
}
\caption{\textbf{Long-tail dilution, cross-architecture scaling, and nine-head margin prediction.}
\textbf{(a)}~Log-odds attribution on \textsc{GraphWalks} ($60 \to 2{,}000$ rows).
\textbf{(b)}~Nine models ($\ncand{=}1{,}000$; \texttt{Q3}/\texttt{Mag}/\texttt{R1-L}/\texttt{G4}: \textsc{Qwen3}/\textsc{Magistral}/\textsc{R1-Llama}/\textsc{Gemma-4}) vs.\ no-fit Gaussian law ($\pm 0.5\,\mathrm{SD}$).
\textbf{(c)}~Binned repair over eight \cref{sec:kv_channel} arms ($\nsamp{=}\NumPzeroBNonVanN$, $95\%$ Wilson CIs); red ticks: static failures (\cref{app:theory,app:kv_diagnostics}).}
\label{fig:mechanism}
\end{figure*}

\subsection{Dilution Scaling and Sharpening Barrier}
\label{sec:theory_math}

Why does adding unrelated facts break lookup when prompt length and target position are held fixed?
Attention mass leaves the target row through only two channels: either a single high-scoring rival captures the head (a \emph{peak} failure), or hundreds of individually weak rows collectively inflate the softmax denominator (a \emph{long-tail} failure).
Peak errors invite suppressing one rival; long-tail dilution erodes target mass diffusely and invites temperature scaling.

To separate both channels without scale artifacts, we calibrate nine retrieval heads \citep{wu2025retrieval} per model on $24$ disjoint synthetic \textsc{GraphWalks}-format dev items by mean target-row softmax mass (\cref{app:e-p2}).
Expanding a nested table from $\ncand_0$ to $\ncand_1$ rows for a fixed query, let $\targetrow$ be the target row and $A_r \triangleq \ln \sum_{i \in r} e^{s_i}$ row~$r$'s log-partition over scaled logits~$s_i$.
We partition non-target tokens into five groups~$\mathcal{G}$: the top rival ($\mathrm{peak}$), surviving distractors, added distractors (together the tail), other valid rows, and non-table tokens (\cref{app:theory-setup}).
Relative softmax-mass odds $p_g^{(\ncand)} / p_{\targetrow}^{(\ncand)}$ at scale~$\ncand$ then attribute target log-odds changes while canceling global logit shifts.
\Cref{thm:main} pairs this row-level accounting with a zero-parameter Gaussian law governed by distractor score spread, showing in \cref{fig:mechanism} when attention collapses into a diffuse tail.

\needspace{4\baselineskip}
\begin{theorem}[Log-Odds Attribution and Score-Spread Scaling]
\label{thm:main}
Consider a nested expansion from $\ncand_0$ to $\ncand_1$ rows partitioned by $\mathcal{G}$, with baseline-replacement Shapley attributions $\tilde{\phi}_g$ \citep{shapley1953value}.
\begin{enumerate}[label=(\arabic*),leftmargin=*,itemsep=1pt,topsep=1pt]
  \item \textbf{Log-odds closure and anti-bundling concavity.}
  Target log-odds are invariant to any global logit shift and obey
  \begin{equation}
  \begin{aligned}
    \operatorname{logit} p_{\targetrow}^{(\ncand)}
    &\triangleq \ln\frac{p_{\targetrow}^{(\ncand)}}{1 - p_{\targetrow}^{(\ncand)}}
    = -\ln\!\sum_{g \in \mathcal{G}} \frac{p_g^{(\ncand)}}{p_{\targetrow}^{(\ncand)}}, \\
    \sum_{g \in \mathcal{G}} \tilde{\phi}_g
    &= \operatorname{logit} p_{\targetrow}^{(\ncand_1)} - \operatorname{logit} p_{\targetrow}^{(\ncand_0)}.
  \end{aligned}
  \label{eq:logit-decomp}
  \end{equation}
  Whenever top-rival odds $p_{\mathrm{peak}}^{(\ncand)}/p_{\targetrow}^{(\ncand)}$ grow from $\ncand_0$ to $\ncand_1$, bundling $\ge 2$ added non-peak distractor rows strictly exaggerates peak blame under Shapley attribution (Owen's multilinear extension; \citealp{owen1972multilinear}); if in addition other non-target odds do not shrink, unbundling strictly raises both tail-dilution magnitude and the tail-to-peak ratio (\cref{app:thm1-part1}).

  \item \textbf{Gaussian score-spread scaling.}
  Conditional on the query, let $\ndist$ distractor rows have $A_1, \dots, A_{\ndist} \stackrel{\mathrm{i.i.d.}}{\sim} \mathcal{N}(\mu_A(\ndist), \sigma_A(\ndist)^2)$ with \emph{score-spread ratio} $\spreadratio_{\ndist} \triangleq \sigma_A(\ndist) / \sqrt{2\ln\ndist}$.
  As $\ndist \to \infty$ with $\spreadratio_{\ndist} \to \spreadratio \in (0, \infty)$, $Z_{\mathrm{peak}} \triangleq \max_j e^{A_j}$ and $Z_{\mathrm{tail}} \triangleq \sum_j e^{A_j} - Z_{\mathrm{peak}}$ obey \citep{derrida1981rem,bovier2006statistical}
  \begin{equation}
    \frac{1}{\ln\ndist}\ln\!\left(\frac{Z_{\mathrm{tail}}}{Z_{\mathrm{peak}}}\right)
    \xrightarrow{\Prob}
    \big[\max(0,\, 1 - \spreadratio)\big]^2.
    \label{eq:rem-limit}
  \end{equation}
  When $\spreadratio < 1$, tail mass dominates polynomially in $\ndist$ as $\ndist^{(1-\spreadratio)^2}$.
  When $\spreadratio > 1$, peak share $Z_{\mathrm{peak}} / (Z_{\mathrm{peak}} + Z_{\mathrm{tail}})$ converges in distribution to the largest atom $V_{(1)}$ of Poisson--Dirichlet $\mathrm{PD}(1/\spreadratio, 0)$ \citep{bovier2006statistical,pitman1997pd}, with $\E[V_{(1)}] \in (1 - 1/\spreadratio, 1)$, leaving strictly positive non-peak mass (substantial near $\spreadratio{=}1$).
\end{enumerate}
\end{theorem}

\Cref{thm:main} separates exact accounting from distributional scaling.
Part~(1) is distribution-free: bundling added rows exploits marginal-value concavity in odds space to inflate peak blame, so fair attribution must unbundle each row.
Part~(2) turns Random Energy Model and Poisson--Dirichlet asymptotics into the zero-parameter law of \cref{eq:rem-limit} governed by~$\spreadratio$.
Intuitively, $\spreadratio$ compares distractor score spread against the $\sqrt{2\ln\ndist}$ extreme-value threshold of $\ndist$ distinct competing rows (not raw token count): flat scores ($\spreadratio < 1$) let sheer count overwhelm the top rival, while sharper heads ($\spreadratio > 1$) concentrate on a few rivals yet still leak residual tail weight.
Expanding $\ncand$ couples both effects: the bulk tail erodes target mass diffusely while extreme-value distractors overtake the stale target, leaving a negative target margin that defeats post-hoc uniform sharpening (\cref{cor:sharpening}).%
\begin{table*}[t]
\centering
\caption{\textbf{Single-question causal KV replacement matrix} on $\nsamp{=}\NumTabTwoN$ frozen hop-2+ misreads ($\nclust{=}\NumTabTwoG$ tables; $\NumTabTwoNamedPctShort\%$ of rows updated). All-layer $K{+}V$ repairs $\NumTabTwoKvAcc\%$, whereas single-half and static-$V$ ablations degrade sharply or poison deep cascades.}
\label{tab:kv_matrix}
\footnotesize
\renewcommand{\arraystretch}{1.04}
\setlength{\tabcolsep}{2.8pt}
\begin{tabular}{@{}lcccccc@{}}
\toprule
& \multicolumn{2}{c}{\textbf{Refreshed Layers}} & \multicolumn{2}{c}{\textbf{Next-Hop Repair} ($\%,\,\nsamp{=}\NumTabTwoN$)} & \multicolumn{2}{c}{\textbf{9-Head Diagnostics}} \\
\cmidrule(lr){2-3}\cmidrule(lr){4-5}\cmidrule(lr){6-7}
KV Replacement ($\NumTabTwoNamedPctShort\%$ Rows) & Early ($<\lsplit$) & Late ($\ge\lsplit$) & Pooled & $8\mathrm{B}\tblslash 14\mathrm{B}\tblslash 32\mathrm{B}\tblslash 24\mathrm{B}$ & Margin & Target Attn \\
\midrule
Static Read-Once (\ArmVan) & Static KV & Static KV & $0.0\%$ & $0.0\tblslash 0.0\tblslash 0.0\tblslash 0.0$ & $\NumTabTwoVanMargin$ & $\NumTabTwoVanAttn\%$ \\
\rowcolor{RowHighlight}\textbf{All-Layer Sparse $K{+}V$} & \textbf{Updated $K{+}V$} & \textbf{Updated $K{+}V$} & $\mathbf{\NumTabTwoKvAcc\%^{**}}$ & $\mathbf{\NumTabTwoEightBKvAcc}\tblslash\mathbf{\NumTabTwoFourteenBKvAcc}\tblslash\mathbf{\NumTabTwoThirtyTwoBKvAcc}\tblslash\mathbf{\NumTabTwoMagKvAcc}$ & $\mathbf{\NumTabTwoKvMargin}$ & $\mathbf{\NumTabTwoKvAttn\%}$ \\
Late-Layer KV Only & Static KV & Updated $K{+}V$ & $\NumTabTwoLateKvAcc\%$ & $\NumTabTwoEightBLateKvAcc\tblslash\NumTabTwoFourteenBLateKvAcc\tblslash\NumTabTwoThirtyTwoBLateKvAcc\tblslash\NumTabTwoMagLateKvAcc$ & $\NumTabTwoLateKvMargin$ & $\NumTabTwoLateKvAttn\%$ \\
Early-Layer KV Only & Updated $K{+}V$ & Static KV & $\NumTabTwoEarlyKvAcc\%$ & $\NumTabTwoEightBEarlyKvAcc\tblslash\NumTabTwoFourteenBEarlyKvAcc\tblslash\NumTabTwoThirtyTwoBEarlyKvAcc\tblslash\NumTabTwoMagEarlyKvAcc$ & $\NumTabTwoEarlyKvMargin$ & $\NumTabTwoEarlyKvAttn\%$ \\
Early $K{+}V$ + Late $K$ (Static $V$) & Updated $K{+}V$ & Updated $K$, Static $V$ & $\NumTabTwoEarlyKvLateKAcc\%$ & $\NumTabTwoEightBStaticVAcc\tblslash\NumTabTwoFourteenBStaticVAcc\tblslash\NumTabTwoThirtyTwoBStaticVAcc^{\dagger}\tblslash\NumTabTwoMagStaticVAcc$ & $\NumTabTwoEarlyKvLateKMargin$ & $\NumTabTwoEarlyKvLateKAttn\%$ \\
\bottomrule
\end{tabular}

\vspace{2pt}
\begin{minipage}{\textwidth}
\scriptsize
\emph{Notes.} Branches: $25/25/22/25$ (\QwenEight/\QwenFourteen/\QwenThirtyTwo/\Magistral; mean $\NumTabTwoNamedRows$ rows); split layers $\lsplit{=}\{\NumTabTwoSplitEightB,\NumTabTwoSplitFourteenB,\NumTabTwoSplitThirtyTwoB,\NumTabTwoSplitMag\}$.
${}^{**}$ Beats Rows~1, 3, 4 and \texttt{K-only}/\texttt{V-only} ($\pholm \le 4.4\times 10^{-11}$).
${}^{\dagger}$ \QwenThirtyTwo{} drops $\NumTabTwoThirtyTwoBReversalPP\pp$ vs.\ Row~4 ($12/0$ broken/gained, $p{=}\NumTabTwoThirtyTwoBReversalP$). Full $9$-arm matrix in \cref{app:kv_diagnostics}.
\end{minipage}
\end{table*}

\vspace{2pt}
\begin{corollary}[Negative-Margin Sharpening Barrier]
\label{cor:sharpening}
Consider uniform post-hoc rescaling $s_i \mapsto \beta s_i$ ($\beta \ge 1$) on static scores, yielding target attention $p_{\targetrow}(\beta)$.
\begin{enumerate}[label=(\roman*),leftmargin=*,itemsep=3pt,topsep=3pt]
  \item \textbf{Post-hoc iso-length invariance.}
  On equal-length \mbox{controls}, prompt length~$\seqlen$ and matched-offset causal length~$t$ stay fixed, so any length-only schedule $\beta = f(\seqlen)$ or $f(t)$---such as fixed-score \textup{\texttt{YaRN}} \citep{peng2024yarn} or post-hoc \textup{\texttt{SSMax}} ($\propto \log t$; \citealp{nakanishi2025ssmax})---acts identically on $\ncand_0$ and $\ncand_1$, ignoring the added distractor rows.
  \item \textbf{Negative-margin collapse.}
  Let $\margin$ be the logit margin between the peak token in $\targetrow$ and the highest-scoring non-target distractor token.
  Whenever $\margin < 0$, every $\beta \ge 1$ obeys
  \begin{equation}
    \frac{p_{\targetrow}(\beta)}{1 - p_{\targetrow}(\beta)}
    \le |\targetrow|\,e^{-\beta|\margin|} \xrightarrow{\beta \to \infty} 0.
    \label{eq:sharpening-bound}
  \end{equation}
  Thus the bound decays strictly monotonically and drives $p_{\targetrow}(\beta) \to 0$ exponentially; \cref{app:cor11} further shows $p_{\targetrow}(\beta) < 1/2$ for all $\beta \ge 1$ whenever $A_{\targetrow}$ also trails that peak distractor token logit.
\end{enumerate}
\end{corollary}

Uniform sharpening amplifies whichever token leads: moderate $\beta$ can transiently clear weak tail noise, but once a distractor leads ($\margin < 0$), larger $\beta$ drives target attention to zero by \cref{eq:sharpening-bound} (non-monotonicity example in \cref{app:cor11}).
This barrier applies to fixed-score scaling rather than training-time geometry changes: escaping a negative margin requires updating the underlying query--key scores, not rescaling frozen logits.
Proofs and extensions appear in \cref{app:theory}.

\subsection{Empirical Validation Across Architectures}
\label{sec:theory_emp}

\paragraph{Long-tail dilution outweighs the worst rival (\cref{fig:mechanism}a).}
On \textsc{GraphWalks} ($60{\to}2{,}000$), nine-head attribution puts tail loss at $\NumTailPeakMinTwoK\times$--$\NumTailPeakMaxTwoK\times$ the top rival across all four \mbox{primary} models, and diffuse dilution already dominates at $1{,}000$.
At $1{,}000$, bundling added rows inflates peak blame across all six non-\GemmaFour{} models by \cref{thm:main}(1), while \GemmaFour{} shows pure-tail dilution.
Linking attention dilution back to end-to-end errors, \textsc{GraphWalks} tail mass tracks 2Wiki hop-2+ lookup misreads across all $13$ model-scale tiers (Pearson $r{=}0.80$, $p{<}10^{-3}$; \cref{app:shapley-tables}).

\paragraph{Score spread predicts concentration across architectures (\cref{fig:mechanism}b).}
On \textsc{GraphWalks} over nine models in four families, tail log-odds grow linearly with $\ln\ncand$ across tested scales ($R^2{=}0.89$--$0.999$), while audited raw distractor log-partitions closely match normality with negligible skew and excess kurtosis.
At finite $\ncand{=}1{,}000$, the $\spreadratio{=}1$ boundary rounds smoothly and is captured by our zero-parameter finite-$\ndist$ Gaussian model ($r{=}\NumRemNineModelPearsonR$, $\mathrm{MAE}{=}5.4\pp$).
Extrapolating empirical spread $\hat{\sigma}_A$ from $60$ rows still predicts $1{,}000$-row concentration across all nine models ($r{=}\NumRemSixtyToOneKExtrapolR$), with sharp-end residuals tracing to tail kurtosis (\cref{app:finite-n}).
Even in our sharpest model, \QwenThirtyTwo{} at $\spreadhat{=}\NumRemKappaMax$, the top rival captures only $\NumRemPeakShareMax\%$ of total distractor mass, leaving two-thirds of the competing weight spread across the remaining diffuse background tail.

\paragraph{Nine-head margin predicts repair (\cref{fig:mechanism}c).}
Across the $\nsamp{=}\NumTabTwoN$ hop-2+ static-KV failures in \cref{sec:kv_channel}, $\NumPzeroBVanNegMarginPct\%$ sit at a negative nine-head mean margin $\bar{\Delta}_{\ncand}$---with most individual heads likewise negative---inside \cref{cor:sharpening}'s collapse regime.
Direct $\beta$-sharpening confirms this barrier: uniform rescaling peaks weakly at $21.6\%$ repair before collapsing to $7.2\%$ at $\beta{=}8$ as stronger sharpening locks onto the leading distractor.
Rescaling only the nine retrieval heads exposes the sign boundary, stalling near one-tenth on negative margins while rescuing half of positive-margin branches; closed-form sharpened attention shows the same sign split (\cref{app:c-p4-baselines}).
Because static scores cannot reverse negative margins, repair must change the scores themselves: across all $\nsamp{=}\NumPzeroBNonVanN$ KV-edit continuations in \cref{sec:kv_channel}, the nine-head retrieval margin cleanly separates repaired from failed readouts around zero ($\AUROC{=}\NumPzeroBNonVanAuroc$; \mbox{\cref{app:theory,app:kv_diagnostics}}).

\section{Sparse KV Refresh}
\label{sec:kv_channel}

\begin{figure*}[t]
\centering
\IfFileExists{figures/fig3.pdf}{%
  \includegraphics[width=0.985\textwidth]{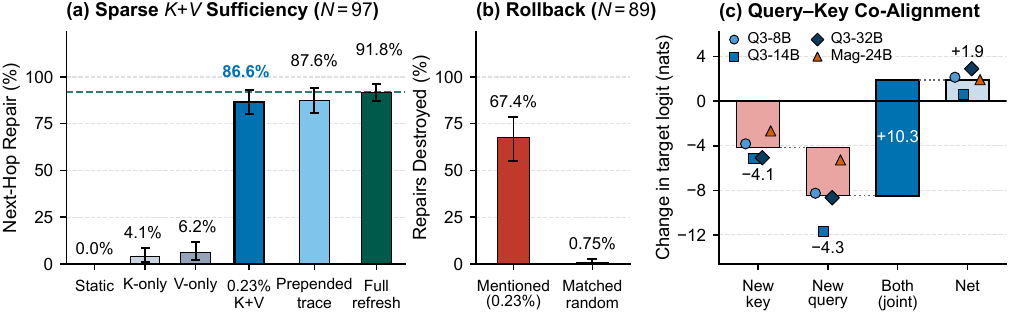}%
}{%
  \fbox{\parbox{0.96\textwidth}{\centering\vspace{2.4em}\textit{[Missing \texttt{figures/fig3.pdf}]}\vspace{2.4em}}}%
}
\caption{\textbf{Sparse $K{+}V$ sufficiency, locality, and cross-layer co-alignment.}
\textbf{(a)}~Repair on $\nsamp{=}\NumTabTwoN$ misreads (dashed: full refresh) and \textbf{(b)}~rollback on $\nsamp{=}89$ repaired branches reverting mentioned vs.\ random rows (both: $95\%$ cluster CIs).
\textbf{(c)}~Logit waterfall from \cref{eq:bilinear-decomp}: key $q_{\mathrm{stat}}{\cdot}\dk$ or query $\dq{\cdot}k_{\mathrm{stat}}$ alone hurts; joint $\dq{\cdot}\dk$ drives net gain (points: models; \cref{app:eq4-gauge}).}
\label{fig:kv_channel}
\end{figure*}

\subsection{Mid-Generation Refresh and Online Sparsity}
\label{sec:kv_online}

Because \cref{cor:sharpening} rules out uniform sharpening under negative static margins, we next probe \emph{full stateful refresh}: every $128$ tokens on \textsc{Qwen3} and at step boundaries on \Magistral{} (\cref{app:c-reread-p0c}), we prepend the partial trace, re-encode the table, and discard the copy at zero cache growth.
On the $12$ held-out tables (\QwenEight{} at $1{,}000$ rows, $76.0\%$ baseline), full stateful refresh lifts four-model accuracy from $\NumSecFiveVanAcc\%$ to $\NumSecFiveCtAcc\%$ and cuts \mbox{hop-2+} misreads from $\NumSecFiveVanErr\%$ to $\NumSecFiveCtErr\%$.
Across the $24$-table \QwenEight{} suite, it also beats \emph{stateless refresh} using only the question ($\NumSecFiveEightBTwoFourTCtAcc\%$ vs.\ $\NumSecFiveEightBTwoFourTQoAcc\%$) and cuts truncation from $15.1\%$ to $1.6\%$, ruling out question visibility alone.

To test whether full-table KV updates are necessary, we next restrict online writeback to rows matched by entity mention in the trace.
Updating just those $\NumPzeroCSparsePct\%$ of rows (leaving the rest static) lifts every model ($\NumPzeroCSparseAcc\%$ pooled) and rescues $\NumPzeroCSparseRescued$ failures---nearly matching full refresh's $\NumSecFiveCtRescued$---yet also breaks $\NumPzeroCSparseHarmed$ previously solved items.
That such sparse updates both rescue failures and break solved items points to cross-layer subspace mismatch in hybrid caches, isolated next via causal surgery (\cref{app:kv_diagnostics}).

\subsection{The \NumTabTwoNamedPctShort\% Cross-Layer \texorpdfstring{$K{+}V$}{K+V} Channel}
\label{sec:kv_surgery}

To isolate the repair channel without trigger lag, we freeze $\nsamp{=}\NumTabTwoN$ hop-2+ misreads across all four models over $\nclust{=}\NumTabTwoG$ tables at the failing lookup token, immediately before the wrong entity is emitted.
Conditioned on that partial trace, we re-encode the table, overwrite only the entity-matched rows (mean $\NumTabTwoNamedRows$, or $\NumTabTwoNamedPctShort\%$; $>99.7\%$ static), and RoPE-rotate keys back to original indices \citep{su2024roformer} at zero cache growth.
Finally, we replay the reasoning prefix through this hybrid cache to update the query state and decode the next entity, summarized in \cref{tab:kv_matrix} and \cref{fig:kv_channel}.

\paragraph{Sufficiency, locality, and zero cache growth (\cref{tab:kv_matrix}, \cref{fig:kv_channel}a,b).}
Refreshing all-layer $K{+}V$ on the mentioned rows ($\NumTabTwoNamedPctShort\%$) repairs $\NumTabTwoKvAcc\%$ of misreads ($\NumTabTwoKvCapturePct\%$ of full \mbox{refresh}), matching a prepended-trace baseline adapted from \textsc{Trace as State} \citep{zou2026trace} at zero cache growth.
Both $K$ and $V$ are required---either alone fails (\cref{fig:kv_channel}a)---and repair is local: reverting mentioned rows inside full refresh destroys $\NumRevNamedLossPct\%$ of repairs vs.\ $\NumRevMatchedLossPct\%$ for random rows.
Query-aware selection fails on frozen keys.
Static-KV masking---a \texttt{Quest}-style proxy \citep{tang2024quest} keeping top-$1.5\%$ retrieval-head rows without rewriting $K{+}V$---retains the leading rival and repairs $16.5\%$ ($32.0\%$ with replay), far below rewriting at $\NumPtwoACalibNineRepairPct\%$ (\cref{sec:gen_shortkv}).
Even oracle removal of all unmentioned rows reaches only $72.2\%$, still well behind fresh $K{+}V$ (\cref{app:c-p4-baselines}).

\paragraph{Joint cross-layer query--key co-alignment (\cref{tab:kv_matrix} Rows~3--4, \cref{fig:kv_channel}c).}
Early and late layers are not independently sufficient.
Splitting each model at its earliest calibrated retrieval-head layer~$\lsplit$, neither early-only ($\NumTabTwoEarlyKvAcc\%$) nor late-only ($\NumTabTwoLateKvAcc\%$) suffices: early updates rotate queries while late updates rotate keys, so either alone breaks alignment.
At the refreshed peak target token, write $\dq \triangleq q_{K+V} - q_{\mathrm{stat}}$ and $\dk \triangleq k_{\mathrm{fresh}} - k_{\mathrm{stat}}$ for the retrieval-query and scaled post-RoPE key shifts.
Over all $\nsamp{=}\NumTabTwoN$ branches, the $\NumEqFourTotal$-nat logit gain obeys
\begin{equation}
\begin{aligned}
  &q_{K+V}\!\cdot\!k_{\mathrm{fresh}} - q_{\mathrm{stat}}\!\cdot\!k_{\mathrm{stat}} = \\
  &\quad\underbrace{q_{\mathrm{stat}}\!\cdot\!\dk}_{\NumEqFourPureK\,(\text{key shift})}
      + \underbrace{\dq\!\cdot\!k_{\mathrm{stat}}}_{\NumEqFourPureQ\,(\text{query shift})} \\[2pt]
  &\quad+ \underbrace{\dq\!\cdot\!\dk}_{\mathclap{\mathbf{\NumEqFourSynergy}\,(\text{co-alignment})}}.
\end{aligned}
\label{eq:bilinear-decomp}
\end{equation}
Isolated key or query shifts misalign subspaces, whereas joint cross-layer rotation locks them onto a shared subspace, driving positive synergy in every model ($\NumEqFourSynergyMin$ to $\NumEqFourSynergyMax$~nats).
A shift-invariant nine-head margin interaction confirms this synergy ($\NumEqFourMarginCrossInter$~nats; \cref{app:eq4-gauge}).
Repair thus requires cross-layer Q/K-composition \citep{elhage2021mathematical}, explaining how shifted queries over unrefreshed keys destabilize mixed caches (\cref{sec:kv_online}).

\begin{figure*}[t]
\centering
\IfFileExists{figures/fig4.pdf}{%
  \includegraphics[width=\textwidth]{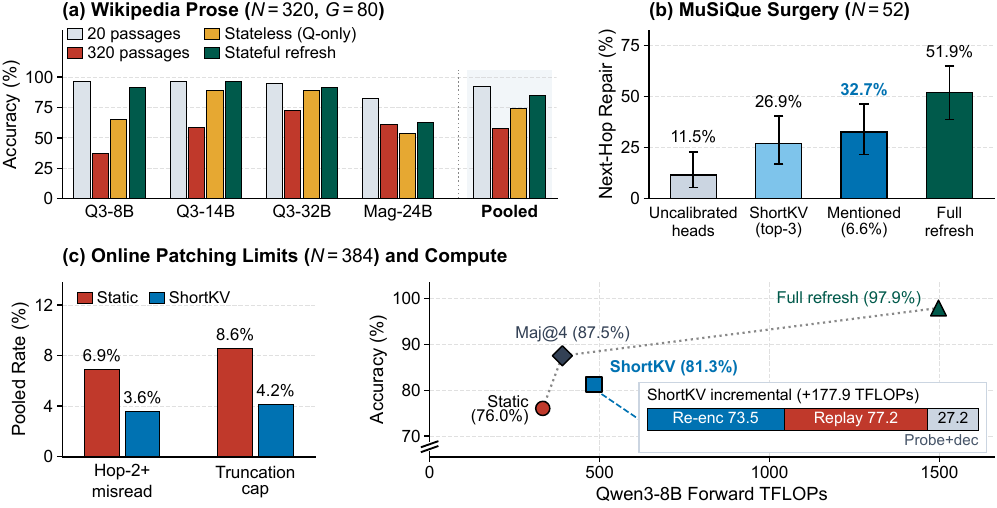}%
}{%
  \fbox{\parbox{0.96\textwidth}{\centering\vspace{2.4em}\textit{[Missing \texttt{figures/fig4.pdf}]}\vspace{2.4em}}}%
}
\caption{\textbf{Prose transfer and online patching limits (\ShortKV{}).}
\textbf{(a)}~Wikipedia prose ($20 \to 320$ passages, $\nsamp{=}320$, $\nclust{=}80$; full-set bars; EM and diverse split in \cref{app:d-p1}).
\textbf{(b)}~\textsc{MuSiQue} surgery ($\nsamp{=}\NumBTwoPooledN$, $95\%$ Wilson CIs; rollback in \cref{app:d-b2-musique}).
\textbf{(c)}~Online \ShortKV{} on tables ($\nsamp{=}\NumTabOnePooledN$) and \QwenEight{} compute frontier ($\nsamp{=}96$; broken Y-axis $\ge 70\%$, $306.4$-TFLOP prefill; \cref{app:p2_compute}).}
\label{fig:generalization}
\end{figure*}

\paragraph{Why query rotation requires an active reasoning span.}
Overwriting mentioned rows without replay ($w{=}1$) collapses repair to $\NumBOneSpanOneAcc\%$ (none on \textsc{Qwen3}; $\NumBOneRrSpanOneAcc\%$ even under full refresh).
Decomposing $\dq$ shows why: single-token propagation yields only $\NumBOneSpanOneDirSyn$~nats of the full synergy, while the rest builds across prior reasoning tokens.
Extending trailing replay to $w{=}64$ lifts pooled repair to $\NumBOneSpanSixtyFourAcc\%$---already $\NumBOneMagSpanSixtyFourAcc\%$ on compact-trace \Magistral{}---at a small fraction of full replay cost.
Stratifying trailing replay windows on repairable branches reveals a sharp hop-onset step: repair is $4.7\%$ when $w$ misses the bridge's last mention and $24.9\%$ when short of its first, jumping to $93.9\%$ once $w$ covers onset, nearly restoring full-replay query alignment (\cref{app:c-b1-span}).
Retroactive patching thus requires suffix replay, while native refresh can trigger \emph{directly} at hop onset.

\paragraph{Frozen late values reveal depth-dependent poisoning (\cref{tab:kv_matrix} Row~5).}
Updating early $K{+}V$ and late $K$ while freezing late $V$ recovers $\NumTabTwoMagStaticVAcc\%$ on \Magistral{} and $\NumTabTwoFourteenBStaticVAcc\%$ on \QwenFourteen{}, showing static late values retain answers.
Yet repair weakens on \QwenEight{} and plunges $\NumTabTwoThirtyTwoBReversalPP\pp$ below early-only to $\NumTabTwoThirtyTwoBStaticVAcc\%$ on the deepest $64$-layer \QwenThirtyTwo{}.
Larger key rotation on \textsc{Qwen3} ($46.4^{\circ}$--$48.0^{\circ}$ vs.\ $29.8^{\circ}$ on \Magistral{}) tracks this split: refreshed late keys match queries at $\lsplit$, yet feed off-manifold static values to deeper heads (\mbox{\cref{app:c-32b-heads,app:c-b1-span}}), requiring paired $K{+}V$.

\section{Prose Transfer and Patching Limits}
\label{sec:generalization}

Do static-KV dilution and sparse $K{+}V$ repair hold in natural prose, and what limits regex-free patching?
We test transfer on Wikipedia prose and non-templated \textsc{MuSiQue}, then probe training-free online routing.

\subsection{Free-Text Prose and General-Domain Transfer}
\label{sec:gen_prose}

Natural prose reproduces the static-KV bottleneck without tables (\cref{fig:generalization}a).
Expanding Wikipedia prompts from $20$ to $320$ disjoint passages cuts pooled accuracy from $\NumPonePooledTwentyAcc\%$ to $\NumPonePooledVanAcc\%$, mirroring strict SQuAD EM drops \citep{rajpurkar2016squad} and lengthening solved \textsc{Qwen3} traces while \Magistral{} stays flat.
Stateful refresh lifts accuracy to $\NumPonePooledCpAcc\%$ ($+\NumPonePooledCpGainQoPP\pp$ over stateless); on \QwenEight{}/\QwenFourteen{}, repeated stateless re-encoding yields no extra gain, trailing stateful refresh by $\NumBThreeFourteenBCpVsIsoDeltaPP$--$\NumBThreeEightBCpVsIsoDeltaPP\pp$.
On \Magistral{}, stateful refresh restores full-set hop-3 retrieval to its $20$-passage ceiling ($83.8\% \to 98.8\%$), though overall accuracy barely moves due to off-by-one counting errors on repeated-relation templates (rising $\NumPoneMagNonThreeFVanAcc\% \to \NumPoneMagNonThreeFCpAcc\%$ on the $54$ diverse chains; \cref{app:d-p1}).

Sparse $K{+}V$ repair also transfers beyond templated chains to non-templated \textsc{MuSiQue} reading comprehension \citep{trivedi2022musique} in \cref{fig:generalization}b.
On \QwenEight{}/\QwenFourteen{} hop failures, refreshing only the mentioned paragraphs recovers nearly two-thirds of full refresh's $\NumBTwoPoolReReadHopRep\%$ ceiling, driven by $\NumBTwoPoolSparseSyn$~nats of bilinear synergy.
Rollback inside full refresh destroys $\NumBTwoPoolRollbackMentPct\%$ vs.\ $\NumBTwoPoolRollbackRandPct\%$ for random sets (\mbox{\cref{app:d-musique,app:d-b2-musique}}).

\subsection{Zero-Regex Routing and Patching Limits}
\label{sec:gen_shortkv}

Free-text deployment cannot rely on entity regexes to pick which context to refresh, yet static retrieval heads retain a strong routing signal.
\ShortKV{} (\cref{alg:shortkv}, \cref{tab:app-e-p2a}) operationalizes this signal without task tuning: it scores candidate units over the trailing $32$ tokens via the nine frozen \textsc{GraphWalks} heads, re-encodes the prompt header, partial trace, and top-scoring units in a compact buffer, writes $K{+}V$ back at original RoPE indices, and replays the suffix.
Transferred zero-shot to \textsc{MuSiQue}, those frozen heads locate the gold paragraph at $\NumBTwoPoolCalibVsUhRThreeShortX\times$ the top-$3$ rate of uncalibrated upper-half heads and deliver $\NumBTwoPoolShortKvVsUhX\times$ higher next-hop repair (\cref{fig:generalization}b).
Offline on our table failures, the same heads rank the target row in the top~$1.5\%$ on nearly all cases and lift compact-buffer $K{+}V$ repair to $\NumPtwoACalibNineRepairPct\%$ versus $\NumPtwoAUpperHalfRepairPct\%$ for uncalibrated heads.

As a four-model online diagnostic probe (\cref{fig:generalization}c), \ShortKV{} significantly halves hop-2+ lookup misreads and length-cap truncations (both $\pholm{=}0.012$), while periodic-trigger regressions mute pooled accuracy gains ($\NumSecFiveVanAcc\% \to \NumPtwoBOnlineAcc\%$, $p{=}0.065$).
On \QwenEight{}, this external wrapper runs $\NumPtwoBCheaperThanFullX\times$ cheaper than full refresh, yet remains Pareto-dominated by static majority voting (\texttt{Maj@4}; \citealp{wang2023selfconsistency}) in both accuracy and forward compute (\cref{fig:generalization}c, right).
However, extra sampling hits a frozen-cache ceiling because every independent rollout attends over the same stale prefill keys: $\NumMajBlindTotal/96$ items are $0/16$ blind spots capping \texttt{Oracle Pass@16} at $92.7\%$, whereas single-rollout stateful refresh cures $\NumMajBlindCtCured/\NumMajBlindTotal$ to reach $97.9\%$ overall, while zero-regex \ShortKV{} already unlocks $\NumMajBlindShortKvCured/\NumMajBlindTotal$ of those zero-hit items (\mbox{\cref{app:e-pareto}}).

Two barriers from \cref{sec:kv_channel} cap external patching.
First, periodic polling causes over-triggering and mixed-cache mismatch per \cref{eq:bilinear-decomp}, rescuing $\NumPtwoBRescued$ failures while breaking $\NumPtwoBHarmed$ solved items.
Second, retroactive suffix replay rivals or exceeds re-encoding the compact buffer itself across \textsc{Qwen3} (\cref{fig:generalization}c; \cref{app:p2_compute}), pointing toward native in-loop refresh at hop onset.

\section{Related Work}
\label{sec:related_work}

\paragraph{Long-context interference and test-time reasoning.}
Prior work links long-context decay to position \citep{liu2024lost}, hard distractors and multi-hop tracing \citep{hsieh2024ruler}, and non-literal lookup \citep{modarressi2025nolima}.
\citet{du2025context} show pure-length reasoning decay despite intact verbatim retrieval, while \citet{liu2026length} shows on single-hop lookup that neutral filler is nearly lossless whereas same-key conflicts drive context rot.
In reasoning models, distractors trigger inverse test-time scaling---countered by rationale-aware RL, not KV repair \citep{lee2026lost}---and shorten traces \citep{rodionov2026reasoningshift}, distinct from general overthinking \citep{chen2025donotthink,wang2025nowait}.
Extending \citet{liu2026length} to matched-length multi-hop reasoning, we isolate candidate count, separate trace-length shifts from shared KV decay, and localize the channel via causal surgery.

\paragraph{Softmax dispersion and attention scaling.}
\citet{velickovic2025softmax} prove universal asymptotic $\Theta(1/n)$ softmax dispersion and propose entropy-adaptive scaling, \citet{bansal2025qttt} formalize static-attention score dilution and thinking saturation, and \citet{wu2025retrieval} identify sparse retrieval heads.
Length schedules like \texttt{YaRN} \citep{peng2024yarn} and \texttt{SSMax} \citep{nakanishi2025ssmax} rescale logits by length, while \texttt{DySCO} \citep{ye2026dysco} selects top-$p$ tokens via retrieval heads with a uniform $+\log\beta$ bias.
\Cref{thm:main} derives an asymptotic score-spread law (validated at finite $\ndist$) separating tail dilution from peak distraction. \Cref{cor:sharpening} shows length schedules fail at equal length and uniform sharpening collapses target mass when $\margin < 0$, so uniform frozen-KV boosting preserves negative margins among co-selected rivals without sparse $K{+}V$ refresh (\cref{sec:theory,sec:kv_channel}).

\paragraph{Rereading, KV composition, and stateful memory.}
Prefill rereading strengthens question/prompt encoding \citep{xu2024rereading,leviathan2025prompt} without updating bridge keys, while iterative RAG \citep{trivedi2023ircot,jiang2023flare,jin2025searchr1} re-queries external corpora in text rather than fixing in-window KV staleness.
\textsc{Trace as State} \citep{zou2026trace} prepends first-pass traces before context on a fresh pass; we localize in-place repair to a $\NumTabTwoNamedPctShort\%$ \mbox{cross-layer} $K{+}V$ channel through Q/K-composition \citep{elhage2021mathematical}, an in-context counterpart to layer-depth bottlenecks \citep{biran2024hopping}.
Static eviction \citep{li2024snapkv}, query-aware selection \citep{tang2024quest,yuan2025nsa}, and trained memory reselection/pooling (\texttt{PReM}; \citealp{yu2026prem}) leave context KV unrewritten, whereas \citet{guan2026sparse} undo sparse-attention drift.
Dynamic prefill recomputation (\texttt{CacheBlend}; \citealp{yao2025cacheblend}) and composable KV caches \citep{li2026notes} target prefill equivalence rather than decode-time refresh; \texttt{LUMEN} \citep{dejong2023lumen} fine-tunes encoder--decoder weights, while \texttt{qTTT} \citep{bansal2025qttt} freezes KV and updates query weights via test-time gradients.
Our co-alignment constraints thus link looped models \citep{giannou2023looped,xie2026frozenkv} and fast-weight memory \citep{sun2025ttt,behrouz2025titans} to native sparse $K{+}V$ rewriting during long-chain inference rather than static caching.

\section{Conclusion and Limitations}
\label{sec:conclusion}

Thinking longer cannot fix a memory that was only read once.
Across equal-length controls, scaling theory, and sparse KV surgery, multi-hop reasoning degrades with candidate count rather than length, as stale distractors dilute attention and frozen keys misalign with mid-chain queries across tables and prose.
Extra sampling still stalls on frozen-cache blind spots that single-rollout refresh cures beyond \texttt{Oracle Pass@16} (\cref{sec:gen_shortkv}).

Our masking, layer-split, and replay ablations expose a sharp constraint: query-aware selection cannot rescue frozen keys; updating one layer half, or only keys or values, breaks cross-layer alignment; and zero-replay overwrites fail since alignment builds across the active span.
External wrappers therefore trade trigger lag against retroactive replay cost, pointing toward native in-loop sparse $K{+}V$ refresh triggered directly at hop onset during long-chain decoding---avoiding both penalties at bounded cache size.

\paragraph{Limitations.}
\begin{enumerate}[label=(\arabic*),leftmargin=*,itemsep=2pt,topsep=2pt]
  \item \textbf{Model scope and external wrapper limits.}
  Causal surgery covers four dense $8\text{B}$--$32\text{B}$ models across two families, while scaling spans nine models across four; extending interventions to larger or alternative architectures and replacing our diagnostic external \ShortKV{} wrapper with native in-loop refresh remain future work (\cref{sec:gen_shortkv,app:e-pareto}).
  \item \textbf{Prose scaling controls.}
  Equal-length, target-pinned controls cover our relation-table suite, whereas free-text Wikipedia prose scales passage count naturally; stateful vs.\ stateless refresh is compared at identical $320$-passage length (\cref{app:d-p1}).
  \item \textbf{General-domain scope.}
  Non-templated \textsc{MuSiQue} surgery evaluates two \textsc{Qwen3} scales; full KV refresh alone repairs $\NumBTwoPoolReReadHopRep\%$ of hop failures, establishing cache staleness as a major though not sole error source alongside non-KV reasoning errors (\cref{app:d-b2-musique}).
\end{enumerate}

\needspace{12\baselineskip}
\flushbottom
\section*{Impact Statement}
This paper diagnoses an architectural and mechanistic bottleneck in long-context multi-hop reasoning across open-weight language models using public academic benchmarks.
Our findings clarify why scaling test-time reasoning alone does not eliminate static-cache lookup errors and motivate more factual, compute-efficient memory designs for future models.
Because all experiments analyze existing checkpoints on public datasets without releasing new capabilities or sensitive data, we do not anticipate negative societal or dual-use risks beyond standard considerations for language model deployment.

\section*{AI Disclosure Statement}
Generative AI tools were used as coding, literature-search, consistency-checking, and copy-editing assistants.
All research ideas, mathematical proofs, experimental runs, numerical analyses, primary-source citations, and claims were conceived and independently verified by the authors against raw logs and original sources; the reasoning models studied are evaluated solely as open-weight experimental subjects under deterministic, non-LLM scoring pipelines.

\bibliography{refs}
\bibliographystyle{icml2027}

\clearpage
\appendix
\crefalias{section}{appendix}
\crefalias{subsection}{appendix}
\onecolumn
\raggedbottom
\numberwithin{table}{section}
\numberwithin{figure}{section}
\numberwithin{equation}{section}
\renewcommand{\theHtable}{\thesection.\arabic{table}}
\renewcommand{\theHfigure}{\thesection.\arabic{figure}}
\renewcommand{\theHequation}{\thesection.\arabic{equation}}
\renewcommand{\topfraction}{0.90}
\renewcommand{\bottomfraction}{0.85}
\renewcommand{\textfraction}{0.08}
\renewcommand{\floatpagefraction}{0.78}

\section*{\Large Appendix}
\addcontentsline{toc}{section}{Appendix}
\noindent\fcolorbox{black!18}{RowSummary}{%
  \parbox{\dimexpr\textwidth-2\fboxsep-2\fboxrule\relax}{%
    \small
    \textbf{Appendix Contents}\vspace{3pt}
    \begin{itemize}[leftmargin=1.4em,itemsep=2pt,topsep=1pt,parsep=0pt]
      \item \hyperref[app:a]{\textbf{Appendix~\ref*{app:a}: Extended Single-Question Scaling, Decoding Controls, and Cluster Statistics}} --- Full scaling ladders, 8-test Holm--Bonferroni control ledger, \texttt{NoWait}/$T{=}0.6$ and \textsc{GraphWalks} ladders, claim extraction protocol, and paired thinking-length shifts.
      \item \hyperref[app:theory]{\textbf{Appendix~\ref*{app:theory}: Proofs and Extended Attention-Scaling Diagnostics}} --- Disambiguated notation table, complete proofs of \cref{thm:main} and \cref{cor:sharpening}, finite-$\ndist$ Gaussian validation, macro-vs.-micro attribution table, and gauge-invariant \cref{eq:bilinear-decomp} checks.
      \item \hyperref[app:c]{\textbf{Appendix~\ref*{app:c}: Full Causal KV Replacement Matrices, Per-Head Diagnostics, and Online Refresh}} --- 9-arm surgical ledger with within-arm $\AUROC$, \QwenThirtyTwo{} \texttt{L45}--\texttt{L54} static-$V$ poisoning audit, minimal-span replay sweep, online sparse refresh logs, and static-KV masking and $\beta$-sharpening baselines.
      \item \hyperref[app:d]{\textbf{Appendix~\ref*{app:d}: Wikipedia Prose Ledger and General-Domain \textsc{MuSiQue} Evaluation}} --- Full 4-model Wikipedia prose tables, iso-compute stateless control, online \textsc{MuSiQue} rollout audit, and offline paragraph-level sparse $K{+}V$ surgery.
      \item \hyperref[app:e]{\textbf{Appendix~\ref*{app:e}: Zero-Regex Short-Buffer Compute Anatomy and Majority-Voting Pareto Analysis}} --- Offline/online \ShortKV{} ledger, exact forward FLOPs decomposition, sparse refresh and \ShortKV{} pseudocode, and \QwenEight{} \texttt{Maj@4/8/16} Pareto frontier.
      \item \hyperref[app:f]{\textbf{Appendix~\ref*{app:f}: Reproducibility Protocol and Representative Reasoning Traces}} --- Model checkpoints, statistical tests, control invariants, and verbatim surgical and blind-spot recovery reasoning traces.
    \end{itemize}
  }%
}
\vspace{8pt}

\section{Extended Single-Question Scaling, Decoding Controls, and Cluster Statistics}
\label{app:scaling_stats}\label{app:a}

This appendix provides the single-question ledgers backing \Cref{sec:scaling} and \Cref{tab:main_controls}: full scaling ladders, table-level intraclass correlation ($\mathrm{ICC}$), and the 8-test Holm--Bonferroni control ledger (\Cref{app:a-staircase}); decoding controls (\texttt{NoWait}, $T{=}0.6$) and the cross-task \textup{\textsc{GraphWalks}} ladder (\Cref{app:a-controls}); the claim extraction protocol (\Cref{app:a-parser}); and the complete paired Both-Correct Uncapped (BCU) thinking-length shift and causal compression ledger (\Cref{app:a-bcu}). All values are computed directly from raw logs.

\subsection{Full Scaling Ladders, Joint 8-Test Holm--Bonferroni Ledger, and Scale Reconciliation}
\label{app:a-staircase}\label{app:a-holm}

All primary runs decode each question independently from a shared table prefill under deterministic greedy BF16 generation ($\texttt{max\_new\_tokens}=3{,}072$). Because each table hosts $8$ questions from one entity pool, all CIs and tests treat tables as the unit of clustering ($\nclust$ clusters; following the shared-context clustering principle of \citealp{miller2024adding}): nonparametric $20{,}000$-draw cluster bootstrap 95\% CIs (used in place of asymptotic analytic SEs given modest $\nclust$), exact DP cluster Wilcoxon signed-rank tests \citep{wilcoxon1945}, uncentered cluster-sum McNemar score tests ($Z = \sum_g d_g / \sqrt{\sum_g d_g^2}$ over cluster discordant nets $d_g$; a null-moment clustered McNemar statistic, cf.\ \citealp{obuchowski1998comparison}), cluster arm-swap randomization for Hop-2+ misreads (exact $2^{G_{\mathrm{act}}}$ enumeration for $\le 16$ active clusters, and otherwise $50{,}000$-draw Monte Carlo using the valid $(b{+}1)/(M{+}1)$ upper-bound $p$-value; \citealp{phipson2010permutation}), and step-down Holm--Bonferroni adjustment \citep{holm1979simple}.

On our 2WikiMultiHopQA-derived 3-hop relation-table suite (extending 2-hop dev evidence chains from \citealp{ho20202wiki}), \QwenEight{}, \QwenFourteen{}, and \QwenThirtyTwo{} span $\ncand \in \{60, 500, 1{,}000\}$ across $\nclust = 24$ disjoint tables ($\nsamp = 192$: pre-fixed $12$ held-out + $12$ expansion tables; at $1\mathrm{k}$, the $12$-table holdout is modestly harder, $76.0\% / 85.4\% / 85.4\%$ vs.\ $79.7\% / 89.1\% / 87.0\%$); \Magistral{} spans $\ncand \in \{60, 500, 1{,}000, 2{,}000\}$ on the $12$ held-out tables. Expanding $\ncand = 60 \to \text{High}$ causes cluster-significant drops across all four models (\QwenEight{} $-\NumTabOneEightBDropPP\pp$, $\pholm = 7.63 \times 10^{-6}$; \QwenFourteen{} $-\NumTabOneFourteenBDropPP\pp$, $\pholm = 3.05 \times 10^{-5}$; \QwenThirtyTwo{} $-\NumTabOneThirtyTwoBDropPP\pp$, $\pholm = 2.72 \times 10^{-5}$; and \Magistral{} $-\NumTabOneMagDropPP\pp$, $\pholm = 1.95 \times 10^{-3}$), with near-zero accuracy $\mathrm{ICC} \in [-0.095, +0.054]$ (\Cref{tab:app-a-staircase}a).

Two accounting notes govern \Cref{tab:app-a-staircase}b (\Cref{tab:main_controls}, $\nclust = 12$ holdout tables/model, pooled $\nsamp = 384$):
\begin{enumerate}[label=(\arabic*),leftmargin=1.6em,itemsep=2pt,topsep=2pt]
  \item \textbf{Exact Wilcoxon floor:} At $\nclust = 12$, the exact two-sided cluster Wilcoxon floor is $2/2^{12} = 4.88 \times 10^{-4}$ (rising to $2/2^{10} = 1.95 \times 10^{-3}$ when $2$ tables tie, making $\pholm < 0.01$ unattainable at top ranks of an 8-test family: $8 \times 1.95 \times 10^{-3} = \NumIsoThirtyTwoBHolmP$, $*$; both pooled contrasts survive 2-test Holm at $p < 0.01$, $**$: $\pholm = \NumTabOnePooledPadHolmP$ and $\NumTabOnePooledRepHolmP$).
  \item \textbf{Scale reconciliation:} \Cref{tab:main_controls} constructs \QwenEight{} equal-length controls at $\ncand = 500$, where its $12$-table holdout accuracy ($\NumIsoEightBHighAcc\%$; H2P-first $\NumIsoEightBHighErr\%$) closely matches \QwenFourteen{} and \QwenThirtyTwo{} ($\NumIsoFourteenBHighAcc\%$) for balanced control pooling (pooled \ArmHigh{} $\NumTabOnePooledHighAcc\%$ / $\NumTabOnePooledHighErr\%$, $46/701$), whereas \Cref{sec:kv_channel,sec:generalization} and \Cref{tab:app-a-8kcap} evaluate all \textup{\textsc{Qwen3}} models uniformly at $\ncand = 1{,}000$ (\QwenEight{} $76.0\%$ / $6.25\%$; pooled \ArmVan{} $\NumSecFiveVanAcc\%$ / $\NumSecFiveVanErr\%$, $48/695$).
\end{enumerate}

\begin{table}[htbp]
\centering
\caption{\textbf{Complete single-question 2WikiMultiHopQA scaling ladder and Holm--Bonferroni control ledger.} Top: full scaling ladder ($24$T = full $24$-table suite, $12$T = $12$ held-out tables; H2P-1st / H2P-All = hop-2+ first-pass / all-attempt lookup misread rate). Bottom: joint 8-test step-down Holm--Bonferroni ledger for equal-length controls in \Cref{tab:main_controls} ($\nclust = 12$ holdout tables/model, pooled $\nsamp = 384$; Pad = \ArmPad{}, Rep = \ArmRep{}; Resc./H.\ = rescued/harmed; McN.\ = cluster-sum McNemar $p$; $\Delta$H2P = H2P-1st shift). Brackets report table-clustered 95\% bootstrap CIs; stars reflect $\pholm$ ($*$: $p < 0.05$, $**$: $p < 0.01$; ns otherwise).}
\label{tab:app-a-staircase}\label{tab:app-a-holm8}
\footnotesize
\renewcommand{\arraystretch}{1.06}
\setlength{\tabcolsep}{2.5pt}
\begin{tabular}{@{}llccccccc@{}}
\toprule
\multicolumn{9}{@{}l}{\textit{(a) Complete Single-Question Scaling Ladder (greedy BF16, \textup{\texttt{max\_new\_tokens}} $= 3{,}072$)}} \\
\midrule
Model & Tier $\ncand$ & $\nsamp\,(\nclust)$ & Acc \% [95\% CI] & Cap \% & H2P-1st \% ($k/n$) & H2P-All & \thinktag{} & $\mathrm{ICC}$ \\
\midrule
\QwenEight     & $60$ (24T)   & $192\,(24)$ & $\NumTabOneEightBLowAcc$ $[100.0, 100.0]$    & $0.0$  & $\NumTabOneEightBLowErr$ ($0/380$)  & $2.39$  & $397.7$ & $+0.000$ \\
\QwenEight     & $500$ (24T)  & $192\,(24)$ & $88.0$ $[82.3, 93.2]$                        & $9.4$  & $3.28$ ($12/366$)                   & $5.50$  & $699.3$ & $+0.054$ \\
\QwenEight     & $1\mathrm{k}$ (24T) & $192\,(24)$ & $\NumTabOneEightBHighAcc$ $[75.0, 84.4]$ & $10.9$ & $\NumTabOneEightBHighErr$ ($17/356$) & $7.77$  & $807.6$ & $-0.040$ \\
\addlinespace[2.5pt]
\QwenFourteen  & $60$ (24T)   & $192\,(24)$ & $\NumTabOneFourteenBLowAcc$ $[98.4, 100.0]$  & $0.5$  & $\NumTabOneFourteenBLowErr$ ($0/381$) & $0.98$ & $335.8$ & $+0.000$ \\
\QwenFourteen  & $500$ (24T)  & $192\,(24)$ & $93.8$ $[91.1, 96.4]$                        & $4.2$  & $0.57$ ($2/351$)                    & $1.90$  & $459.4$ & $-0.064$ \\
\QwenFourteen  & $1\mathrm{k}$ (24T) & $192\,(24)$ & $\NumTabOneFourteenBHighAcc$ $[84.4, 92.7]$ & $3.1$ & $\NumTabOneFourteenBHighErr$ ($18/349$) & $7.34$ & $498.5$ & $-0.011$ \\
\addlinespace[2.5pt]
\QwenThirtyTwo & $60$ (24T)   & $192\,(24)$ & $\NumTabOneThirtyTwoBLowAcc$ $[98.4, 100.0]$ & $0.0$  & $\NumTabOneThirtyTwoBLowErr$ ($0/377$) & $0.49$ & $318.1$ & $+0.000$ \\
\QwenThirtyTwo & $500$ (24T)  & $192\,(24)$ & $88.5$ $[83.3, 93.2]$                        & $10.4$ & $1.68$ ($6/358$)                    & $2.33$  & $660.6$ & $+0.038$ \\
\QwenThirtyTwo & $1\mathrm{k}$ (24T) & $192\,(24)$ & $\NumTabOneThirtyTwoBHighAcc$ $[84.4, 89.6]$ & $7.3$ & $\NumTabOneThirtyTwoBHighErr$ ($9/354$) & $4.94$ & $657.6$ & $-0.095$ \\
\addlinespace[2.5pt]
\Magistral     & $60$ (12T)   & $96\,(12)$  & $\NumTabOneMagLowAcc$ $[88.5, 97.9]$         & $5.2$  & $\NumTabOneMagLowErr$ ($1/192$)     & $0.51$  & $397.7$ & $-0.006$ \\
\Magistral     & $500$ (12T)  & $96\,(12)$  & $83.3$ $[78.1, 88.5]$                        & $6.3$  & $0.53$ ($1/187$)                    & $0.53$  & $425.3$ & $-0.065$ \\
\Magistral     & $1\mathrm{k}$ (12T) & $96\,(12)$ & $77.1$ $[70.8, 83.3]$                      & $9.4$  & $4.84$ ($9/186$)                    & $5.82$  & $495.0$ & $-0.055$ \\
\Magistral     & $2\mathrm{k}$ (12T) & $96\,(12)$ & $\NumTabOneMagHighAcc$ $[61.5, 78.1]$      & $5.2$  & $\NumTabOneMagHighErr$ ($16/171$)   & $9.36$  & $332.1$ & $-0.014$ \\
\midrule
\multicolumn{9}{@{}l}{\textit{(b) Joint 8-Test Step-Down Holm--Bonferroni Ledger for Equal-Length Controls (\Cref{tab:main_controls}, $\nclust = 12$ Holdout Tables)}} \\
\midrule
Model & Ctrl ($\ncand$) & Resc./H. & $\Delta$Acc pp [95\% CI] & Wilc.\ $p$ & $\pholm$ & McN.\ $p$ & $\Delta$H2P & $p_{\mathrm{swap}}$ \\
\midrule
\QwenEight     & Pad ($500$)         & $15/0$  & $+15.62$ $[+8.33, +23.96]$  & $0.00781$ & $0.0313^{*}$ & $0.0090$ & $-4.95$ & $0.0039$ \\
\QwenEight     & Rep ($500$)         & $12/9$  & $+3.12$ $[-3.12, +9.38]$    & $0.56250$ & $0.5625$ (ns) & $0.3657$ & $-2.84$ & $0.2031$ \\
\addlinespace[2pt]
\QwenFourteen  & Pad ($1\mathrm{k}$) & $14/0$  & $+14.58$ $[+8.33, +22.92]$  & $0.00195$ & $0.0156^{*}$ & $0.0082$ & $-8.57$ & $0.0010$ \\
\QwenFourteen  & Rep ($1\mathrm{k}$) & $13/3$  & $+10.42$ $[+3.12, +19.79]$  & $0.03516$ & $0.1055$ (ns) & $0.0412$ & $-6.47$ & $0.0020$ \\
\addlinespace[2pt]
\QwenThirtyTwo & Pad ($1\mathrm{k}$) & $14/1$  & $+13.54$ $[+9.38, +17.71]$  & $0.00195$ & $\NumIsoThirtyTwoBHolmP^{*}$ & $0.0029$ & $-2.94$ & $0.0020$ \\
\QwenThirtyTwo & Rep ($1\mathrm{k}$) & $14/2$  & $+12.50$ $[+8.33, +16.67]$  & $0.00195$ & $\NumIsoThirtyTwoBHolmP^{*}$ & $0.0027$ & $-2.93$ & $0.0176$ \\
\addlinespace[2pt]
\Magistral     & Pad ($2\mathrm{k}$) & $22/3$  & $+19.79$ $[+11.46, +29.17]$ & $0.00391$ & $0.0195^{*}$ & $0.0066$ & $-9.36$ & $0.0005$ \\
\Magistral     & Rep ($2\mathrm{k}$) & $17/6$  & $+11.46$ $[+0.00, +20.83]$  & $0.10156$ & $0.2031$ (ns) & $0.0705$ & $-8.30$ & $0.0005$ \\
\midrule
\rowcolor{RowSummary}
\textbf{Pooled} & \textbf{Pad ($384$)} & $\mathbf{65/4}$  & $\mathbf{+\NumTabOnePooledPadGainPP}$ $[+12.50, +19.53]$ & $4.9{\times}10^{-4}$ & ${\tighttimes{\NumTabOnePooledPadHolmP}}^{**}$ & $0.0012$ & $-6.43$ & $4.9{\times}10^{-4}$ \\
\rowcolor{RowSummary}
\textbf{Pooled} & \textbf{Rep ($384$)} & $\mathbf{56/20}$ & $\mathbf{+\NumTabOnePooledRepGainPP}$ $[+5.47, +13.02]$  & $2.9{\times}10^{-3}$ & ${\NumTabOnePooledRepHolmP}^{**}$ & $0.0047$ & $-5.11$ & $9.8{\times}10^{-4}$ \\
\bottomrule
\end{tabular}

\vspace{3pt}
\begin{minipage}{\textwidth}
\scriptsize
\emph{Notes.} 12T holdout subset at $\ncand{=}1\mathrm{k}$ ($\nsamp{=}96$): \QwenEight{} $76.0\%$ $[69.8, 82.3]$, cap $14.6\%$, H2P-1st $6.25\%$ ($11/176$), H2P-All $9.71\%$, \thinktag{} $973.3$, \mbox{$\mathrm{ICC}{=}{-}0.064$}; \QwenFourteen{} $\NumIsoFourteenBHighAcc\%$ $[78.1, 91.7]$, cap $5.2\%$, H2P-1st $\NumIsoFourteenBHighErr\%$ ($15/175$), H2P-All $12.11\%$, \thinktag{} $584.8$, \mbox{$\mathrm{ICC}{=}{+}0.008$}; \QwenThirtyTwo{} $\NumIsoThirtyTwoBHighAcc\%$ $[81.2, 89.6]$, cap $9.4\%$, H2P-1st $\NumIsoThirtyTwoBHighErr\%$ ($6/173$), H2P-All $4.79\%$, \thinktag{} $775.7$, \mbox{$\mathrm{ICC}{=}{-}0.095$}. Pooled \ArmRep{} hits the token cap on $27/384$ ($7.03\%$) traces, yielding $\NumTabOnePooledRepUncapAcc\%$ ($347/357$) uncapped accuracy.
\end{minipage}
\end{table}

\needspace{4\baselineskip}
\subsection{Decoding-Confound Controls (\texorpdfstring{\texttt{NoWait}, $T{=}0.6$}{NoWait, T=0.6}) and Cross-Task \textup{\textsc{GraphWalks}} Ladder}
\label{app:a-controls}

To rule out greedy loop or reflection-token confounds, \Cref{tab:app-a-decoding}a evaluates \texttt{NoWait} decoding \citep{wang2025nowait} (masking reflection triggers such as \texttt{Wait} and \texttt{Hmm}) and $T{=}0.6$ sampling (top-$p{=}0.95$). \texttt{NoWait} eliminates caps ($10.9\% \to 0.5\%$ on \QwenEight{} $1\mathrm{k}$; $5.2\% \to 0.0\%$ on \QwenFourteen{}) and cuts \thinktag{} by $41.8\%$--$51.7\%$ on \textup{\textsc{Qwen3}} ($10.2\%$ on \Magistral{}), yet leaves Hop-2+ first-pass misreads nearly unchanged ($4.78\% \to 3.95\%$; $8.57\% \to 8.33\%$; $9.36\% \to 9.47\%$); \ArmCT{} still beats \texttt{NoWait} on \QwenEight{} $1\mathrm{k}$ by $+10.94\pp$ ($98.4\%$ vs.\ $87.5\%$, $22{:}1$, $p = 3.05 \times 10^{-5}$), and $T{=}0.6$ reproduces the full cliff ($98.4\% \to 80.2\%$, $-18.23\pp$, $p = 1.53 \times 10^{-5}$).

\Cref{tab:app-a-decoding}b pairs these with our nested synthetic \textup{\textsc{GraphWalks}}-format BFS retrieval-head scaling ladder (adapted from \citealp{openai2025graphwalks}; $96$ items $\times$ $9$ heads): expanding $\ncand = 60 \to 2{,}000$ drives mean 9-head margins negative on all four models and expands long-tail attention $3.3\times$--$7.7\times$, tracking 2Wiki Hop-2+ misreads across the $13$ matched model-tier cells (pooled descriptive $r = \NumCrossTaskThirteenR$, $p = 9.04 \times 10^{-4}$ for tail mass vs.\ H2P-first; $r = -0.8220$, $p = 5.65 \times 10^{-4}$ for margin; $r = 0.8782$, $p = 7.86 \times 10^{-5}$ for H2P-all).

\begin{table}[htbp]
\centering
\caption{\textbf{Decoding-confound controls and cross-task retrieval-head scaling ladder.} Top: decoding controls on 2WikiMultiHopQA (greedy \ArmVan{} in \Cref{tab:app-a-staircase}a; H2P-1st / H2P-All denote hop-2+ first-pass and all-attempt lookup misread rates). Bottom: cross-task \textup{\textsc{GraphWalks}} retrieval-head scaling ladder ($96$ items $\times$ $9$ heads).}
\label{tab:app-a-decoding}\label{tab:app-a-gw}
\footnotesize
\renewcommand{\arraystretch}{1.00}
\setlength{\tabcolsep}{4.2pt}
\begin{tabular}{@{}llcccccc@{}}
\toprule
\multicolumn{8}{@{}l}{\textit{(a) Decoding-Confound Controls (\textup{\texttt{NoWait}}, $T{=}0.6$) and 24T Re-Encoding References}} \\
\midrule
Model & Cond.\ (Scope, $\ncand$) & $\nsamp\,(\nclust)$ & Acc \% [95\% CI] & Cap \% & H2P-1st \% ($k/n$) & H2P-All & \thinktag{} \\
\midrule
\QwenEight    & \texttt{NoWait} (24T, $60$)    & $192\,(24)$ & $99.5$ $[98.4, 100.0]$ & $0.0$  & $0.00$ ($0/374$)  & $1.48$ & $365.7$ \\
\QwenEight    & \texttt{NoWait} (24T, $500$)   & $192\,(24)$ & $93.8$ $[89.6, 97.4]$  & $0.0$  & $2.75$ ($10/364$) & $5.04$ & $376.3$ \\
\QwenEight    & \texttt{NoWait} (24T, $1\mathrm{k}$) & $192\,(24)$ & $87.5$ $[83.3, 91.1]$ & $0.5$ & $3.95$ ($14/354$) & $5.33$ & $390.0$ \\
\addlinespace[2pt]
\QwenEight    & $T{=}0.6$ (24T, $60$)          & $192\,(24)$ & $98.4$ $[96.9, 100.0]$ & $1.6$  & $0.00$ ($0/378$)  & $2.61$ & $410.9$ \\
\QwenEight    & $T{=}0.6$ (24T, $500$)         & $192\,(24)$ & $91.1$ $[87.5, 94.3]$  & $4.2$  & $2.70$ ($10/371$) & $4.37$ & $624.7$ \\
\QwenEight    & $T{=}0.6$ (24T, $1\mathrm{k}$) & $192\,(24)$ & $80.2$ $[74.0, 86.5]$  & $8.3$  & $4.64$ ($17/366$) & $7.73$ & $725.6$ \\
\addlinespace[2pt]
\QwenEight    & \ArmQO{} (24T, $1\mathrm{k}$) & $192\,(24)$ & $\NumSecFiveEightBTwoFourTQoAcc$ $[78.1, 89.1]$ & $15.1$ & $0.56$ ($2/360$) & $3.05$ & $867.4$ \\
\QwenEight    & \ArmCT{} (24T, $1\mathrm{k}$) & $192\,(24)$ & $\NumSecFiveEightBTwoFourTCtAcc$ $[96.9, 100.0]$ & $1.6$ & $0.27$ ($1/377$) & $2.23$ & $440.0$ \\
\addlinespace[2.5pt]
\QwenFourteen & \texttt{NoWait} (12T, $1\mathrm{k}$) & $96\,(12)$ & $87.5$ $[82.3, 92.7]$ & $0.0$ & $8.33$ ($14/168$) & $10.11$ & $340.1$ \\
\QwenFourteen & $T{=}0.6$ (12T, $1\mathrm{k}$) & $96\,(12)$  & $86.5$ $[78.1, 92.7]$  & $3.1$  & $6.59$ ($11/167$) & $7.82$  & $524.0$ \\
\addlinespace[2.5pt]
\Magistral    & \texttt{NoWait} (12T, $2\mathrm{k}$) & $96\,(12)$ & $71.9$ $[64.6, 79.2]$ & $4.2$ & $9.47$ ($16/169$) & $10.00$ & $298.2$ \\
\bottomrule
\end{tabular}

\vspace{6pt}
\setlength{\tabcolsep}{4.8pt}
\begin{tabular}{@{}lcccc@{\hspace{2.6em}}lcccc@{}}
\toprule
\multicolumn{10}{@{}l}{\textit{(b) Cross-Task \textup{\textsc{GraphWalks}} Static Retrieval-Head Ladder ($96$ items $\times$ $9$ heads)}} \\
\midrule
Model & $\ncand$ & Marg. & Win/Tgt & Pk/Tail & Model & $\ncand$ & Marg. & Win/Tgt & Pk/Tail \\
\midrule
\QwenEight    & $60$          & $+1.36$ & $75.0/39.4$ & $8.6/17.4$  & \QwenThirtyTwo & $60$          & $+3.06$ & $87.8/53.5$ & $5.2/5.7$   \\
\QwenEight    & $500$         & $+0.32$ & $59.3/25.0$ & $9.3/36.5$  & \QwenThirtyTwo & $500$         & $+1.93$ & $76.3/47.2$ & $7.9/14.7$  \\
\QwenEight    & $1\mathrm{k}$ & $-0.48$ & $44.0/17.5$ & $10.6/47.3$ & \QwenThirtyTwo & $1\mathrm{k}$ & $+1.18$ & $69.9/42.2$ & $10.1/20.3$ \\
\QwenEight    & $2\mathrm{k}$ & $-1.36$ & $33.1/11.5$ & $9.0/58.3$  & \QwenThirtyTwo & $2\mathrm{k}$ & $-0.45$ & $52.5/30.9$ & $14.0/33.9$ \\
\addlinespace[2.5pt]
\QwenFourteen & $60$          & $+2.44$ & $87.5/47.8$ & $4.7/6.3$   & \Magistral     & $60$          & $+2.17$ & $85.4/52.2$ & $6.0/8.1$   \\
\QwenFourteen & $500$         & $+1.50$ & $79.7/38.1$ & $6.5/19.4$  & \Magistral     & $500$         & $+1.12$ & $73.0/41.3$ & $8.6/20.7$  \\
\QwenFourteen & $1\mathrm{k}$ & $+1.02$ & $71.4/34.6$ & $7.9/26.9$  & \Magistral     & $1\mathrm{k}$ & $+0.21$ & $59.1/30.0$ & $11.4/30.2$ \\
\QwenFourteen & $2\mathrm{k}$ & $-0.85$ & $42.6/17.2$ & $12.6/48.7$ & \Magistral     & $2\mathrm{k}$ & $-0.57$ & $47.6/22.6$ & $14.2/40.3$ \\
\bottomrule
\end{tabular}

\vspace{3pt}
\begin{minipage}{\textwidth}
\scriptsize
\emph{Notes.} Panel~(b): Win = target-row top-1 win rate, Tgt = target-row attention, Pk = peak distractor, Tail = tail distractors (all \%); endpoint 95\% margin CIs ($\ncand{=}60$ vs.\ $2{,}000$): \QwenEight{} $[+1.09, +1.63]$ / $[-1.77, -0.95]$; \QwenFourteen{} $[+2.15, +2.70]$ / $[-1.28, -0.43]$; \QwenThirtyTwo{} $[+2.72, +3.40]$ / $[-1.14, +0.20]$; \Magistral{} $[+1.80, +2.52]$ / $[-1.02, -0.14]$.
\end{minipage}
\end{table}

\paragraph{Generation-budget sensitivity ($3{,}072 \to 8{,}192$ tokens, \Cref{tab:app-a-8kcap}).}
To test whether our $3{,}072$-token cap confounds high-load decay, we re-run all four primary models on all $12$ held-out high-load tables ($\nsamp = 96$/model, pooled $\nsamp = 384$) with $\texttt{max\_new\_tokens} = 8{,}192$ ($2.67\times$ budget; identical prompt SHA-256 on $384/384$ items). On exact within-run counterfactual comparison ($< 3{,}072$ vs.\ $\le 8{,}192$ tokens, isolating truncation on identical decoded trajectories), expanding the cap $2.67\times$ adds only $+0.52\pp$ pooled ($78.91\% \to 79.43\%$; $+0.26\pp$ vs.\ the logged $3{,}072$ baseline $79.17\%$), with $+0.0\pp$ gain on \QwenFourteen{}, \QwenThirtyTwo{}, and \Magistral{}. Pooled $3{,}072$-cap baselines match within $0.26\pp$ ($79.2\%$ vs.\ $78.9\%$), with minor trace-level rounding flips under the separate $8{,}192$-cap kernel schedule canceling across models. Of the $32$ trajectories exceeding $3{,}072$ tokens, only $2$ ($6.3\%$, both on \QwenEight{}) are rescued, $24$ ($75.0\%$) remain trapped until $8{,}192$, and $6$ close \thinktag{} with a wrong answer; pooled H2P-first lookup misread rates stay virtually unchanged ($6.91\% \to 6.59\%$).

\begin{table}[htbp]
\centering
\caption{\textbf{Generation-budget sensitivity check ($3{,}072 \to 8{,}192$ tokens)} across all four primary models on the $12$ held-out high-load tables ($\nsamp = 96$/model, pooled $\nsamp = 384$, $100\%$ prompt SHA-256 match). ``Same-Run $3\mathrm{k}{\to}8\mathrm{k}$'' compares outcomes on the exact same $8{,}192$-cap trajectories; ``Over-$3\mathrm{k}$ Fate'' breaks down trajectories exceeding $3{,}072$ tokens into Rescued / Still Capped at $8{,}192$ / Closed-Wrong.}
\label{tab:app-a-8kcap}
\footnotesize
\renewcommand{\arraystretch}{1.06}
\setlength{\tabcolsep}{4.0pt}
\begin{tabular}{@{}lcccccc@{}}
\toprule
Model ($\ncand$) & \makecell{Logged $3\mathrm{k}$\\Acc (\%)} & \makecell{Same-Run $3\mathrm{k}{\to}8\mathrm{k}$\\Acc (\%)} & \makecell{$\Delta$Acc\\(pp)} & \makecell{Capped\\($3\mathrm{k}{\to}8\mathrm{k}$)} & \makecell{Over-$3\mathrm{k}$ Fate\\(Resc.\,/\,Cap\,/\,Wr.)} & \makecell{H2P-1st \%\\(Log $3\mathrm{k}{\to}8\mathrm{k}$)} \\
\midrule
\QwenEight{} ($1\mathrm{k}$)     & $76.0$ & $78.1 \to 80.2$ & $+2.1$ & $12 \to 6$  & $2\tblslash 6\tblslash 4$  & $6.25 \to 5.49$ \\
\QwenFourteen{} ($1\mathrm{k}$)  & $85.4$ & $86.5 \to 86.5$ & $+0.0$ & $4 \to 3$   & $0\tblslash 3\tblslash 1$  & $8.57 \to 8.05$ \\
\QwenThirtyTwo{} ($1\mathrm{k}$) & $85.4$ & $81.3 \to 81.3$ & $+0.0$ & $11 \to 10$ & $0\tblslash 10\tblslash 1$ & $3.47 \to 3.51$ \\
\Magistral{} ($2\mathrm{k}$)     & $69.8$ & $69.8 \to 69.8$ & $+0.0$ & $5 \to 5$   & $0\tblslash 5\tblslash 0$  & $9.36 \to 9.36$ \\
\midrule
\rowcolor{RowSummary}\textbf{Pooled ($384$)} & $\mathbf{79.2}$ & $\mathbf{78.9 \to 79.4}$ & $\mathbf{+0.5}$ & $\mathbf{32 \to 24}$ & $\mathbf{2\tblslash 24\tblslash 6}$ & $\mathbf{6.91 \to 6.59}$ \\
\bottomrule
\end{tabular}
\end{table}

\needspace{4\baselineskip}
\subsection{Chain-of-Thought Fact-Lookup Extraction Protocol}
\label{app:a-parser}

To score per-hop lookup errors inside free-form \thinktag{} traces without perturbing generation, a deterministic parser extracts \texttt{(relation, subject, claimed value)} tuples from structured \texttt{Fact:} lines (\Magistral{}) and quoted/natural declarative assertions (\texttt{the <relation> of <subject> is <value>}) on \textup{\textsc{Qwen3}}, using word-boundary copula constraints and Roman-numeral period protection (e.g., \emph{Richard~I.}). Deterministic filters reject meta-planning clauses (``is not listed'', ``let me check''), strip self-references, and enforce hop-subject grounding. All $97$ surgical branches (\Cref{sec:kv_channel}) and $8$ \ArmRF{} misses (\Cref{app:c-reread-p0c}) are individually audited at the claim level.

\needspace{4\baselineskip}
\subsection{Complete Paired BCU Thinking-Length Shifts and Causal Compression Ledger}
\label{app:a-bcu}

\begin{figure}[htbp]
\centering
\IfFileExists{figures/fig_bcu.pdf}{\includegraphics[width=0.48\textwidth]{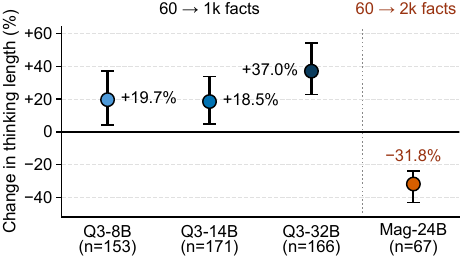}}{\fbox{Solved-item thinking-length shifts figure}}
\caption{\textbf{Opposite thinking-length shifts on items solved cleanly at both scales.}
Mean greedy ($T{=}0$) shifts relative to the $60$-fact mean with $95\%$ table-clustered bootstrap CIs (paired~$n$; exact cluster Wilcoxon tests, $T{=}0.6$, equal-length controls, and causal compression in \cref{tab:app-a-bcu}).}
\label{fig:bcu}
\end{figure}

\Cref{fig:bcu} and \Cref{tab:app-a-bcu} report the paired Both-Correct Uncapped (BCU) analysis backing \Cref{sec:scaling}. Under greedy scaling, \QwenEight{}, \QwenFourteen{}, and \QwenThirtyTwo{} lengthen mean \thinktag{} by $+\NumBcuEightBGreedyThinkPct\%$, $+\NumBcuFourteenBThinkPct\%$, and $+\NumBcuThirtyTwoBThinkPct\%$ while multiplying core backtracks $2.29\times$--$3.05\times$ (greedy \QwenEight{} is right-skewed at $p_{\mathrm{Wilc}} = \NumBcuEightBGreedyWilcP$, while backtracks rise $\NumBcuEightBGreedyCoreBtRatio\times$, $p = \NumBcuEightBGreedyCoreBtP$, and $T{=}0.6$ reaches $+\NumBcuEightBTsixThinkPct\%$, $p = \NumBcuEightBTsixWilcP$). Conversely, \Magistral{} contracts by $\NumBcuMagThinkDropPct\%$ (echoing the contraction direction of \citealp{rodionov2026reasoningshift}, yet driven here by unique candidates rather than inert prompt length) and restores deliberation ($+65.5\%/{+}42.1\%$, $p = 4.88 \times 10^{-4}$) in equal-length controls. Re-encoding (\ArmCT{}) compresses \textup{\textsc{Qwen3}} \thinktag{} by $\NumBcuEightBCompOneKPct\%$--$27.2\%$ and cuts backtracks by $37\%$--$62\%$.

\begin{table}[htbp]
\centering
\caption{\textbf{Paired Both-Correct Uncapped (BCU) thinking-length shift ledger} across staircase scaling (top), the equal-length contraction control for \Magistral{} (middle; Pad = \ArmPad{}, Rep = \ArmRep{}), and \ArmCT{} causal compression (bottom). $p$-values are two-sided exact cluster Wilcoxon tests over $\nclust$ tables; \texttt{BT} = core backtracks/item; \texttt{Doubt/1k} = pure-doubt markers per $1{,}000$ thinking tokens.}
\label{tab:app-a-bcu}
\footnotesize
\renewcommand{\arraystretch}{1.00}
\setlength{\tabcolsep}{2.1pt}
\begin{tabular}{@{}llcccccccc@{}}
\toprule
Model & \makecell[l]{Contrast\\($A{\to}B$)} & \makecell{$n_{\mathrm{BCU}}$\\($\nclust$)} & \makecell{\thinktag{}\\$A{\to}B$} & \makecell{$\Delta$\thinktag{}\\\%} & $p_{\mathrm{Wilc}}$ & \makecell{Core BT\\$A{\to}B$} & \makecell{BT\\Ratio} & $p_{\mathrm{BT}}$ & \makecell{Doubt/1k\\$A{\to}B$} \\
\midrule
\multicolumn{10}{@{}l}{\textit{Staircase Candidate Scaling ($60 \to \text{High}$)}} \\
\addlinespace[1.5pt]
\QwenEight    & $60{\scriptstyle\to}1\mathrm{k}\,(T{=}0)$   & $153\,(24)$ & $381.1{\scriptstyle\to}456.0$ & $+\NumBcuEightBGreedyThinkPct\%$ & $0.1780$ & $2.50{\scriptstyle\to}5.78$ & $\NumBcuEightBGreedyCoreBtRatio\times$ & $\tighttimes{\NumBcuEightBGreedyCoreBtP}$ & $4.31{\scriptstyle\to}6.43$ \\
\QwenEight    & $60{\scriptstyle\to}1\mathrm{k}\,(T{=}0.6)$ & $152\,(24)$ & $353.7{\scriptstyle\to}434.8$ & $+\NumBcuEightBTsixThinkPct\%$ & $0.0014$ & $1.87{\scriptstyle\to}4.97$ & $2.66\times$ & $\tighttimes{2.48\times 10^{-5}}$ & $3.22{\scriptstyle\to}5.61$ \\
\QwenFourteen & $60{\scriptstyle\to}1\mathrm{k}\,(T{=}0)$   & $171\,(24)$ & $317.2{\scriptstyle\to}375.8$ & $+\NumBcuFourteenBThinkPct\%$ & $0.0297$ & $1.20{\scriptstyle\to}2.74$ & $2.29\times$ & $0.0066$ & $2.53{\scriptstyle\to}2.66$ \\
\QwenThirtyTwo& $60{\scriptstyle\to}1\mathrm{k}\,(T{=}0)$   & $166\,(24)$ & $315.6{\scriptstyle\to}432.4$ & $+\NumBcuThirtyTwoBThinkPct\%$ & $\tighttimes{1.19\times 10^{-7}}$ & $1.33{\scriptstyle\to}4.04$ & $3.05\times$ & $\tighttimes{1.12\times 10^{-5}}$ & $2.82{\scriptstyle\to}5.13$ \\
\Magistral    & $60{\scriptstyle\to}2\mathrm{k}\,(T{=}0)$   & $67\,(12)$  & $223.8{\scriptstyle\to}152.6$ & $-\NumBcuMagThinkDropPct\%$ & $\tighttimes{4.88\times 10^{-4}}$ & $0.27{\scriptstyle\to}0.03$ & $0.11\times$ & $0.1250$ & $0.37{\scriptstyle\to}0.07$ \\
\midrule
\multicolumn{10}{@{}l}{\textit{Equal-Length Contraction Control (\Magistral{}, 12T Holdout)}} \\
\addlinespace[1.5pt]
\Magistral    & High${\scriptstyle\to}$Pad & $64\,(12)$ & $151.6{\scriptstyle\to}250.8$ & $+65.5\%$ & $\tighttimes{4.88\times 10^{-4}}$ & $0.03{\scriptstyle\to}0.34$ & $11.0\times$ & $0.0313$ & $0.07{\scriptstyle\to}0.44$ \\
\Magistral    & High${\scriptstyle\to}$Rep & $61\,(12)$ & $150.1{\scriptstyle\to}213.3$ & $+42.1\%$ & $\tighttimes{4.88\times 10^{-4}}$ & $0.03{\scriptstyle\to}0.15$ & $4.50\times$ & $0.1250$ & $0.08{\scriptstyle\to}0.32$ \\
\midrule
\multicolumn{10}{@{}l}{\textit{Reverse Causal Compression (\ArmVan{} $\to$ \ArmCT{})}} \\
\addlinespace[1.5pt]
\QwenEight    & $500$ (24T)         & $169\,(24)$ & $416.0{\scriptstyle\to}351.8$ & $-\NumBcuEightBCompFiveHundredPct\%$ & $\tighttimes{1.05\times 10^{-5}}$ & $3.91{\scriptstyle\to}2.26$ & $0.58\times$ & $\tighttimes{2.19\times 10^{-5}}$ & $5.30{\scriptstyle\to}3.70$ \\
\QwenEight    & $1\mathrm{k}$ (24T) & $153\,(24)$ & $456.0{\scriptstyle\to}386.4$ & $-\NumBcuEightBCompOneKPct\%$ & $0.0096$ & $5.78{\scriptstyle\to}3.62$ & $0.63\times$ & $0.0042$ & $6.43{\scriptstyle\to}4.45$ \\
\QwenFourteen & $1\mathrm{k}$ (12T) & $81\,(12)$  & $383.6{\scriptstyle\to}321.5$ & $-16.2\%$ & $0.2334$ & $3.20{\scriptstyle\to}1.28$ & $0.40\times$ & $0.0786$ & $2.83{\scriptstyle\to}1.70$ \\
\QwenThirtyTwo& $1\mathrm{k}$ (12T) & $81\,(12)$  & $499.8{\scriptstyle\to}364.0$ & $-27.2\%$ & $0.0049$ & $5.81{\scriptstyle\to}2.20$ & $0.38\times$ & $0.0024$ & $6.61{\scriptstyle\to}3.73$ \\
\Magistral    & $2\mathrm{k}$ Step (12T) & $62\,(12)$ & $152.1{\scriptstyle\to}154.0$ & $+1.3\%$ & $0.7334$ & $0.03{\scriptstyle\to}0.05$ & $1.50\times$ & $0.7500$ & $0.08{\scriptstyle\to}0.25$ \\
\bottomrule
\end{tabular}
\end{table}

\FloatBarrier
\needspace{10\baselineskip}
\section{Proofs and Extended Attention-Scaling Diagnostics}
\label{app:theory}
\everydisplay{\abovedisplayskip=6pt plus 2pt minus 1.5pt \belowdisplayskip=6pt plus 2pt minus 1.5pt \abovedisplayshortskip=4pt plus 1.5pt minus 1pt \belowdisplayshortskip=4pt plus 1.5pt minus 1pt}

This appendix provides complete proofs for \Cref{thm:main} and \Cref{cor:sharpening} (\Cref{sec:theory}), resolves finite-sample versus asymptotic behavior of the Gaussian score-spread ratio $\spreadratio$, audits the Gaussianity and instance-wise attribution conditions on archived raw attention ledgers, consolidates the 9-model finite-$\ndist$ REM, Shapley dilution, and two-population scaling diagnostics, and verifies shift-invariant gauge consistency for the bilinear Query--Key co-alignment decomposition of \Cref{sec:kv_channel} ($\nsamp = 97$, $\nclust = 47$). All numerical verifications in this appendix are computed deterministically with random seed~$42$.

\subsection{Disambiguated Notation and Cooperative-Game Attribution Setup}
\label{app:theory-setup}

To avoid symbol overloading between context length, candidate cardinality, added distractor rows, replay span, and evaluation sample size, \Cref{tab:app-b-notation} summarizes all recurring symbols used across the paper and appendices, alongside the detailed cardinality definitions below:

\begin{table}[htbp]
\centering
\caption{\textbf{Summary of recurring notation across Sections~\ref{sec:scaling}--\ref{sec:generalization} and Appendices~\ref{app:a}--\ref{app:f}.} Each symbol carries a single disambiguated meaning throughout the paper.}
\label{tab:app-b-notation}
\footnotesize
\renewcommand{\arraystretch}{1.04}
\setlength{\tabcolsep}{5pt}
\begin{tabular}{@{}ll@{\hspace{1.8em}}ll@{}}
\toprule
Symbol & Definition & Symbol & Definition \\
\midrule
$\ncand$ & Candidate fact / passage count ($\ncand_0 < \ncand_1$) & $\spreadratio_{\ndist}$ & Gaussian score-spread ratio $\sigma_A(\ndist)/\sqrt{2\ln\ndist}$ \\
$\seqlen$ & Total prompt sequence length (tokens) & $\beta$ & Post-hoc uniform logit sharpening factor ($\beta \ge 1$) \\
$\targetrow$ & Ground-truth target row / token span & $\margin$ ($\bar{\Delta}_{\ncand}$) & Token-max margin $\max_{i \in \targetrow} s_i - D_{\ncand}$ (9-head mean) \\
$s_i$ & Scaled post-RoPE attention logit at token~$i$ & $\marginlse$ & Row log-partition margin $A_{\targetrow} - D_{\ncand}$ \\
$A_r$ & Row log-partition $\LSE_{i \in r}(s_i)$ & $\lsplit$ & Earliest calibrated retrieval-head layer (early/late split) \\
$O_g^{(\ncand)}$ & Relative attention odds $p_g^{(\ncand)} / p_{\targetrow}^{(\ncand)}$ & $\dq$ & Retrieval-head query shift $q_{K+V} - q_{\mathrm{stat}}$ \\
$\lsescore_g^{(\ncand)}$ & Gauge-invariant log-odds $\ln O_g^{(\ncand)}$ & $\dk$ ($\dk_{i^*}$) & Peak target scaled key shift $k_{\mathrm{fresh}} - k_{\mathrm{stat}}$ (\cref{app:eq4-gauge}) \\
$\tilde{\phi}_g$ & Baseline-replacement Shapley logit attribution & $w$ & Trailing replay span in tokens ($w \in \{1,8,16,32,64\}$) \\
\bottomrule
\end{tabular}
\end{table}
\begin{itemize}[leftmargin=1.5em,itemsep=1pt,topsep=2pt]
  \item $\seqlen$: total prompt sequence length in tokens;
  \item $\ncand$: number of candidate facts/items in the input context (expanding from baseline $\ncand_0$ to $\ncand_1 > \ncand_0$ under strict row inclusion $\mathcal{R}_0 \subset \mathcal{R}_1$ with $|\mathcal{R}_j| = \ncand_j$);
  \item $\nnew$: number of newly added non-peak distractor rows placed in $\mathrm{new\_tail}$ under $\mathcal{R}_0 \subset \mathcal{R}_1$; specifically, when no new valid rows are added, $\nnew = \ncand_1 - \ncand_0 - \ind\{\peakrow^{(\ncand_1)} \in \mathcal{R}_1 \setminus \mathcal{R}_0\}$ (hence $\nnew = \ncand_1 - \ncand_0 - 1$ whenever the expanded peak distractor is one of the newly added rows, and $\nnew = \ncand_1 - \ncand_0$ otherwise);
  \item $\ndist$: total number of background distractor rows ($\ndist = \ncand - |U|$) in the asymptotic Gaussian score-spread limit;
  \item $\nsamp$ and $\nclust$: evaluation item count and independent cluster count (e.g., $\nsamp = 97$, $\nclust = 47$ unique tables in \Cref{sec:kv_channel}; $\nsamp = 384$, $\nclust = 12$ in \Cref{sec:scaling}).
\end{itemize}

Consider a single causal retrieval head $(l, h)$ \citep{wu2025retrieval} evaluated at decoding query position $t^*$ over causal token indices $\mathcal{I}^{(\ncand)}$ containing $\ncand$ candidate items. Let $\targetrow \subset \mathcal{I}^{(\ncand)}$ denote the token span of the ground-truth target item for the active hop, $U \subset \{1, \dots, \ncand\}$ the set of valid items for the active source entity ($\targetrow \in U$), and $s_i = \langle q_{t^*}^{(l,h)}, K_i^{(l,h)} \rangle / \sqrt{d_h} \in \R$ the finite post-RoPE scaled dot-product logit at token $i \in \mathcal{I}^{(\ncand)}$. Define the target log-partition $A_{\targetrow} \triangleq \ln \sum_{i \in \targetrow} e^{s_i}$ and row log-partition $A_r \triangleq \ln \sum_{i \in r} e^{s_i}$ for each item $r$.

Partition the non-target context $\mathcal{I}^{(\ncand)} \setminus \targetrow$ into mutually disjoint functional coalitions. At any single scale $\ncand$, the 4-group partition is $\mathcal{G}_4 = \{\mathrm{peak}, \mathrm{tail}, \mathrm{other\_valid}, \mathrm{outside}\}$, where:
\begin{enumerate}[leftmargin=1.5em,itemsep=1pt,topsep=2pt]
  \item $\mathrm{peak}$: the single highest-scoring distractor item $\peakrow^{(\ncand)} = \arg\max_{r \notin U} \max_{i \in r} s_i$, attaining maximum token logit $D_{\ncand} \triangleq \max_{r \notin U} \max_{i \in r} s_i$;
  \item $\mathrm{tail}$: all remaining distractor items $\{r \notin U : r \neq \peakrow^{(\ncand)}\}$;
  \item $\mathrm{other\_valid}$: other valid outgoing items $U \setminus \{\targetrow\}$ for the same source entity (possibly empty);
  \item $\mathrm{outside}$: non-candidate context tokens (system prompt; BOS attention sink, \citealp{xiao2024streamingllm,barbero2025firsttoken}; question tokens; and prior CoT prefix).
\end{enumerate}
For nested expansions $\mathcal{R}_0 \subset \mathcal{R}_1$, we refine $\mathrm{tail} = \mathrm{core\_tail} \cup \mathrm{new\_tail}$ into the 5-group partition $\mathcal{G} = \{\mathrm{peak}, \mathrm{core\_tail}, \mathrm{new\_tail}, \mathrm{other\_valid}, \mathrm{outside}\}$: at $\ncand_0$, $\mathrm{core\_tail}$ holds all non-peak $\ncand_0$-tier distractors and $\mathrm{new\_tail} = \emptyset$; at $\ncand_1$, $\mathrm{core\_tail}$ holds all surviving $\ncand_0$-tier distractors other than $\peakrow^{(\ncand_1)}$ (absorbing $\peakrow^{(\ncand_0)}$ if a newly added row becomes $\peakrow^{(\ncand_1)}$), while $\mathrm{new\_tail} = \{r_1, \dots, r_{\nnew}\}$ consists exclusively of the $\nnew$ newly added non-peak distractors in $\mathcal{R}_1 \setminus \mathcal{R}_0$.

For each coalition $g \in \mathcal{G}$, define its log-partition $B_g \triangleq \ln \sum_{i \in g} e^{s_i} \in [-\infty, \infty)$ under the standard empty-sum convention $\sum_{i \in \emptyset} e^{s_i} = 0$, $\ln 0 = -\infty$, and $e^{-\infty} = 0$. The \emph{gauge-invariant log-odds ratios} and \emph{odds ratios} relative to $\targetrow$ are
\begin{equation}
  \lsescore_g^{(\ncand)} \triangleq B_g^{(\ncand)} - A_{\targetrow}^{(\ncand)} = \ln\!\left(\frac{p_g^{(\ncand)}}{p_{\targetrow}^{(\ncand)}}\right) \in [-\infty, \infty),
  \qquad
  O_g^{(\ncand)} \triangleq e^{\lsescore_g^{(\ncand)}} = \frac{p_g^{(\ncand)}}{p_{\targetrow}^{(\ncand)}} \ge 0,
  \label{eq:app-b-odds}
\end{equation}
where $p_S^{(\ncand)} = \sum_{i \in S} e^{s_i} / \sum_{j \in \mathcal{I}^{(\ncand)}} e^{s_j}$ is full causal softmax attention mass. In particular, for any empty coalition (such as $\mathrm{new\_tail}$ at $\ncand_0$ or $\mathrm{other\_valid} = \emptyset$), $O_g^{(\ncand)} = 0$ and $\lsescore_g^{(\ncand)} = -\infty$ with $e^{\lsescore_g^{(\ncand)}} = 0$. Since $\sum_{g \in \mathcal{G}} O_g^{(\ncand)} = (1 - p_{\targetrow}^{(\ncand)}) / p_{\targetrow}^{(\ncand)} > 0$,
\begin{equation}
  \operatorname{logit} p_{\targetrow}^{(\ncand)}
  \triangleq \ln\!\left(\frac{p_{\targetrow}^{(\ncand)}}{1 - p_{\targetrow}^{(\ncand)}}\right)
  = -\ln\!\left(\sum_{g \in \mathcal{G}} O_g^{(\ncand)}\right)
  = -\LSE_{g \in \mathcal{G}}\!\big(\lsescore_g^{(\ncand)}\big).
  \label{eq:app-b-logit-id}
\end{equation}

\begin{definition}[Paired Baseline-Replacement Gauge-Invariant Attribution]
\label{def:app-b-shapley}
For any paired nested expansion $\ncand_0 \to \ncand_1$ on the same item and prefix, define the cooperative game $(\mathcal{G}, v)$ on coalitions $S \subseteq \mathcal{G}$ by replacing baseline odds ratios $O_g^{(\ncand_0)}$ with expanded odds ratios $O_g^{(\ncand_1)}$ for $g \in S$:
\begin{equation}
  v(S) \triangleq -\ln\!\left(\sum_{g \in S} O_g^{(\ncand_1)} + \sum_{g \in \mathcal{G} \setminus S} O_g^{(\ncand_0)}\right)
  = -\LSE\!\Big(\big\{\lsescore_g^{(\ncand_1)} : g \in S\big\} \cup \big\{\lsescore_g^{(\ncand_0)} : g \notin S\big\}\Big).
  \label{eq:app-b-vS}
\end{equation}
The discrete Shapley attribution \citep{shapley1953value} $\tilde{\phi}_g$ and continuous Aumann--Shapley (Integrated Gradients) attribution \citep{aumann1974values,sundararajan2017axiomatic} $\tilde{\phi}_g^{\mathrm{IG}}$ along the linear odds path $O(t) = (1-t)O^{(\ncand_0)} + t O^{(\ncand_1)}$ ($t \in [0, 1]$) are
\begin{equation}
  \tilde{\phi}_g \triangleq \sum_{S \subseteq \mathcal{G} \setminus \{g\}} \frac{|S|!\,(|\mathcal{G}| - |S| - 1)!}{|\mathcal{G}|!}\big[v(S \cup \{g\}) - v(S)\big],
  \qquad
  \tilde{\phi}_g^{\mathrm{IG}} \triangleq \int_0^1 \Delta O_g\,\frac{\partial}{\partial O_g}\!\big[-\ln(\mathbf{1}^\top O(t))\big]\,dt,
  \label{eq:app-b-shapley}
\end{equation}
where $\Delta O_g \triangleq O_g^{(\ncand_1)} - O_g^{(\ncand_0)}$.
\end{definition}

\subsection{Proof of \texorpdfstring{\Cref{thm:main}(1)}{Theorem 1(1)}: Shift Invariance, Closure, and Anti-Bundling Concavity}
\label{app:thm1-part1}

We prove \Cref{thm:main}(1) in two steps: first establishing well-posedness, exact shift invariance, zero-residual closure, and coalitional additivity of $\tilde{\phi}^{\mathrm{IG}}$, and then proving the exact finite-$\nnew$ anti-bundling inequalities for discrete Shapley via Owen's multilinear extension \citep{owen1972multilinear}.

\begin{proof}[Proof of \Cref{thm:main}(1), Part~A (Well-Posedness, Shift Invariance, and Closure)]
Assume finite logits $s_i^{(\ncand)} \in \R$ for all $i \in \mathcal{I}^{(\ncand)}$, non-empty prefix/BOS set $\mathrm{outside} \neq \emptyset$, and at least one distractor ($\mathrm{peak} \neq \emptyset$) at both $\ncand \in \{\ncand_0, \ncand_1\}$, so $p_{\targetrow}^{(\ncand)} \in (0, 1)$, $O_{\mathrm{outside}}^{(\ncand)} > 0$, and $O_{\mathrm{peak}}^{(\ncand)} > 0$. Consequently, for every coalition $S \subseteq \mathcal{G}$, the denominator argument $\sum_{g \in S} O_g^{(\ncand_1)} + \sum_{g \notin S} O_g^{(\ncand_0)} \ge \min\{O_{\mathrm{outside}}^{(\ncand_0)}, O_{\mathrm{outside}}^{(\ncand_1)}\} + \min\{O_{\mathrm{peak}}^{(\ncand_0)}, O_{\mathrm{peak}}^{(\ncand_1)}\} > 0$, so $v(S) \in \R$ is finite, with $v(\emptyset) = \operatorname{logit} p_{\targetrow}^{(\ncand_0)}$ and $v(\mathcal{G}) = \operatorname{logit} p_{\targetrow}^{(\ncand_1)}$.

Under any cardinality-dependent global logit shift $s_i^{(\ncand)} \mapsto s_i^{(\ncand)} + c_{\ncand}$ ($c_{\ncand} \in \R$), both $B_g^{(\ncand)}$ (for non-empty $g$) and $A_{\targetrow}^{(\ncand)}$ shift by $+c_{\ncand}$ (while empty $g$ remains $-\infty$), leaving $\lsescore_g^{(\ncand)} = B_g^{(\ncand)} - A_{\targetrow}^{(\ncand)}$ and $O_g^{(\ncand)}$ identically invariant. Hence $v(S)$, $\tilde{\phi}_g$, and $\tilde{\phi}_g^{\mathrm{IG}}$ are exactly shift-invariant.

For discrete Shapley, summing marginal contributions over every permutation telescopes to $v(\mathcal{G}) - v(\emptyset)$, giving zero-residual efficiency $\sum_{g \in \mathcal{G}} \tilde{\phi}_g = \operatorname{logit} p_{\targetrow}^{(\ncand_1)} - \operatorname{logit} p_{\targetrow}^{(\ncand_0)}$. For continuous Aumann--Shapley, let $W_0 = \sum_{h \in \mathcal{G}} O_h^{(\ncand_0)} > 0$, $W_1 = \sum_{h \in \mathcal{G}} O_h^{(\ncand_1)} > 0$, and $\Delta W = W_1 - W_0$. Along $O(t) = O^{(\ncand_0)} + t\Delta O$, $\mathbf{1}^\top O(t) = W_0 + t\Delta W > 0$ on $[0, 1]$, and
\begin{equation}
  \tilde{\phi}_g^{\mathrm{IG}}
  = -\Delta O_g \int_0^1 \frac{dt}{W_0 + t\Delta W}
  = \begin{cases}
      \dfrac{\Delta O_g}{\Delta W}\Big(\operatorname{logit} p_{\targetrow}^{(\ncand_1)} - \operatorname{logit} p_{\targetrow}^{(\ncand_0)}\Big), & \Delta W \neq 0, \\[8pt]
      -\dfrac{\Delta O_g}{W_0}, & \Delta W = 0.
    \end{cases}
  \label{eq:app-b-ig-closed}
\end{equation}
Summing \eqref{eq:app-b-ig-closed} over $g \in \mathcal{G}$ immediately yields $\sum_{g \in \mathcal{G}} \tilde{\phi}_g^{\mathrm{IG}} = \operatorname{logit} p_{\targetrow}^{(\ncand_1)} - \operatorname{logit} p_{\targetrow}^{(\ncand_0)}$ (zero residual). Because \eqref{eq:app-b-ig-closed} is also linear in $\Delta O_g$ and $\Delta W$ is unchanged by partitioning any coalition $g = g_1 \cup \dots \cup g_k$ with $\Delta O_g = \sum_{j=1}^k \Delta O_{g_j}$, $\tilde{\phi}^{\mathrm{IG}}$ is \emph{coalitionally additive}: $\sum_{j=1}^k \tilde{\phi}_{g_j}^{\mathrm{IG}} = \tilde{\phi}_g^{\mathrm{IG}}$.
\end{proof}

We now state and prove the finite-$\nnew$ anti-bundling concavity inequality for discrete Shapley, properly handling both $\mathrm{peak}$ and every background player $q \in \mathcal{G}_{\mathrm{bg}}$.

\needspace{6\baselineskip}
\begin{proposition}[Exact Finite-$\nnew$ Anti-Bundling Inequality]
\label{prop:app-b-antibundling}
Let $\mathcal{G}_{\mathrm{bg}} \triangleq \{\mathrm{core\_tail}, \mathrm{other\_valid}, \mathrm{outside}\}$, and compare the $(2 + |\mathcal{G}_{\mathrm{bg}}|)$-player macro-game $(\{\mathrm{peak}, \mathrm{new\_tail}\} \cup \mathcal{G}_{\mathrm{bg}}, v_{\mathrm{mac}})$ against the $(1 + \nnew + |\mathcal{G}_{\mathrm{bg}}|)$-player micro-game $(\{\mathrm{peak}, r_1, \dots, r_{\nnew}\} \cup \mathcal{G}_{\mathrm{bg}}, v_{\mathrm{mic}})$ obtained by unbundling the $\nnew \ge 2$ newly added non-peak distractor rows $r_1, \dots, r_{\nnew} \in \mathrm{new\_tail}$. Because every $r_j$ is absent at $\ncand_0$ ($O_{r_j}^{(\ncand_0)} \equiv 0$) and has finite logits at $\ncand_1$, every micro-increment $\delta_j \triangleq O_{r_j}^{(\ncand_1)} > 0$ is strictly positive, with $\Delta O_{\mathrm{new\_tail}} = \sum_{j=1}^{\nnew} \delta_j > 0$. Then:
\begin{enumerate}[label=(\alph*),leftmargin=1.8em,itemsep=2pt,topsep=2pt]
  \item \textbf{Unconditional peak over-attribution under macro-bundling}: Whenever $\Delta O_{\mathrm{peak}} > 0$ (regardless of the signs of $\Delta O_b$ for $b \in \mathcal{G}_{\mathrm{bg}}$),
  \begin{equation}
    \tilde{\phi}_{\mathrm{mac}}(\mathrm{peak}) < \tilde{\phi}_{\mathrm{mic}}(\mathrm{peak}) < 0.
    \label{eq:app-b-anti-peak}
  \end{equation}
  \item \textbf{Tail under-attribution and ratio amplification under non-decreasing background}: If in addition $\Delta O_b \ge 0$ for every $b \in \mathcal{G}_{\mathrm{bg}}$ (or if $\mathcal{G}_{\mathrm{bg}}$ is held fixed, $\Delta O_b = 0$), then
  \begin{align}
    \sum_{j=1}^{\nnew} \tilde{\phi}_{\mathrm{mic}}(r_j)
    &< \tilde{\phi}_{\mathrm{mac}}(\mathrm{new\_tail}) < 0,
    \nonumber \\
    \frac{\big|\tilde{\phi}_{\mathrm{mic}}(\mathrm{core\_tail}) + \sum_{j=1}^{\nnew} \tilde{\phi}_{\mathrm{mic}}(r_j)\big|}{\big|\tilde{\phi}_{\mathrm{mic}}(\mathrm{peak})\big|}
    &>
    \frac{\big|\tilde{\phi}_{\mathrm{mac}}(\mathrm{core\_tail}) + \tilde{\phi}_{\mathrm{mac}}(\mathrm{new\_tail})\big|}{\big|\tilde{\phi}_{\mathrm{mac}}(\mathrm{peak})\big|}.
    \label{eq:app-b-anti-tail}
  \end{align}
\end{enumerate}
\end{proposition}

\begin{proof}[Proof of \Cref{prop:app-b-antibundling} (\Cref{thm:main}(1), Part~B)]
By Owen's multilinear extension identity \citep{owen1972multilinear}, for any finite player set $P$, game $v$, and player $q \in P$,
\begin{equation}
  \phi_q(P, v) = \int_0^1 \E\big[v(S_u \cup \{q\}) - v(S_u)\big]\,du,
  \label{eq:app-b-owen}
\end{equation}
where each player $k \in P \setminus \{q\}$ enters $S_u$ independently with probability $u \in (0, 1)$ (since $\int_0^1 u^{|S|}(1-u)^{|P|-1-|S|}\,du = \frac{|S|!(|P|-1-|S|)!}{|P|!}$).

Fix any non-$\mathrm{new\_tail}$ player $q \in \mathcal{Q} \triangleq \{\mathrm{peak}\} \cup \mathcal{G}_{\mathrm{bg}}$, fix $u \in (0, 1)$, and condition on the random subset $R_u \subseteq \mathcal{Q} \setminus \{q\}$ of other non-$\mathrm{new\_tail}$ players entering $S_u$ at level $u$. Define the pre-$\mathrm{new\_tail}$ denominator sum before toggling player $q$:
\begin{equation}
  W_q(R_u) \triangleq O_q^{(\ncand_0)} + \sum_{k \in R_u} O_k^{(\ncand_1)} + \sum_{k \in \mathcal{Q} \setminus (\{q\} \cup R_u)} O_k^{(\ncand_0)}.
  \label{eq:app-b-Wq}
\end{equation}
Because both $\mathrm{outside}$ and $\mathrm{peak}$ are non-empty at $\ncand_0$ and $\ncand_1$ with strictly positive odds ratios, at least one of $\{\mathrm{outside}, \mathrm{peak}\}$ belongs to $\mathcal{Q} \setminus \{q\}$, ensuring that \emph{every} $q \in \mathcal{Q}$ and every $R_u \subseteq \mathcal{Q} \setminus \{q\}$ satisfy both
\[
  W_q(R_u) > 0
  \qquad\text{and}\qquad
  W_q(R_u) + \Delta O_q = O_q^{(\ncand_1)} + \sum_{k \in R_u} O_k^{(\ncand_1)} + \sum_{k \in \mathcal{Q} \setminus (\{q\} \cup R_u)} O_k^{(\ncand_0)} > 0.
\]
Let $D \triangleq \Delta O_{\mathrm{new\_tail}} = \sum_{j=1}^{\nnew} \delta_j > 0$. Conditional on $(u, R_u)$, the marginal contribution of player $q$ when the active $\mathrm{new\_tail}$ odds sum is $x \in [0, D]$ is
\begin{equation}
  g_{q, R_u}(x) \triangleq -\ln\!\left(1 + \frac{\Delta O_q}{W_q(R_u) + x}\right)
  = \ln\big(W_q(R_u) + x\big) - \ln\big(W_q(R_u) + x + \Delta O_q\big).
  \label{eq:app-b-gq}
\end{equation}
Differentiating twice with respect to $x \in [0, D]$ (suppressing the subscript $R_u$ for brevity):
\[
  g_q'(x) = \frac{\Delta O_q}{(W_q + x)(W_q + x + \Delta O_q)},
  \qquad
  g_q''(x) = -\frac{\Delta O_q\big(2(W_q + x) + \Delta O_q\big)}{(W_q + x)^2(W_q + x + \Delta O_q)^2}.
\]
Since $2(W_q + x) + \Delta O_q = (W_q + x) + (W_q + x + \Delta O_q) > 0$ everywhere on $[0, D]$, we obtain the exact curvature trichotomy:
\begin{equation}
  \sign\big(g_{q, R_u}''(x)\big) = -\sign(\Delta O_q) \qquad \forall\, x \in [0, D].
  \label{eq:app-b-curvature}
\end{equation}
That is, $g_{q, R_u}$ is \emph{strictly concave} if $\Delta O_q > 0$, identically zero if $\Delta O_q = 0$, and \emph{strictly convex} if $\Delta O_q < 0$.

Now compare the random $\mathrm{new\_tail}$ contribution $X$ under the macro- and micro-games conditional on $(u, R_u)$:
\begin{itemize}[leftmargin=1.5em,itemsep=1pt,topsep=2pt]
  \item In the macro-game, $X_{\mathrm{mac}} = D\,\xi$ with $\xi \sim \mathrm{Bernoulli}(u)$ puts all probability mass on the endpoints $\{0, D\}$, so $\E[g_{q,R_u}(X_{\mathrm{mac}}) \mid u, R_u] = (1 - u)\,g_{q,R_u}(0) + u\,g_{q,R_u}(D)$.
  \item In the micro-game, $X_{\mathrm{mic}} = \sum_{j=1}^{\nnew} \delta_j \xi_j$ with $\xi_j \stackrel{\mathrm{i.i.d.}}{\sim} \mathrm{Bernoulli}(u)$ takes values in $[0, D]$ with the identical mean $\E[X_{\mathrm{mic}}] = uD$. Because $\nnew \ge 2$ and $\delta_1, \dots, \delta_{\nnew} > 0$, the event $\{\xi_1 = 1, \xi_2 = 0\}$ has strictly positive probability $u(1-u) > 0$ on which $0 < X_{\mathrm{mic}} < D$.
\end{itemize}
Writing $\Lambda \triangleq X_{\mathrm{mic}} / D \in [0, 1]$ (with $\E[\Lambda] = u$ and $\Prob(\Lambda \in (0, 1)) > 0$):
\begin{itemize}[leftmargin=1.5em,itemsep=2pt,topsep=2pt]
  \item \emph{Proof of (a)}: For $q = \mathrm{peak}$ with $\Delta O_{\mathrm{peak}} > 0$, $g_{\mathrm{peak}, R_u}$ is strictly negative and strictly concave on $[0, D]$. Hence $g_{\mathrm{peak}, R_u}(X_{\mathrm{mic}}) \ge (1 - \Lambda) g_{\mathrm{peak}, R_u}(0) + \Lambda g_{\mathrm{peak}, R_u}(D)$ everywhere, with strict inequality whenever $\Lambda \in (0, 1)$. Taking expectation over $X_{\mathrm{mic}}$, then over $R_u$, and integrating over $u \in (0, 1)$ gives $\tilde{\phi}_{\mathrm{mac}}(\mathrm{peak}) < \tilde{\phi}_{\mathrm{mic}}(\mathrm{peak}) < 0$ unconditionally.
  \item \emph{Proof of (b)}: If $\Delta O_b \ge 0$ for every $b \in \mathcal{G}_{\mathrm{bg}}$, then $g_{b, R_u}$ is concave (or identically zero when $\Delta O_b = 0$), so the same balayage inequality gives $\tilde{\phi}_{\mathrm{mic}}(b) \ge \tilde{\phi}_{\mathrm{mac}}(b)$ (and $\tilde{\phi}_{\mathrm{mac}}(b) \le 0$) for every $b \in \mathcal{G}_{\mathrm{bg}}$. By zero-residual efficiency in both games, $\tilde{\phi}(\mathrm{peak}) + \tilde{\phi}(\mathrm{new\_tail}) + \sum_{b \in \mathcal{G}_{\mathrm{bg}}} \tilde{\phi}(b) = v(\mathcal{G}) - v(\emptyset)$, where $\tilde{\phi}_{\mathrm{mic}}(\mathrm{new\_tail}) \triangleq \sum_{j=1}^{\nnew} \tilde{\phi}_{\mathrm{mic}}(r_j)$. Subtracting the macro identity from the micro identity yields
  \[
    \sum_{j=1}^{\nnew} \tilde{\phi}_{\mathrm{mic}}(r_j) - \tilde{\phi}_{\mathrm{mac}}(\mathrm{new\_tail})
    = -\underbrace{\big[\tilde{\phi}_{\mathrm{mic}}(\mathrm{peak}) - \tilde{\phi}_{\mathrm{mac}}(\mathrm{peak})\big]}_{> 0}
      -\sum_{b \in \mathcal{G}_{\mathrm{bg}}} \underbrace{\big[\tilde{\phi}_{\mathrm{mic}}(b) - \tilde{\phi}_{\mathrm{mac}}(b)\big]}_{\ge 0} < 0.
  \]
  Since every $\delta_j > 0$ implies $\tilde{\phi}_{\mathrm{mac}}(\mathrm{new\_tail}) < 0$, we have $\sum_{j=1}^{\nnew} \tilde{\phi}_{\mathrm{mic}}(r_j) < \tilde{\phi}_{\mathrm{mac}}(\mathrm{new\_tail}) < 0$. Finally, grouping $\mathrm{core\_tail}$ with $\mathrm{new\_tail}$ and letting $A_{\mathrm{mac}} \triangleq \tilde{\phi}_{\mathrm{mac}}(\mathrm{core\_tail}) + \tilde{\phi}_{\mathrm{mac}}(\mathrm{new\_tail})$ and $A_{\mathrm{mic}} \triangleq \tilde{\phi}_{\mathrm{mic}}(\mathrm{core\_tail}) + \sum_{j=1}^{\nnew} \tilde{\phi}_{\mathrm{mic}}(r_j)$, the same subtraction over $\mathcal{G}_{\mathrm{bg}} \setminus \{\mathrm{core\_tail}\} = \{\mathrm{other\_valid}, \mathrm{outside}\}$ gives
  \[
    A_{\mathrm{mic}} - A_{\mathrm{mac}}
    = -\big[\tilde{\phi}_{\mathrm{mic}}(\mathrm{peak}) - \tilde{\phi}_{\mathrm{mac}}(\mathrm{peak})\big]
      -\sum_{b \in \{\mathrm{other\_valid}, \mathrm{outside}\}}\big[\tilde{\phi}_{\mathrm{mic}}(b) - \tilde{\phi}_{\mathrm{mac}}(b)\big] < 0.
  \]
  Because $\Delta O_{\mathrm{core\_tail}} \ge 0$ guarantees $\tilde{\phi}_{\mathrm{mac}}(\mathrm{core\_tail}) \le 0$ and $\tilde{\phi}_{\mathrm{mac}}(\mathrm{new\_tail}) < 0$, we have $A_{\mathrm{mic}} < A_{\mathrm{mac}} < 0$, whence $|A_{\mathrm{mic}}| = -A_{\mathrm{mic}} > -A_{\mathrm{mac}} = |A_{\mathrm{mac}}| > 0$. Combining this with $0 < |\tilde{\phi}_{\mathrm{mic}}(\mathrm{peak})| < |\tilde{\phi}_{\mathrm{mac}}(\mathrm{peak})|$ from (a) yields the strict ratio inequality in \eqref{eq:app-b-anti-tail}.\qedhere
\end{itemize}
\end{proof}

\begin{remark}[Shrinking background coalitions on logit-stretching heads]
\label{rem:app-b-shrinking-bg}
When a background player shrinks ($\Delta O_b < 0$), \eqref{eq:app-b-curvature} implies $g_{b, R_u}''(x) > 0$, reversing its curvature on logit-stretching \GemmaFour{} heads where $\tilde{\phi}(\mathrm{peak}) \ge 0$ (pure-tail dilution outside the $\Delta O_{\mathrm{peak}} > 0$ premise of \Cref{prop:app-b-antibundling}). Empirically, model-mean tail anti-bundling holds on all $9/9$ models and tail-to-peak ratio amplification holds on all $6/6$ models with negative peak attribution (\Cref{tab:app-b-shapley}).
\end{remark}

\subsection{Proof of \texorpdfstring{\Cref{thm:main}(2)}{Theorem 1(2)}: Gaussian Score-Spread Ratio REM Limit and Exact Pitman--Yor Expectation}
\label{app:thm1-part2}

We restate \Cref{thm:main}(2) with full asymptotic hypotheses (explicit i.i.d.\ assumption and triangular-array scaling $\sigma_A(\ndist)/\sqrt{2\ln\ndist} \to \spreadratio$) and prove all three regimes ($\spreadratio < 1$, $\spreadratio = 1$, and $\spreadratio > 1$), including the matching lower bound at $\spreadratio = 1$ and the exact Pitman--Yor integral.

\needspace{6\baselineskip}
\begin{proposition}[Gaussian Score-Spread Ratio Limit and Poisson--Dirichlet Condensation]
\label{prop:app-b-rem}
Conditional on the query vector, let $A_1, \dots, A_{\ndist} \stackrel{\mathrm{i.i.d.}}{\sim} \mathcal{N}(\mu_A(\ndist), \sigma_A(\ndist)^2)$ denote the row log-partitions of $\ndist$ distractor items, with $Z_{\mathrm{all}} \triangleq \sum_{j=1}^{\ndist} e^{A_j}$, $Z_{\mathrm{peak}} \triangleq \max_{1 \le j \le \ndist} e^{A_j}$, and $Z_{\mathrm{tail}} \triangleq Z_{\mathrm{all}} - Z_{\mathrm{peak}}$. Define the parameter-free score-spread ratio $\spreadratio_{\ndist} \triangleq \sigma_A(\ndist) / \sqrt{2\ln\ndist}$. As $\ndist \to \infty$ along any triangular array with $\spreadratio_{\ndist} \to \spreadratio \in (0, \infty)$:
\begin{enumerate}[label=(\alph*),leftmargin=1.8em,itemsep=2pt,topsep=2pt]
  \item \textbf{Phase transition in tail-to-peak log ratio}:
  \begin{equation}
    \frac{1}{\ln\ndist}\ln\!\left(\frac{Z_{\mathrm{tail}}}{Z_{\mathrm{peak}}}\right)
    \xrightarrow{\Prob}
    \big[\max(0,\, 1 - \spreadratio)\big]^2
    = \begin{cases}
        (1 - \spreadratio)^2 > 0, & 0 < \spreadratio < 1 \quad (\text{diffuse-tail phase}), \\[3pt]
        0, & \spreadratio \ge 1 \quad (\text{condensed phase}).
      \end{cases}
    \label{eq:app-b-rem-limit}
  \end{equation}
  \needspace{5\baselineskip}
  \item \textbf{Condensed-phase Poisson--Dirichlet limit ($\spreadratio > 1$)}: Setting $\alpha \triangleq 1/\spreadratio \in (0, 1)$, the ranked normalized distractor weights $(V_{(1)}^{(\ndist)}, V_{(2)}^{(\ndist)}, \dots)$ converge in distribution to a Poisson--Dirichlet distribution $(V_{(1)}, V_{(2)}, \dots) \sim \mathrm{PD}(\alpha, 0)$ \citep{bovier2006statistical,pitman1997pd}. In particular, the single-peak share $Z_{\mathrm{peak}}/Z_{\mathrm{all}} \xrightarrow{d} V_{(1)} \in (0, 1)$ satisfies the strict ordering
  \begin{equation}
    1 - \frac{1}{\spreadratio}
    = \E\!\left[\sum_{j=1}^\infty V_{(j)}^2\right]
    < \E[V_{(1)}]
    = \int_0^\infty \frac{e^{-s}\,ds}{\Gamma(1 - \alpha)\,s^\alpha + \alpha\int_1^\infty e^{-sv}\,v^{-1-\alpha}\,dv}
    < 1,
    \qquad \lim_{\spreadratio \downarrow 1} \E[V_{(1)}] = 0.
    \label{eq:app-b-py-integral}
  \end{equation}
\end{enumerate}
\end{proposition}

\begin{proof}[Proof of \Cref{prop:app-b-rem} (\Cref{thm:main}(2))]
Write $A_j = \mu_A(\ndist) + \sigma_A(\ndist)\,Z_j$ with $Z_1, \dots, Z_{\ndist} \stackrel{\mathrm{i.i.d.}}{\sim} \mathcal{N}(0, 1)$ and order statistics $Z_{(1)} \ge Z_{(2)} \ge \dots \ge Z_{(\ndist)}$, noting that $\mu_A(\ndist)$ cancels identically from $Z_{\mathrm{tail}}/Z_{\mathrm{peak}}$ and $V_{(k)}^{(\ndist)}$. By classical Gaussian extreme-value asymptotics \citep[e.g.,][Sections~9.1--9.2]{bovier2006statistical},
\begin{equation}
  \frac{Z_{(1)}}{\sqrt{2\ln\ndist}} \xrightarrow{\Prob} 1
  \qquad\text{and}\qquad
  \sqrt{2\ln\ndist}\,\big(Z_{(1)} - Z_{(2)}\big) \xrightarrow{d} \mathrm{Exp}(1).
  \label{eq:app-b-gev}
\end{equation}
Hence $\frac{1}{\ln\ndist}(\ln Z_{\mathrm{peak}} - \mu_A) = 2\spreadratio_{\ndist}\frac{Z_{(1)}}{\sqrt{2\ln\ndist}} \xrightarrow{\Prob} 2\spreadratio$. Meanwhile, by Derrida's Random Energy Model (REM) free-energy theorem (\citealp{derrida1981rem}; see \citealp[Theorem~9.1.2]{bovier2006statistical} for a rigorous proof; cf.\ \citealp{ramsauer2021hopfield} for the softmax-attention/modern-Hopfield equivalence and \citealp{lucibello2024exponential} for the REM connection to dense associative memories),
\begin{equation}
  \frac{1}{\ln\ndist}\big(\ln Z_{\mathrm{all}} - \mu_A\big)
  \xrightarrow{\Prob}
  f(\spreadratio) \triangleq \begin{cases}
    1 + \spreadratio^2, & 0 < \spreadratio \le 1, \\
    2\spreadratio, & \spreadratio > 1.
  \end{cases}
  \label{eq:app-b-rem-fe}
\end{equation}

\emph{Case~1: Diffuse-tail regime ($0 < \spreadratio < 1$).}
Subtracting $\frac{1}{\ln\ndist}(\ln Z_{\mathrm{peak}} - \mu_A)$ from \eqref{eq:app-b-rem-fe} gives
\[
  \frac{1}{\ln\ndist}\ln\!\left(\frac{Z_{\mathrm{all}}}{Z_{\mathrm{peak}}}\right)
  \xrightarrow{\Prob} (1 + \spreadratio^2) - 2\spreadratio = (1 - \spreadratio)^2 > 0.
\]
Therefore $Z_{\mathrm{peak}}/Z_{\mathrm{all}} = \exp(-(1-\spreadratio)^2\ln\ndist + o_p(\ln\ndist)) \xrightarrow{\Prob} 0$, so $\ln(Z_{\mathrm{tail}}/Z_{\mathrm{all}}) = \ln(1 - Z_{\mathrm{peak}}/Z_{\mathrm{all}}) \xrightarrow{\Prob} 0$, which yields $\frac{1}{\ln\ndist}\ln(Z_{\mathrm{tail}}/Z_{\mathrm{peak}}) \xrightarrow{\Prob} (1 - \spreadratio)^2$.

\emph{Case~2: Critical boundary and condensed regime ($\spreadratio \ge 1$).}
Because $Z_{\mathrm{tail}} < Z_{\mathrm{all}}$ and $f(\spreadratio) = 2\spreadratio$ for all $\spreadratio \ge 1$ (including $\spreadratio = 1$), \eqref{eq:app-b-gev}--\eqref{eq:app-b-rem-fe} immediately give the upper bound
\[
  \frac{1}{\ln\ndist}\ln\!\left(\frac{Z_{\mathrm{tail}}}{Z_{\mathrm{peak}}}\right)
  < \frac{1}{\ln\ndist}\ln\!\left(\frac{Z_{\mathrm{all}}}{Z_{\mathrm{peak}}}\right)
  \xrightarrow{\Prob} 2\spreadratio - 2\spreadratio = 0.
\]
For the matching lower bound (needed at $\spreadratio = 1$, where continuity of $f(\spreadratio)$ alone does not exclude $Z_{\mathrm{tail}}/Z_{\mathrm{peak}}$ decaying exponentially), observe that $Z_{\mathrm{tail}} \ge e^{A_{(2)}}$, so
\[
  \frac{Z_{\mathrm{tail}}}{Z_{\mathrm{peak}}} \ge e^{-(A_{(1)} - A_{(2)})},
  \qquad\text{where}\qquad
  A_{(1)} - A_{(2)} = \spreadratio_{\ndist}\sqrt{2\ln\ndist}\,(Z_{(1)} - Z_{(2)}) \xrightarrow{d} \spreadratio\,\mathrm{Exp}(1) = O_p(1)
\]
by \eqref{eq:app-b-gev}. Dividing by $\ln\ndist$ yields the lower bound
\[
  \frac{1}{\ln\ndist}\ln\!\left(\frac{Z_{\mathrm{tail}}}{Z_{\mathrm{peak}}}\right)
  \ge -\frac{A_{(1)} - A_{(2)}}{\ln\ndist}
  \xrightarrow{\Prob} 0.
\]
Sandwiching between the lower and upper bounds proves $\frac{1}{\ln\ndist}\ln(Z_{\mathrm{tail}}/Z_{\mathrm{peak}}) \xrightarrow{\Prob} 0$ for every $\spreadratio \ge 1$, completing (a).

\emph{Proof of (b): Poisson--Dirichlet limit and exact Slivnyak--Mecke derivation of $\E[V_{(1)}]$.}
For $\spreadratio > 1$ ($\alpha = 1/\spreadratio \in (0, 1)$), by the REM extremal point-process convergence limit \citep[Sections~9.2--9.3]{bovier2006statistical}, the rescaled weights $\{e^{A_j - a_{\ndist}}\}_{j=1}^{\ndist}$ (with centering $a_{\ndist} = \mu_A + \sigma_A[\sqrt{2\ln\ndist} - \frac{\ln\ln\ndist + \ln(4\pi)}{2\sqrt{2\ln\ndist}}]$) converge weakly to a Poisson point process on $(0, \infty)$ with intensity $\alpha\,x^{-1-\alpha}\,dx$; by scale invariance of normalized ratios, rescaling atoms by $\Gamma(1-\alpha)^{-1/\alpha}$ yields $\Pi = \{X_k\}_{k \ge 1}$ with $\alpha$-stable L\'evy intensity $\nu(dx) = c\,x^{-1-\alpha}\,dx$, $c = \alpha / \Gamma(1 - \alpha)$. Consequently, the ranked normalized weights $V_{(k)}^{(\ndist)} = e^{A_{(k)}}/Z_{\mathrm{all}}$ converge in distribution to $(V_{(1)}, V_{(2)}, \dots) \sim \mathrm{PD}(\alpha, 0)$ with $V_{(k)} = X_{(k)} / \sum_{j \ge 1} X_{(j)}$ \citep{pitman1997pd}.

Under $\mathrm{PD}(\alpha, 0)$, the first size-biased pick $\tilde{V}_1$ is $\mathrm{Beta}(1-\alpha, \alpha)$ \citep[Corollary~3]{pitman1997pd}, so by \citet[eq.~(6)]{pitman1997pd} the Herfindahl participation ratio is $\E[\sum_{j=1}^\infty V_{(j)}^2] = \E[\tilde{V}_1] = 1 - \alpha = 1 - 1/\spreadratio$. Because $V_{(2)} > 0$ almost surely and $\sum_{j=1}^\infty V_{(j)} = 1$, we have $V_{(1)} > \sum_{j=1}^\infty V_{(j)}^2$ almost surely, whence $1 - 1/\spreadratio < \E[V_{(1)}] < 1$ strictly.

To derive the exact single-integral form \citep[cf.][Proposition~17]{pitman1997pd}, note that $\nu$ is diffuse (so $\Pi$ has a.s.\ distinct atoms) and write $V_{(1)} = \sum_{x \in \Pi} \frac{x}{x + \sum_{y \in \Pi \setminus \{x\}} y}\,\ind\{\Pi(x, \infty) = 0\}$. Applying the Laplace identity $\frac{x}{x+S} = \int_0^\infty x e^{-t(x+S)}\,dt$, Tonelli's theorem, and the Slivnyak--Mecke theorem yields
\[
  \E[V_{(1)}]
  = \int_0^\infty dt \int_0^\infty x e^{-tx}\,\Prob\big(\Pi(x, \infty) = 0\big)\,
    \E\!\left[\exp\!\Big(-t \sum_{y \in \Pi \cap (0, x)} y\Big)\right]\nu(dx).
\]
By Campbell's formula for the Poisson process $\Pi$, $\Prob(\Pi(x, \infty) = 0) = \exp(-\int_x^\infty \nu(dy))$ and $\E[\exp(-t\sum_{y \in \Pi \cap (0, x)} y)] = \exp(-\int_0^x (1 - e^{-ty})\nu(dy))$. Combining exponents via the identity $\int_0^x (1 - e^{-ty})\nu(dy) + \int_x^\infty \nu(dy) = \int_0^\infty (1 - e^{-ty})\nu(dy) + \int_x^\infty e^{-ty}\nu(dy)$, integrating by parts gives $\int_0^\infty (1 - e^{-ty}) c y^{-1-\alpha}\,dy = \frac{c}{\alpha}\Gamma(1-\alpha)\,t^\alpha = t^\alpha$, while setting $y = xv$ yields $\int_x^\infty e^{-ty} c y^{-1-\alpha}\,dy = c x^{-\alpha}\int_1^\infty e^{-txv} v^{-1-\alpha}\,dv$. Substituting $s = tx$ ($dt = ds/x$) gives
\[
  \E[V_{(1)}]
  = \int_0^\infty c e^{-s}\,ds \int_0^\infty x^{-1-\alpha}\exp\!\Big(-x^{-\alpha}\big[s^\alpha + c\int_1^\infty e^{-sv} v^{-1-\alpha}\,dv\big]\Big)\,dx.
\]
Finally, substituting $u = x^{-\alpha}$ ($x^{-1-\alpha}\,dx = -du/\alpha$, reversing limits $(\infty, 0) \to (0, \infty)$) evaluates the inner integral analytically to $\frac{c}{\alpha}[s^\alpha + c\int_1^\infty e^{-sv} v^{-1-\alpha}\,dv]^{-1}$. Multiplying numerator and denominator by $\Gamma(1-\alpha) = \alpha/c$ yields \eqref{eq:app-b-py-integral}. As $\spreadratio \downarrow 1$ ($\alpha \uparrow 1$), $\Gamma(1-\alpha) \sim (1-\alpha)^{-1} \to \infty$ while $s^\alpha > 0$, so dominated convergence yields $\lim_{\spreadratio \downarrow 1} \E[V_{(1)}] = 0$.
\end{proof}

\noindent\emph{Numerical verification of \eqref{eq:app-b-py-integral}:} Across $\spreadratio \in \{1.05, 1.07, 1.09, 1.10, 1.20, 1.25, 1.50, 2.00, 3.00\}$, the exact Pitman--Yor integral yields $\E[V_{(1)}] = 13.05\%, 16.28\%, 19.10\%, 20.39\%, 30.54\%, 34.42\%, 48.03\%, 62.65\%, 75.86\%$ (strictly exceeding the Herfindahl participation ratio $1 - 1/\spreadratio = 4.76\%$--$66.67\%$, with $\spreadratio = 1.07, 1.09$ approximating \QwenThirtyTwo{} at $\ncand = 1{,}000, 2{,}000$, where unrounded $\hat{\spreadratio}_{1\mathrm{k}} = 1.0703$ gives $16.34\%$ in \Cref{tab:app-b-rem-finite}), matching an independent $20{,}000$-draw Poisson-point-process Monte Carlo simulation to maximum discrepancy $0.0026$.

\needspace{6\baselineskip}
\begin{proposition}[Two-Population $\ln\ncand$ Scaling in the Uncondensed Regime]
\label{prop:app-b-twopop}
Hold the target log-partition $A_{\targetrow}$, baseline non-target weight $Z_{\mathrm{base}}(\ncand_0) > 0$, and background parameters $(\mu_{A,1}, \sigma_{A,1})$ fixed with $\ncand$, and expand a nested benchmark from $\ncand_0$ core items by appending $\ncand - \ncand_0$ i.i.d.\ background distractors $A_r \sim \mathcal{N}(\mu_{A,1}, \sigma_{A,1}^2)$ with finite mean weight $\bar{w}_1 \triangleq \E[e^{A_r}] = e^{\mu_{A,1} + \sigma_{A,1}^2/2}$. Define the deterministic leading log-odds curve $\ell(\ncand) \triangleq A_{\targetrow} - \ln\!\big(Z_{\mathrm{base}}(\ncand_0) + (\ncand - \ncand_0)\bar{w}_1\big)$. Then, as $\ncand \to \infty$,
\begin{equation}
  \operatorname{logit} p_{\targetrow}(\ncand)
  = \ell(\ncand) + o_p(1),
  \qquad
  \frac{\partial \ell(\ncand)}{\partial \ln\ncand}
  = -\frac{\ncand\bar{w}_1}{Z_{\mathrm{base}}(\ncand_0) + (\ncand - \ncand_0)\bar{w}_1}.
  \label{eq:app-b-twopop}
\end{equation}
Whenever $Z_{\mathrm{base}}(\ncand_0) > \ncand_0\bar{w}_1$ (e.g., when baseline distractors have higher average relevance than added bulk distractors or $\mathrm{outside}$ carries substantial mass), the leading slope lies strictly in $(-1, 0)$ for all finite $\ncand > \ncand_0$ and approaches $-1$ as $\ncand \to \infty$.
\end{proposition}

\begin{proof}[Proof of \Cref{prop:app-b-twopop}]
Let $\nnew \triangleq \ncand - \ncand_0$ and $\bar{S}_{\nnew} \triangleq \frac{1}{\nnew}\sum_{r=\ncand_0+1}^{\ncand} e^{A_r}$. Since $\{e^{A_r}\}$ are i.i.d.\ lognormal with finite mean $\bar{w}_1 > 0$ and finite variance $\bar{w}_1^2(e^{\sigma_{A,1}^2} - 1)$, Chebyshev's inequality yields $\bar{S}_{\nnew} \xrightarrow{\Prob} \bar{w}_1$ as $\ncand \to \infty$. Using the log-odds identity $\operatorname{logit} p_{\targetrow}(\ncand) = A_{\targetrow} - \ln\!\big(Z_{\mathrm{base}}(\ncand_0) + \nnew\bar{S}_{\nnew}\big)$, we obtain
\[
  \operatorname{logit} p_{\targetrow}(\ncand) - \ell(\ncand)
  = -\ln\!\left(1 + \frac{\nnew(\bar{S}_{\nnew} - \bar{w}_1)}{Z_{\mathrm{base}}(\ncand_0) + \nnew\bar{w}_1}\right).
\]
Because $0 < \frac{\nnew}{Z_{\mathrm{base}}(\ncand_0) + \nnew\bar{w}_1} \le \bar{w}_1^{-1}$ and $\bar{S}_{\nnew} - \bar{w}_1 \xrightarrow{\Prob} 0$, continuity of $\ln(1 + \cdot)$ at $0$ gives $\operatorname{logit} p_{\targetrow}(\ncand) - \ell(\ncand) \xrightarrow{\Prob} 0$. Differentiating $\ell(\ncand)$ via $\frac{\partial}{\partial \ln\ncand} = \ncand\frac{\partial}{\partial\ncand}$ gives the second identity in \eqref{eq:app-b-twopop}. When $Z_{\mathrm{base}}(\ncand_0) > \ncand_0\bar{w}_1$, the denominator equals $\ncand\bar{w}_1 + \big(Z_{\mathrm{base}}(\ncand_0) - \ncand_0\bar{w}_1\big) > \ncand\bar{w}_1 > 0$, placing the slope strictly in $(-1, 0)$ and sending it to $-1$ as $\ncand \to \infty$.
\end{proof}

\begin{remark}[Reconciling fixed-$\sigma_{A,1}$ logarithmic decay with triangular-array $\spreadratio$-scaling and mild $\hat{\sigma}_A$ drift]
\label{rem:app-b-slope-drift}
\Cref{prop:app-b-rem} and \Cref{prop:app-b-twopop} capture complementary asymptotic regimes (noting that \Cref{thm:main}(2) models \emph{distinct} i.i.d.\ distractor draws): \Cref{prop:app-b-rem} takes a triangular-array limit $\sigma_A(\ndist) \sim \spreadratio\sqrt{2\ln\ndist}$ to characterize the $\spreadratio = 1$ transition (under which $\ln Z_{\mathrm{all}} - \mu_A(\ndist) \sim (1 + \spreadratio^2)\ln\ndist$ for $\spreadratio < 1$), whereas \Cref{prop:app-b-twopop} holds $\mu_{A,1} - A_{\targetrow}$ and $\sigma_{A,1}$ fixed with $\ncand$ (asymptotically $\spreadratio_{\ndist} \to 0$) to model empirical finite-scale expansion, bounding the tail log-odds slope by $\le 1$ whenever $Z_{\mathrm{base}}(\ncand_0) > \ncand_0\bar{w}_1$. Empirically (\Cref{tab:app-b-twopop}), \GemmaFour{} exhibits sub-unit slopes ($+0.25$ to $+0.39$), whereas \textup{\textsc{Qwen3}} and \LlamaEight{} exhibit slopes slightly above unity ($+1.04$ to $+1.20$), reflecting both finite-$\ncand$ REM/Jensen curvature and modest upward $\hat{\sigma}_A$ drift with $\ncand$ (e.g., $2.53 \to 2.88 \to 3.00$ on \QwenEight{}, $3.31 \to 3.98 \to 4.25$ on \QwenThirtyTwo{}), which raises the target-referenced mean background weight $e^{\mu_{A,1}(\ncand) - A_{\targetrow}(\ncand) + \sigma_{A,1}(\ncand)^2/2}$ with context scale.
\end{remark}

\subsection{Proof of \texorpdfstring{\Cref{cor:sharpening}}{Corollary 1.1} and Non-Monotonicity Counterexample}
\label{app:cor11}

\begin{proof}[Proof of \Cref{cor:sharpening}]
Let $p_{\targetrow}(\beta) \triangleq \sum_{i \in \targetrow} e^{\beta s_i} / \sum_{j \in \mathcal{I}^{(\ncand)}} e^{\beta s_j}$ denote attention under uniform post-hoc inverse-temperature scaling $\beta \ge 1$ on fixed pre-softmax scores $\{s_j\}_{j \in \mathcal{I}^{(\ncand)}}$.

\emph{Part~(i) (Zero-token iso-length invariance).}
Across our length-matched controls (\ArmHigh, \ArmPad, and \ArmRep), total prompt length $\seqlen$ is identical to the exact token ($0$-token difference), so at any matched query offset the attended causal context length $t = |\mathcal{I}^{(\ncand)}|$ is likewise identical. Therefore, for a fixed head, any purely length-dependent temperature schedule---whether a function of prompt length $\beta = f(\seqlen)$ (\texttt{YaRN} attention scaling, \citealp{peng2024yarn}) or of attended causal length $\beta \propto \log t$ (post-hoc fixed-score Scalable-Softmax / \texttt{SSMax}, \citealp{nakanishi2025ssmax})---applies the same scalar factor $\beta$ to both $\ncand_0 = 60$ and $\ncand_1 \in \{500, 1{,}000, 2{,}000\}$ prompts, so it cannot adapt sharpening to the added candidates ($\ncand_1 - \ncand_0$).

\emph{Part~(ii) (Negative-margin sharpening barrier).}
Let $T \triangleq \max_{i \in \targetrow} s_i$, $\tau \triangleq |\targetrow|$, and $D_{\ncand} \triangleq \max_{r \notin U}\max_{j \in r} s_j$, attained at some distractor token $j^* \notin \targetrow$ (since $\targetrow \in U$). Assume $\margin \triangleq T - D_{\ncand} < 0$, so $T - D_{\ncand} = -|\margin|$, and define the baseline ($\beta = 1$) row-LSE margin $\marginlse \triangleq A_{\targetrow} - D_{\ncand}$. For every $i \in \targetrow$, $s_i \le T$ implies $u_i \triangleq e^{s_i - T} \in (0, 1]$. Because $u^\beta \le u$ for all $u \in (0, 1]$ and all $\beta \ge 1$,
\[
  \sum_{i \in \targetrow} e^{\beta(s_i - T)}
  = \sum_{i \in \targetrow} u_i^\beta
  \le \sum_{i \in \targetrow} u_i
  = e^{A_{\targetrow} - T}
  \le \tau.
\]
Meanwhile, the non-target denominator satisfies $\sum_{j \notin \targetrow} e^{\beta(s_j - D_{\ncand})} \ge e^{\beta(s_{j^*} - D_{\ncand})} = 1$. Combining both bounds gives, for every $\beta \ge 1$,
\begin{equation}
\begin{aligned}
  \frac{p_{\targetrow}(\beta)}{1 - p_{\targetrow}(\beta)}
  &= e^{\beta(T - D_{\ncand})}\,\frac{\sum_{i \in \targetrow} e^{\beta(s_i - T)}}{\sum_{j \notin \targetrow} e^{\beta(s_j - D_{\ncand})}}
  \le e^{(A_{\targetrow} - T) - \beta|\margin|} \\
  &= \exp\!\Big(\marginlse - (\beta - 1)|\margin|\Big)
  \le \tau\,e^{-\beta|\margin|}
  \xrightarrow{\beta \to \infty} 0,
\end{aligned}
\label{eq:app-b-cor-bound}
\end{equation}
where we used $A_{\targetrow} - T - |\margin| = A_{\targetrow} - T - (D_{\ncand} - T) = A_{\targetrow} - D_{\ncand} = \marginlse$. In particular: (1) the upper bound in \eqref{eq:app-b-cor-bound} decreases strictly monotonically in $\beta$ and drives $p_{\targetrow}(\beta) \to 0$ exponentially as $\beta \to \infty$ (with $p_{\targetrow}(\beta) < 1/2$ for all $\beta > \ln\tau / |\margin|$); and (2) whenever $\marginlse < 0$ (zero $\tau$-slack), $\frac{p_{\targetrow}(\beta)}{1 - p_{\targetrow}(\beta)} \le e^{\marginlse} < 1$, whence $p_{\targetrow}(\beta) \le \big(1 + e^{|\marginlse| + (\beta - 1)|\margin|}\big)^{-1} < 1/2$ holds \emph{uniformly} for every $\beta \ge 1$.
\end{proof}

\begin{remark}[Why $p_{\targetrow}(\beta)$ itself is not globally monotonic in $\beta$: explicit counterexample]
\label{rem:app-b-nonmonotone}
\Cref{cor:sharpening} guarantees that the \emph{upper bound} \eqref{eq:app-b-cor-bound} decays monotonically and that $p_{\targetrow}(\beta)$ can never reach $1/2$ (when $\marginlse < 0$) before collapsing to $0$; it does \emph{not} claim that $p_{\targetrow}(\beta)$ itself decreases monotonically for every $\beta \ge 1$. For example, consider a single target token ($\tau = 1$) with $s_{\targetrow} = 5.0$, a peak distractor $s_{\mathrm{peak}} = 5.1$ ($\margin = \marginlse = -0.1 < 0$), and $1{,}000$ weak background tokens at $s_b = 0.0$. At $\beta = 1$, tail mass suppresses both $\targetrow$ and $\peakrow$, giving $p_{\targetrow}(1) = 0.1131$. Moderate sharpening suppresses the weak tail faster than $\peakrow$ overtakes $\targetrow$, transiently raising $p_{\targetrow}(2) = 0.4411$ (peaking at $p_{\targetrow}(2.12) = 0.4423 < 1/2$), before the negative margin drives target attention down to $p_{\targetrow}(10) = 0.2689$ and $p_{\targetrow}(50) = 0.0067 \to 0$. At every $\beta \ge 1$, the exact bound \eqref{eq:app-b-cor-bound} holds ($0.1131 < 0.4750$ at $\beta = 1$; $0.4411 < 0.4502$ at $\beta = 2$; $0.0067 = 0.0067$ at $\beta = 50$).
\end{remark}

\begin{remark}[Scope of \Cref{cor:sharpening} and per-head empirical grounding]
\label{rem:app-b-cor-scope}
\Cref{cor:sharpening} analyzes uniform post-hoc scalar temperature scaling $\beta s_i$ on a fixed head's static scores (isolating the attention-scaling terms of \texttt{YaRN} and post-hoc \texttt{SSMax}, though training-time \texttt{SSMax} alters learned $Q/K$ geometry; cf.\ \citealp{velickovic2025softmax}). While the single-head proof does not formally bound multi-layer feedback or dynamic top-$p$ boosting such as \texttt{DySCO} \citep{ye2026dysco} (which leaves negative frozen-KV margins against co-selected stronger rivals intact; cf.\ \texttt{Mask-Calib9}), our all-head multi-layer $\beta$-sharpening sweep (\Cref{app:c-p4-baselines}) confirms the same collapse ($21.6\% \to 7.2\%$). Empirically, on the $\nsamp = 97$ pure single-question misread branches (\Cref{tab:app-b-eq4}), the static \ArmVan{} 9-head mean token-max margin $\bar{\Delta}_{\ncand}$ is negative on $82/97$ ($84.5\%$) of branches, individual (branch, head) token-max margins are negative on $679/873$ ($77.8\%$) of head evaluations, and $100.0\%$ ($97/97$) of branches have at least one negative retrieval head (directly activating the asymptotic $\tau e^{-\beta|\margin|}$ bound), even though \Cref{sec:generalization} shows those same static heads still place $\targetrow$ inside Top-$1.5\%$ on $95.9\%$ of branches. \Cref{app:c-p4-baselines} directly tests post-hoc $\beta$-sharpening across all $\nsamp = 97$ branches ($\beta \in \{1.5, 2, 4, 8\}$ generatively, up to $\beta = 16$ analytically) and all $873$ retrieval-head evaluations, confirming the transient \cref{rem:app-b-nonmonotone} bump (observed on $201/679$ individual negative-margin heads) followed by collapse ($6.95\% \to 1.38\%$ mean analytical attention across the $679$ negative-margin heads; all-head generative repair $21.6\% \to 7.2\%$ overall and $19.5\% \to 6.1\%$ on the $82$ negative-margin branches).
\end{remark}

\subsection{Unified 9-Model \textup{\textsc{GraphWalks}} Finite-\texorpdfstring{$\ndist$}{n} REM, Shapley Dilution, and Raw-Ledger Audit}
\label{app:finite-n}\label{app:shapley-tables}

Finite-size rounding smooths the asymptotic $\ndist \to \infty$ boundary of \Cref{thm:main}(2) ($\E[V_{(1)}] = 0$ for $\spreadratio < 1$) into a near-linear transition from $7.07\%$ to $42.15\%$ across $\spreadratio \in [0.46, 1.07]$ at $\ndist = 1{,}000$. \Cref{tab:app-b-rem-finite} unifies all $9$ models ($4$ families) at $\ncand = 1{,}000$ and $6$ models at $\ncand = 2{,}000$ on our synthetic \textup{\textsc{GraphWalks}}-format BFS suite ($96$ held-out items $\times$ $9$ heads, strictly disjoint from the $24$ \texttt{rlg\_dev} head-calibration items):
\begin{enumerate}[leftmargin=1.6em,itemsep=4pt,topsep=4pt]
  \item \textbf{Finite-$\ndist$ REM ($10\mathrm{k}$ MC, seed~$42$):} Zero fitted parameters achieve $r = 0.9610$ ($p = 3.71 \times 10^{-5}$), $\rho = 0.9667$, $\mathrm{MAE} = 5.38\pp$, and $\mathrm{RMSE} = 6.40\pp$ ($\hat{\sigma}_A@60$ extrapolation $r = 0.9357$, $p = 2.09 \times 10^{-4}$; 4-family means $r = 0.9694$, $p = 0.0306$). Because the idealized i.i.d.\ Gaussian baseline slightly over-predicts peak share (mean $\mathrm{MC} - \mathrm{Emp} = +4.22\pp$ at $1\mathrm{k}$, $+6.07\pp$ at $2\mathrm{k}$), it acts as a conservative bound---empirical models are even more tail-diluted, tracing primarily to sub-Gaussian extreme-value damping (item~3) and cross-head $\sigma_A$ heterogeneity.
  \item \textbf{Shapley attribution \& $\ln\ncand$ scaling:} Every row closes $\Delta\operatorname{logit} p_{\targetrow}$ to $\le 10^{-9}$; model-mean anti-bundling holds on $9/9$ ($1\mathrm{k}$) and $6/6$ ($2\mathrm{k}$), amplifying tail-to-peak ratios to $4.27\times$--$9.85\times$ ($1\mathrm{k}$) and $4.66\times$--$11.25\times$ ($2\mathrm{k}$) on all $6/6$ ($1\mathrm{k}$) and $4/4$ ($2\mathrm{k}$) models with $\tilde{\phi}(\mathrm{peak}) < 0$ (Aumann--IG: $2.31\times$--$7.37\times$; \GemmaFour{} is pure-tail). Tail log-odds $\ln\ncand$ fits give $R^2 \in [0.890, 0.999]$. The $13$ matched model-tier cells across \Cref{tab:app-a-staircase}a and \Cref{tab:app-a-gw}b yield cross-task $r = 0.8049$ ($p = 9.04 \times 10^{-4}$) for tail mass vs.\ H2P-first ($r = -0.8220$ margin; $r = 0.8782$ H2P-all).
  \item \textbf{Raw-ledger audit (\LlamaEight{}, $864$ head-item instances):} At $\ncand = 1{,}000$, distractor $A_r$ closely follow normality (Q--Q $R^2 = 0.9967$, median $0.9974$, IQR $[0.9961, 0.9983]$), with skewness $+0.059$ (IQR $[-0.047, +0.154]$) and excess kurtosis $-0.027$ (IQR $[-0.191, +0.107]$). Across the nine \LlamaEight{} heads, per-head $(\mathrm{MC} - \mathrm{Emp})$ REM residuals correlate strongly with excess kurtosis ($r = -0.905$, $p < 10^{-3}$) and empirical $Z_{\max}$ ($r = -0.922$, $p < 10^{-3}$); this sub-Gaussian extreme-value damping mechanism is consistent with why \QwenFourteen{} and \QwenThirtyTwo{} (which additionally use QK-Norm) sit slightly more tail-dominated than i.i.d.\ Gaussian draws. Antithetic Monte Carlo Micro-Shapley estimates ($64$ pairs) agree with $256$ pairs to within $0.003$ nats.
\end{enumerate}

\begin{table}[htbp]
\centering
\caption{\textbf{Unified 9-model \textup{\textsc{GraphWalks}} diagnostic ledger} ($96$ items $\times$ $9$ retrieval heads; $4$ families) at $\ncand = 1{,}000$ (top) and $\ncand = 2{,}000$ (bottom): $\hat{\sigma}_A$ drift, $\hat{\spreadratio}_{\ncand}$, empirical vs.\ zero-parameter finite-$\ndist$ REM peak share ($10\mathrm{k}$ MC), $\Delta\operatorname{logit} p_{\targetrow}$, 4-group ($\mathcal{G}_4$)/Micro-Shapley/Aumann--IG dilution (closure $\le 10^{-9}$; $9/9$ and $6/6$ anti-bundling), and $\ln\ncand$ tail log-odds slope ($R^2$, fitted across all available tiers: $5$ up to $1\mathrm{k}$, $6$ up to $2\mathrm{k}$).}
\label{tab:app-b-rem-finite}\label{tab:app-b-shapley}\label{tab:app-b-twopop}
\footnotesize
\renewcommand{\arraystretch}{1.08}
\setlength{\tabcolsep}{1.8pt}
\begin{tabular}{@{}lcccccccc@{}}
\toprule
Model & \makecell{$\hat{\sigma}_A$\\($60{\to}\ncand$)} & $\hat{\spreadratio}_{\ncand}$ & \makecell{Peak \%\\(Emp / MC)} & \makecell{$\Delta\operatorname{logit}$\\$p_{\targetrow}$} & \makecell{4-Grp\\Ratio} & \makecell{\textbf{Clean Micro}\\\textbf{Tail / Peak (Ratio)}} & \makecell{IG\\Ratio} & \makecell{Tail Slope\\($\ln\ncand\,R^2$)} \\
\midrule
\multicolumn{9}{@{}l}{\textit{Uniform $\ncand = 1{,}000$ ($9$ models; $r(\hat{\spreadratio},\mathrm{Emp}){=}0.962$, $r(\mathrm{MC},\mathrm{Emp}){=}0.961$, $\mathrm{MAE}{=}5.38\pp$; \LlamaEight{} Q--Q $R^2{=}0.997$)}} \\
\addlinespace[1.5pt]
\textup{\textsc{Gemma-4-12B}}  & $1.37{\scriptstyle\to}1.72$ & $0.463$ & $9.70 / 7.07$   & $-0.269$ & $158\times$   & $\mathbf{-0.373/{+}0.007}$ (pure tail) & $67.2\times$  & $+0.257$ ($0.972$) \\
\textup{\textsc{Gemma-4-E4B}}  & $1.47{\scriptstyle\to}1.87$ & $0.503$ & $7.63 / 8.91$   & $-0.243$ & $206\times$   & $\mathbf{-0.348/{+}0.000}$ (pure tail) & $522\times$   & $+0.386$ ($0.999$) \\
\textup{\textsc{Gemma-4-31B}}  & $1.49{\scriptstyle\to}1.89$ & $0.508$ & $11.77 / 9.18$  & $+0.028$ & pure tail     & $\mathbf{-0.261/{+}0.026}$ (pure tail) & pure tail     & $+0.247$ ($0.993$) \\
\addlinespace[2.5pt]
\LlamaEight                    & $2.09{\scriptstyle\to}2.42$ & $0.651$ & $14.68 / 17.45$ & $-2.098$ & $4.00\times$  & $\mathbf{-1.483/{-}0.151}$ ($\mathbf{9.85\times}$) & $6.96\times$ & $+1.041$ ($0.959$) \\
\QwenEight                     & $2.53{\scriptstyle\to}2.88$ & $0.774$ & $18.33 / 25.37$ & $-1.767$ & $3.22\times$  & $\mathbf{-1.374/{-}0.199}$ ($\mathbf{6.92\times}$) & $5.06\times$ & $+1.117$ ($0.959$) \\
\QwenFour                      & $2.65{\scriptstyle\to}3.00$ & $0.806$ & $20.89 / 27.43$ & $-2.221$ & $2.52\times$  & $\mathbf{-1.719/{-}0.284}$ ($\mathbf{6.05\times}$) & $3.90\times$ & $+1.200$ ($0.947$) \\
\Magistral                     & $2.55{\scriptstyle\to}3.25$ & $0.875$ & $27.51 / 31.67$ & $-1.581$ & $2.28\times$  & $\mathbf{-1.112/{-}0.244}$ ($\mathbf{4.55\times}$) & $3.08\times$ & $+0.985$ ($0.974$) \\
\QwenFourteen                  & $2.79{\scriptstyle\to}3.48$ & $0.935$ & $22.62 / 35.13$ & $-0.916$ & $3.29\times$  & $\mathbf{-0.791/{-}0.126}$ ($\mathbf{6.28\times}$) & $4.79\times$ & $+1.135$ ($0.890$) \\
\rowcolor{RowHighlight}
\QwenThirtyTwo                 & $3.31{\scriptstyle\to}3.98$ & $\mathbf{1.070}$ & $33.26 / 42.15$ & $-1.044$ & $1.82\times$  & $\mathbf{-0.865/{-}0.203}$ ($\mathbf{4.27\times}$) & $2.31\times$ & $+1.165$ ($0.923$) \\
\midrule
\multicolumn{9}{@{}l}{\textit{Extended $\ncand = 2{,}000$ ($6$ models; asymptotic Pitman--Yor $\E[V_{(1)}] = 16.34\% / 19.10\%$ on \QwenThirtyTwo{} at $1\mathrm{k}/2\mathrm{k}$, $0\%$ on all $\hat{\spreadratio} < 1$)}} \\
\addlinespace[1.5pt]
\textup{\textsc{Gemma-4-12B}}  & $1.37{\scriptstyle\to}1.81$ & $0.463$ & $6.77 / 5.71$   & $-0.274$ & pure tail     & $\mathbf{-0.434/{+}0.031}$ (pure tail) & pure tail     & --- \\
\textup{\textsc{Gemma-4-31B}}  & $1.49{\scriptstyle\to}1.95$ & $0.501$ & $9.85 / 7.34$   & $-0.099$ & pure tail     & $\mathbf{-0.383/{+}0.023}$ (pure tail) & pure tail     & --- \\
\addlinespace[2.5pt]
\QwenEight                     & $2.53{\scriptstyle\to}3.00$ & $0.770$ & $13.35 / 23.56$ & $-2.863$ & $3.23\times$  & $\mathbf{-2.387/{-}0.212}$ ($\mathbf{11.25\times}$) & $7.37\times$ & --- \\
\QwenFourteen                  & $2.79{\scriptstyle\to}3.48$ & $0.893$ & $20.56 / 31.37$ & $-2.573$ & $2.33\times$  & $\mathbf{-2.151/{-}0.318}$ ($\mathbf{6.77\times}$)  & $4.07\times$ & --- \\
\Magistral                     & $2.55{\scriptstyle\to}3.53$ & $0.906$ & $26.12 / 32.16$ & $-2.200$ & $2.08\times$  & $\mathbf{-1.666/{-}0.357}$ ($\mathbf{4.66\times}$)  & $2.87\times$ & --- \\
\rowcolor{RowHighlight}
\QwenThirtyTwo                 & $3.31{\scriptstyle\to}4.25$ & $\mathbf{1.090}$ & $29.14 / 42.09$ & $-2.344$ & $1.69\times$  & $\mathbf{-1.939/{-}0.371}$ ($\mathbf{5.23\times}$)  & $2.68\times$ & --- \\
\bottomrule
\end{tabular}
\end{table}

\FloatBarrier
\needspace{5\baselineskip}
\subsection{Gauge-Consistency Verification of \texorpdfstring{\Cref{sec:kv_channel}}{Section 5} Bilinear Co-Alignment (\texorpdfstring{$\nsamp = 97$, $\nclust = 47$}{N=97, G=47})}
\label{app:eq4-gauge}

\begin{remark}[Gauge-invariance and selection-bias checks for \Cref{sec:kv_channel}]
\label{rem:app-b-eq4-gauge}
To verify that our bilinear $q{\cdot}k$ decomposition (\cref{eq:bilinear-decomp}; motivated by joint Q- and K-composition in \citealp{elhage2021mathematical}) is neither a target-token selection ($i^*$) nor uncentered-shift artifact on $\nsamp{=}97$ branches ($\nclust{=}47$, max FP32 error $9.54{\times}10^{-6}$, $k_i \triangleq K_i / \sqrt{d_h}$, $i^* = \arg\max_{i\in\targetrow} q_{K+V}\!\cdot\!k_{\mathrm{fresh},i}$), three checks hold (\Cref{tab:app-b-eq4}):
(1)~\textbf{Negligible $i^*$ bias}: unfixed cell-wise row maxima preserve $95.4\%$ of synergy ($+9.877$ vs.\ $+10.348$ nats; $+7.04$--$+11.68$ across models);
(2)~\textbf{Shift-invariant margin $2{\times}2$}: on $M(q;K) = \max_{i\in\targetrow} q{\cdot}k_i - \max_{r\notin U}\max_{j\in r} q{\cdot}k_j$ (net $+4.105$), pure $q{\times}K$ cross-products give \mbox{$\Delta M_K{=}\mathbf{-3.636}$}, \mbox{$\Delta M_Q{=}\mathbf{-1.348}$} (down to $-0.23$ on \QwenThirtyTwo{} as $q_{K+V}$ also lowers distractors), and interaction $\mathbf{+9.089}$ nats (behavioral layer-split $2{\times}2$: $\mathbf{+7.976}$);
(3)~\textbf{Support sparsity}: only $0.225\%$ of rows update, so $\dk_j{\equiv}0$ and $\dq{\cdot}\dk_j{\equiv}0$ across $>99.7\%$ of distractors, confirming \mbox{$\dq{\cdot}\dk_{i^*}{=}{+}10.348$} is strictly selective.
\end{remark}

\begin{table}[htbp]
\centering
\caption{\textbf{Per-model gauge-consistency verification of the bilinear $q{\cdot}k$ decomposition from \Cref{sec:kv_channel}}, shift-invariant 9-head margin $2{\times}2$ effects ($\Delta M_K$, $\Delta M_Q$, behavioral/cross $M_{2{\times}2}$), and \ArmVan{} negative token-max margin rates ($\nsamp = 97$, $\nclust = 47$).}
\label{tab:app-b-eq4}
\footnotesize
\renewcommand{\arraystretch}{1.08}
\setlength{\tabcolsep}{2.1pt}
\begin{tabular}{@{}lccccccccccc@{}}
\toprule
& \multicolumn{5}{c}{\textbf{Bilinear $q{\cdot}k$ Decomposition (nats)}} & \multicolumn{4}{c}{\textbf{Shift-Invariant Margin $2{\times}2$}} & \multicolumn{2}{c}{\ArmVan{} \textbf{Neg.}} \\
\cmidrule(lr){2-6}\cmidrule(lr){7-10}\cmidrule(lr){11-12}
\makecell[l]{Model\\($\nsamp, \lsplit$)} & Tot. & \makecell{$q_{\mathrm{stat}}$\\$\cdot\dk_{i^*}$} & \makecell{$\dq\cdot$\\$k_{\mathrm{stat}, i^*}$} & \makecell{$\dq\cdot$\\$\dk_{i^*}$} & \makecell{Row-\\Max} & $\Delta M_K$ & $\Delta M_Q$ & \makecell{$M_{2\times 2}$\\(Beh.)} & \makecell{$M_{2\times 2}$\\(Cross)} & \makecell{Br.\\(\%)} & \makecell{Hd.\\(\%)} \\
\midrule
\makecell[l]{\QwenEight{}\\[-1pt]\scriptsize($25$, L20)}     & $+2.153$ & $-3.823$ & $-4.437$ & $+10.413$ & $+10.054$ & $-3.530$ & $-1.847$ & $+9.474$  & $+9.497$  & \makecell{$24/25$\\[-1pt]\scriptsize($96.0\%$)} & \makecell{$197/225$\\[-1pt]\scriptsize($87.6\%$)} \\
\makecell[l]{\QwenFourteen{}\\[-1pt]\scriptsize($25$, L23)}  & $+0.616$ & $-5.136$ & $-6.589$ & $+12.341$ & $+11.676$ & $-4.471$ & $-2.646$ & $+10.877$ & $+10.787$ & \makecell{$20/25$\\[-1pt]\scriptsize($80.0\%$)} & \makecell{$167/225$\\[-1pt]\scriptsize($74.2\%$)} \\
\makecell[l]{\QwenThirtyTwo{}\\[-1pt]\scriptsize($22$, L45)} & $+2.918$ & $-5.075$ & $-3.591$ & $+11.584$ & $+10.859$ & $-4.419$ & $-0.227$ & $+3.828$  & $+9.868$  & \makecell{$20/22$\\[-1pt]\scriptsize($90.9\%$)} & \makecell{$159/198$\\[-1pt]\scriptsize($80.3\%$)} \\
\makecell[l]{\Magistral{}\\[-1pt]\scriptsize($25$, L18)}     & $+1.936$ & $-2.666$ & $-2.603$ & $+7.204$  & $+7.038$  & $-2.217$ & $-0.538$ & $+7.228$  & $+6.295$  & \makecell{$18/25$\\[-1pt]\scriptsize($72.0\%$)} & \makecell{$156/225$\\[-1pt]\scriptsize($69.3\%$)} \\
\midrule
\rowcolor{RowSummary}
\makecell[l]{\textbf{Pooled}\\[-1pt]\scriptsize($97, \nclust{=}47$)} & $\mathbf{+1.874}$ & $\mathbf{-4.147}$ & $\mathbf{-4.327}$ & $\mathbf{+10.348}$ & $\mathbf{+9.877}$ & $\mathbf{-3.636}$ & $\mathbf{-1.348}$ & $\mathbf{+7.976}$ & $\mathbf{+9.089}$ & \makecell{$\mathbf{82/97}$\\[-1pt]\scriptsize($\mathbf{84.5\%}$)} & \makecell{$\mathbf{679/873}$\\[-1pt]\scriptsize($\mathbf{77.8\%}$)} \\
\addlinespace[1.5pt]
\bottomrule
\end{tabular}
\end{table}
\everydisplay{}

\FloatBarrier
\needspace{10\baselineskip}
\section{Full Causal KV Replacement Matrices, Per-Head Diagnostics, and Online Refresh}
\label{app:kv_diagnostics}\label{app:c}

This appendix provides the complete pure single-question causal intervention ledgers backing \Cref{sec:kv_channel} and \Cref{tab:kv_matrix}: (i)~the 9-arm $\nsamp = 97$ ($\nclust = 47$) KV replacement matrix merged with within-arm retrieval-margin $\AUROC$ diagnostics (\Cref{app:c-p0b-matrix}); (ii)~per-head Q/K-composition profiles diagnosing \QwenThirtyTwo{}'s \texttt{L45}--\texttt{L54} static-$V$ poisoning reversal (\Cref{app:c-32b-heads}); (iii)~the minimal-span suffix-replay ablation across $w \in \{1, 8, 16, 32, 64, \text{Full}\}$ (\Cref{app:c-b1-span}); (iv)~end-to-end online sparse refresh, \Magistral{} trigger cadence, and the $8$-item \ArmRF{} residual-failure audit (\Cref{app:c-reread-p0c}); and (v)~static-KV masking and empirical $\beta$-sharpening baselines (\Cref{app:c-p4-baselines}).

\subsection{Full 9-Arm Causal KV Matrix and Within-Arm Margin \texorpdfstring{$\AUROC$ ($\nsamp = 97$, $\nclust = 47$)}{AUROC (N=97, G=47)}}
\label{app:c-p0b-matrix}\label{app:c-within-arm}

All $\nsamp = 97$ Hop-2+ misread branches are harvested from unbundled single-question greedy trajectories using a cap of up to $25$ eligible target-named misread events per model across a $66$-table superset overlapping the $12$ held-out tables: $25$ on \QwenEight{} ($\nclust = 18$), $25$ on \QwenFourteen{} ($\nclust = 22$), $22$ on \QwenThirtyTwo{} ($\nclust = 20$, exhausting all $66$ tables), and $25$ on \Magistral{} ($\nclust = 17$), spanning $\nclust = 47$ unique tables ($34/97$ held-out, $63/97$ expansion/extra).

Each surgical arm decodes a deterministic $128$-token continuation after the copula token, updating only $\NumTabTwoNamedRows$ named rows on average ($\NumTabTwoNamedPct\%$ of table rows: $2.72/1\mathrm{k}$, $2.68/1\mathrm{k}$, $2.41/1\mathrm{k}$, $2.40/2\mathrm{k}$) with FP32 RoPE position rotation (max writeback logit discrepancy $2.86 \times 10^{-4}$), leaving $>99.7\%$ of table KV bit-for-bit identical to \ArmVan{}. Split layers use $\lsplit = \min\{\text{retrieval head layers}\}$: $\NumTabTwoSplitEightB$ (\QwenEight{}, $36$L, $55.6\%$), $\NumTabTwoSplitFourteenB$ (\QwenFourteen{}, $40$L, $57.5\%$), $\NumTabTwoSplitThirtyTwoB$ (\QwenThirtyTwo{}, $64$L, $70.3\%$), and $\NumTabTwoSplitMag$ (\Magistral{}, $40$L, $45.0\%$).

Under the 7-test table-clustered Holm--Bonferroni family ($\nclust = 47$, \Cref{tab:app-c-p0b}), All-Layer Sparse $K{+}V$ ($\NumTabTwoKvAcc\%$, $84/97$) significantly outperforms \ArmVan{} ($+86.6\pp$ $[+80.2, +92.9]$, $\pholm = 3.98 \times 10^{-13}$), \texttt{K-only} ($+82.5\pp$, $\pholm = 6.82 \times 10^{-13}$), \texttt{V-only} ($+80.4\pp$, $\pholm = 2.27 \times 10^{-12}$), \texttt{Late-Layer KV Only} ($+75.3\pp$, $\pholm = 7.28 \times 10^{-12}$), and \texttt{Early-Layer KV Only} ($+62.9\pp$, $\pholm = 4.37 \times 10^{-11}$), while matching full-table \ArmTB{} ($\NumTabTwoTraceBeforeAcc\%$, $3{:}4$ flips, cluster Wilcoxon $p = \NumTabTwoTraceBeforeP$, exact McNemar $p = \NumTabTwoTraceBeforeMcnemarP$) at higher 9-head margin ($\NumTabTwoKvMargin$ vs.\ $\NumTabTwoTraceBeforeMargin$) and zero prompt expansion. Excluding $5$ branches with prior target mentions leaves $82/92 = \NumTabTwoKvLeakFreeAcc\%$ leak-free repair; rolling back only the $\NumTabTwoNamedPct\%$ named rows on the $89$ \ArmRF{}-repaired branches destroys $\NumRevNamedLossPct\%$ of repairs ($72.7\% / 61.9\% / 50.0\% / 83.3\%$) vs.\ $\NumRevMatchedLossPct\%$ for equal-count random rows ($0\% / 0\% / 3.03\% / 0\%$).

Static \ArmVan{} margins are negative on $\NumPzeroBVanNegMarginK/97 = \NumPzeroBVanNegMarginPct\%$ of branches ($96.0\% / 80.0\% / 90.9\% / 72.0\%$), directly instantiating \Cref{cor:sharpening}. Across all $8$ non-Vanilla arms ($\nsamp = \NumPzeroBNonVanN$), the 9-head margin separates repaired from unrepaired continuations with $\AUROC = \NumPzeroBNonVanAuroc$ (branch-demeaned $0.9544$; zero-threshold accuracy $93.81\%$; all 9 arms $\nsamp = 873$: $\AUROC = \NumPzeroBAllArmsAuroc$), and $\NumPzeroBSigArmsCount/8$ individual arms reach two-sided Mann--Whitney~$U$ significance ($p \le 0.0214$; only \texttt{K-only} is non-significant at $n_+ = 4$).

\begin{table}[htbp]
\centering
\caption{\textbf{Complete 9-arm pure single-question causal KV matrix and within-arm retrieval-margin $\AUROC$} ($\nsamp = 97$, $\nclust = 47$ tables; $\NumTabTwoNamedRows$ named rows $= \NumTabTwoNamedPct\%$). Values report repair \% ($k$); brackets show $\nclust = 47$ 95\% bootstrap CIs ($20\mathrm{k}$ draws). Margin is 9-head mean at \texttt{is}; Attn is table-normalized target attention \%; MWU $p$ is two-sided Mann--Whitney~$U$ within each arm (pooled 8 non-Vanilla $\nsamp = \NumPzeroBNonVanN$: $\AUROC = \NumPzeroBNonVanAuroc$, branch-demeaned $0.9544$; all 9 arms $\nsamp = 873$: $\AUROC = \NumPzeroBAllArmsAuroc$; ns = not significant at $p < 0.05$).}
\label{tab:app-c-p0b}\label{tab:app-c-auroc}
\footnotesize
\renewcommand{\arraystretch}{1.12}
\setlength{\tabcolsep}{2.3pt}
\begin{tabular}{@{}lccccccc@{}}
\toprule
& \multicolumn{4}{c}{\textbf{Per-Model Repair \% ($k$)}} & \multicolumn{3}{c}{\textbf{Pooled Diagnostics ($\nsamp{=}97$)}} \\
\cmidrule(lr){2-5}\cmidrule(lr){6-8}
Surgical Arm & \makecell{\QwenEight{}\\($25$)} & \makecell{\QwenFourteen{}\\($25$)} & \makecell{\QwenThirtyTwo{}\\($22$)} & \makecell{\Magistral{}\\($25$)} & \makecell{Repair \% ($k$)\\{[95\% CI]}} & \makecell{Margin /\\Attn \%} & \makecell{Within-Arm\\$\AUROC$ ($p$)} \\
\midrule
\ArmVan{} (Static) & $0.0$ ($0$) & $0.0$ ($0$) & $0.0$ ($0$) & $0.0$ ($0$) & \makecell{$0.0$ ($0$)\\[-0.5pt]\scriptsize$[0.0, 0.0]$} & $\NumTabTwoVanMargin\tblslash\NumTabTwoVanAttn$ & --- ($n_+{=}0$) \\
\addlinespace[1.5pt]
\texttt{K-only} (All layers) & $0.0$ ($0$) & $4.0$ ($1$) & $4.5$ ($1$) & $8.0$ ($2$) & \makecell{$\NumTabTwoKonlyAcc$ ($4$)\\[-0.5pt]\scriptsize$[0.9, 8.7]$} & $\NumTabTwoKonlyMargin\tblslash 2.2$ & \makecell{$0.702$\\[-0.5pt]\scriptsize($\NumPzeroBKonlyMwuP$, ns)} \\
\addlinespace[1.5pt]
\texttt{V-only} (All layers) & $4.0$ ($1$) & $4.0$ ($1$) & $9.1$ ($2$) & $8.0$ ($2$) & \makecell{$\NumTabTwoVonlyAcc$ ($6$)\\[-0.5pt]\scriptsize$[2.0, 11.9]$} & $\NumTabTwoVonlyMargin\tblslash 3.3$ & \makecell{$0.777$\\[-0.5pt]\scriptsize($0.021$)} \\
\addlinespace[1.5pt]
Late-Layer KV Only & $\NumTabTwoEightBLateKvAcc$ ($0$) & $\NumTabTwoFourteenBLateKvAcc$ ($0$) & $\NumTabTwoThirtyTwoBLateKvAcc$ ($10$) & $\NumTabTwoMagLateKvAcc$ ($1$) & \makecell{$\NumTabTwoLateKvAcc$ ($11$)\\[-0.5pt]\scriptsize$[5.7, 17.8]$} & $\NumTabTwoLateKvMargin\tblslash\NumTabTwoLateKvAttn$ & \makecell{$0.955$\\[-0.5pt]\scriptsize($\tighttimes{1.0\times 10^{-6}}$)} \\
\addlinespace[1.5pt]
Early-Layer KV Only & $\NumTabTwoEightBEarlyKvAcc$ ($2$) & $\NumTabTwoFourteenBEarlyKvAcc$ ($1$) & $\NumTabTwoThirtyTwoBEarlyKvAcc$ ($14$) & $\NumTabTwoMagEarlyKvAcc$ ($6$) & \makecell{$\NumTabTwoEarlyKvAcc$ ($23$)\\[-0.5pt]\scriptsize$[16.7, 31.5]$} & $\NumTabTwoEarlyKvMargin\tblslash\NumTabTwoEarlyKvAttn$ & \makecell{$0.913$\\[-0.5pt]\scriptsize($\tighttimes{2.5\times 10^{-9}}$)} \\
\addlinespace[1.5pt]
Early $K{+}V$ + Late $K$ & $\NumTabTwoEightBStaticVAcc$ ($8$) & $\NumTabTwoFourteenBStaticVAcc$ ($15$) & $\NumTabTwoThirtyTwoBStaticVAcc^{\dagger}$ ($2$) & $\NumTabTwoMagStaticVAcc$ ($24$) & \makecell{$\NumTabTwoEarlyKvLateKAcc$ ($49$)\\[-0.5pt]\scriptsize$[39.2, 62.2]$} & $\NumTabTwoEarlyKvLateKMargin\tblslash\NumTabTwoEarlyKvLateKAttn$ & \makecell{$0.939$\\[-0.5pt]\scriptsize($\tighttimes{9.3\times 10^{-14}}$)} \\
\midrule
\rowcolor{RowHighlight}
\textbf{All-Layer Sparse $K{+}V$} & $\mathbf{\NumTabTwoEightBKvAcc}$ ($20$) & $\mathbf{\NumTabTwoFourteenBKvAcc}$ ($20$) & $\mathbf{\NumTabTwoThirtyTwoBKvAcc}$ ($20$) & $\mathbf{\NumTabTwoMagKvAcc}$ ($24$) & \makecell{$\mathbf{\NumTabTwoKvAcc}$ ($84$)\\[-0.5pt]\scriptsize$[80.2, 92.9]$} & $\mathbf{\NumTabTwoKvMargin}\tblslash\mathbf{\NumTabTwoKvAttn}$ & \makecell{$\mathbf{0.959}$\\[-0.5pt]\scriptsize($\tighttimes{1.2\times 10^{-7}}$)} \\
\addlinespace[1.5pt]
\ArmTB{} (Prefix) & $84.0$ ($21$) & $84.0$ ($21$) & $95.5$ ($21$) & $\NumTabTwoMagTraceBeforeAcc$ ($22$) & \makecell{$\NumTabTwoTraceBeforeAcc$ ($85$)\\[-0.5pt]\scriptsize$[80.8, 94.3]$} & $\NumTabTwoTraceBeforeMargin\tblslash\NumTabTwoTraceBeforeAttn$ & \makecell{$0.958$\\[-0.5pt]\scriptsize($\tighttimes{3.2\times 10^{-7}}$)} \\
\addlinespace[1.5pt]
\ArmRF{} (Ceiling) & $88.0$ ($22$) & $84.0$ ($21$) & $100.0$ ($22$) & $96.0$ ($24$) & \makecell{$\NumTabTwoReReadFullAcc$ ($89$)\\[-0.5pt]\scriptsize$[87.1, 96.3]$} & $\NumTabTwoReReadFullMargin\tblslash\NumTabTwoReReadFullAttn$ & \makecell{$0.999$\\[-0.5pt]\scriptsize($\tighttimes{2.8\times 10^{-11}}$)} \\
\bottomrule
\end{tabular}

\vspace{2pt}
\begin{minipage}{\textwidth}
\scriptsize
\emph{Notes.} ${}^{\dagger}$\QwenThirtyTwo{} drops $\NumTabTwoThirtyTwoBReversalPP\pp$ below \texttt{Early-Layer KV Only} ($12/0$ broken/gained, exact McNemar $p = \NumTabTwoThirtyTwoBReversalP$; \Cref{app:c-32b-heads}).
\end{minipage}
\end{table}

\needspace{5\baselineskip}
\subsection{Cross-Model Q/K-Composition Divergence and \QwenThirtyTwo{} Static-\texorpdfstring{$V$}{V} Poisoning}
\label{app:c-32b-heads}

A central cross-model finding in \Cref{tab:kv_matrix} and \Cref{tab:app-c-p0b} is the behavioral divergence of \texttt{Early K+V + Late K} (refreshing early $K{+}V$ and late $K$ while leaving late $V_{\mathrm{stat}}$ frozen at layers $\ge \lsplit$). Repair drops from $\NumTabTwoMagStaticVAcc\%$ on \Magistral{} ($\lsplit = 18$, $45.0\%$ depth) and $\NumTabTwoFourteenBStaticVAcc\%$ on \QwenFourteen{} ($\lsplit = 23$, $57.5\%$) to $\NumTabTwoEightBStaticVAcc\%$ on \QwenEight{} ($\lsplit = 20$, $55.6\%$), and reverses sign to $\NumTabTwoThirtyTwoBStaticVAcc\%$ on \QwenThirtyTwo{} ($\lsplit = 45$, $70.3\%$ depth), falling $\NumTabTwoThirtyTwoBReversalPP\pp$ below \texttt{Early-Layer KV Only} ($\NumTabTwoThirtyTwoBEarlyKvAcc\% \to \NumTabTwoThirtyTwoBStaticVAcc\%$, $12$ broken / $0$ gained, exact McNemar $p = \NumTabTwoThirtyTwoBReversalP$).

\begin{figure}[htbp]
  \centering
  \includegraphics[width=\textwidth]{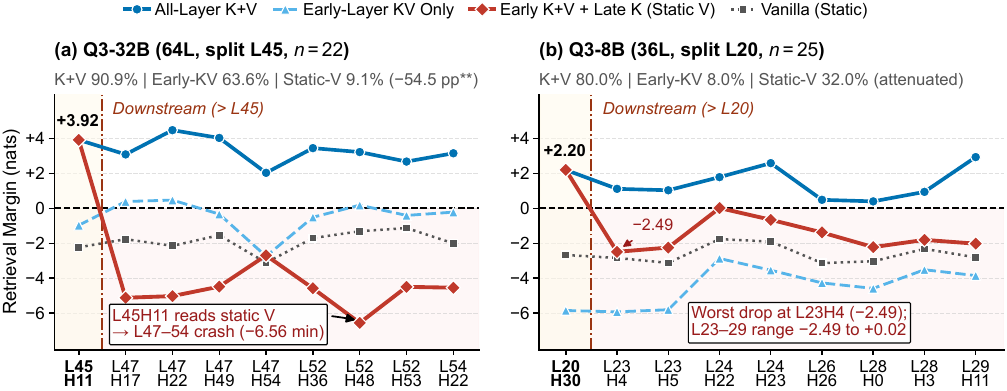}
  \caption{\textbf{Per-head retrieval-margin diagnostics across the $9$ calibrated retrieval heads} of \QwenThirtyTwo{} (a, $64$L, $\lsplit = 45$ [$70.3\%$ depth], $n = 22$) and \QwenEight{} (b, $36$L, $\lsplit = 20$ [$55.6\%$ depth], $n = 25$). At the split-layer head (\texttt{L45H11} / \texttt{L20H30}), \texttt{Early K+V + Late K (Static V)} matches \texttt{All-Layer K+V} identically ($+3.92$ / $+2.20$ nats) before stale $V_{\mathrm{stat}}$ readout crashes all $8$ downstream heads on \QwenThirtyTwo{} ($-2.69$ to $-6.56$ nats; repair drops $63.6\% \to 9.1\%$, $12/0$, $p = \NumTabTwoThirtyTwoBReversalP$) and attenuates downstream heads on \QwenEight{} (down to $-2.49$ nats at \texttt{L23H4}; $80.0\% \to 32.0\%$).}
  \label{fig:app-c-32b-heads}
\end{figure}

\Cref{fig:app-c-32b-heads} isolates the exact per-head mechanism across all $9$ calibrated heads. On \QwenThirtyTwo{}, the split-layer head \texttt{L45H11} attains an identical $+3.92$-nat margin under both \texttt{K+V} and \texttt{Early K+V + Late K} (because layers $<45$ and \texttt{L45} keys are identical), yet attending strongly to named rows at \texttt{L45} copies stale $V_{\mathrm{stat}}$ into the refreshed residual stream, poisoning all $8$ downstream heads \texttt{L47}--\texttt{L54} to $-2.69$ through $-6.56$ nats (9-head mean $-3.73$ vs.\ $+3.34$ under \texttt{K+V}, $-0.46$ under \texttt{Early-Layer KV Only}, and $-1.88$ under \ArmVan{}; verbatim Trace~2 in \Cref{app:f-traces}). \QwenEight{} exhibits the same cliff in milder form (\texttt{L20H30} matches $+2.20$, then all $8$ downstream heads \texttt{L23}--\texttt{L29} drop to $-2.49$ through $+0.02$, mean $-1.18$ vs.\ $+1.50$ under \texttt{K+V}), whereas on \Magistral{} \texttt{L18H10} ($+3.22$) leaves all $8$ downstream heads \texttt{L24}--\texttt{L30} positive ($+0.53$ to $+3.19$). Static $V$ therefore holds the factual payload, but deep multi-stage Q/K-composition cascades require paired late-layer $K{+}V$ refresh to remain on-manifold.

\needspace{5\baselineskip}
\subsection{Minimal-Span Suffix Replay Ablation (Zero-Replay Overwrite)}
\label{app:c-b1-span}

To test whether suffix replay can be eliminated by overwriting refreshed $K{+}V$ entries in-place just before a failing lookup, we sweep the replayed trailing window $w \in \{1, 8, 16, 32, 64\}$ across all $\nsamp = \NumTabTwoN$ branches ($\nclust = \NumTabTwoG$, the same $\NumTabTwoNamedPct\%$ named spans as in \Cref{app:c-p0b-matrix}). For each span $w$, \texttt{prefix[:-w]} stays frozen in static \ArmVan{} KV; we overwrite the named rows' all-layer $K{+}V$ with FP32 RoPE-rotated entries and forward-propagate only the trailing $w$ tokens ($w{=}1$ replays $0$ prior tokens, saving $100\%$ of replay FLOPs). Splitting query rotation into direct and replay parts ($\dq_{\mathrm{full}} = \dq_{\mathrm{dir}}^{(w)} + \dq_{\mathrm{rep}}^{(w)}$) yields a 5-term bilinear identity verified to $\max\text{err} = \NumBOneMaxFiveTermErr$ across all $97$ branches and $5$ spans.

\begin{figure}[htbp]
  \centering
  \includegraphics[width=\textwidth]{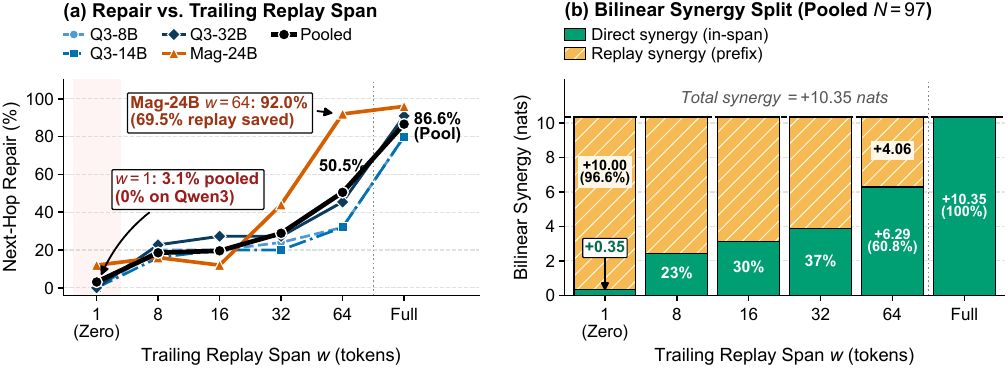}
  \caption{\textbf{Minimal-span suffix replay ablation} ($\nsamp = \NumTabTwoN$, $\nclust = \NumTabTwoG$). \textbf{(a)}~Next-hop repair vs.\ trailing replay span $w \in \{1, 8, 16, 32, 64, \text{Full}\}$: strict zero-replay overwrite ($w{=}1$) collapses to $\NumBOneSpanOneAcc\%$ pooled ($0\%$ on \textup{\textsc{Qwen3}}), while $w{=}64$ reaches $\NumBOneMagSpanSixtyFourAcc\%$ on compact-trace \Magistral{} ($\NumBOneMagSpanSixtyFourSavedPct\%$ replay saved). \textbf{(b)}~Pooled 5-term bilinear synergy split ($\max\text{err} = \NumBOneMaxFiveTermErr$): the $\NumBOneFullSyn$-nat synergy shifts from $\NumBOneSpanOneRepShare\%$ replay-driven at $w{=}1$ to $\NumBOneSpanSixtyFourDirShare\%$ direct at $w{=}64$.}
  \label{fig:app-c-b1-span}
\end{figure}

As shown in \Cref{fig:app-c-b1-span} and \Cref{tab:app-c-b1-span}, strict zero-replay overwrite ($w{=}1$) collapses to $\NumBOneSpanOneAcc\%$ pooled ($0.0\%$ on all \textup{\textsc{Qwen3}}, $\NumBOneMagSpanOneAcc\%$ on \Magistral{}; even $100\%$ full-table overwrite at $w{=}1$ reaches only $\NumBOneRrSpanOneAcc\%$), because single-token vertical propagation delivers only $\dq_{\mathrm{dir}}^{(1)} \cdot \dk = \NumBOneSpanOneDirSyn$ nats ($\NumBOneSpanOneDirShare\%$) vs.\ $\NumBOneSpanOneRepSyn$ nats ($\NumBOneSpanOneRepShare\%$) from horizontal query rotation across prior reasoning tokens. Expanding to $w{=}64$ lifts pooled repair to $\NumBOneSpanSixtyFourAcc\%$ ($\NumBOneSpanSixtyFourSavedPct\%$ replay saved, $\NumBOneSpanSixtyFourRedX\times$ reduction) and already recovers $\NumBOneMagSpanSixtyFourAcc\%$ ($23/25$) on compact-trace \Magistral{} (mean full replay $205.2$ tok, $\NumBOneMagSpanSixtyFourSavedPct\%$ saved) vs.\ $\NumBOneEightBSpanSixtyFourAcc\%$--$\NumBOneThirtyTwoBSpanSixtyFourAcc\%$ on longer-trace \textup{\textsc{Qwen3}} ($416.9$--$678.8$ tok), showing that native sparse refresh should trigger \emph{proactively} at hop boundaries rather than retroactively.

\paragraph{Bridge-onset step-function law and cross-family key rotation.}
Stratifying all $84 \times 5 = 420$ KV-repairable $(\text{branch}, w)$ evaluations by the character-interpolated token distance from the cut to the bridge entity's last mention ($\mathrm{last}_B$) and first appearance ($\mathrm{first}_B$, i.e., exact hop onset) reveals a sharp phase transition at $w / \mathrm{first}_B = 1$:
(i)~$w < \mathrm{last}_B$ ($n = 106$): $4.7\%$ repair, margin $-5.62$, direct synergy share $4.5\%$, $\cos(\dq_{\mathrm{dir}}, \dq_{\mathrm{full}}) = +0.188$;
(ii)~$\mathrm{last}_B \le w < \mathrm{first}_B$ ($n = 265$, covering the final lookup clause but not hop onset): $24.9\%$ repair, margin $-2.90$, direct synergy $33.8\%$, $\cos = +0.588$;
(iii)~$w \ge \mathrm{first}_B$ ($n = 49$, crossing hop onset): repair jumps to $\mathbf{93.9\%}$ (margin $+2.13$, table attn $58.6\%$, direct synergy $87.7\%$, $\cos = \mathbf{+0.949}$).
This step explains the $w = 64$ cross-family split: $24/24$ ($100\%$) of \Magistral{}'s repairable branches satisfy $\mathrm{first}_B \le 64$ (mean $38.1$ tok; $23/24 = 95.8\%$ repaired), whereas on \QwenEight{} and \QwenFourteen{} $w = 64$ repairs $100.0\%$ ($6/6$ each) when $\mathrm{first}_B \le 64$ vs.\ $14.3\%$ ($2/14$ each) when $\mathrm{first}_B > 64$ (\QwenThirtyTwo{}: $75.0\%$ vs.\ $33.3\%$).
Vector geometry further unifies \Cref{app:c-32b-heads}: stateful re-encoding rotates target keys by $46.4^{\circ}$--$48.0^{\circ}$ ($\cos = 0.668$--$0.689$) across \textup{\textsc{Qwen3}} vs.\ only $29.8^{\circ}$ ($\cos = 0.868$) on \Magistral{}, accounting for \Magistral{}'s $96.0\%$ static-$V$ survival and $12.0\%$ $w{=}1$ repair.

\begin{table}[htbp]
\centering
\caption{\textbf{Complete minimal-span suffix replay ablation across all four primary models} ($\nsamp = \NumTabTwoN$, $\nclust = \NumTabTwoG$, the same $\NumTabTwoNamedPct\%$ named spans as in \Cref{tab:app-c-p0b}). All \texttt{Sparse} ($w$) arms freeze \texttt{[table + prefix[:-w]]} in static KV and forward-propagate only the trailing $w$ tokens ($w{=}1$ replays $0$ prior tokens). Replay Saved (\% of replay TFLOPs) is relative to full-prefix replay (mean $678.8 / 526.0 / 416.9 / 205.2$ tok; pooled $458.0$ tok).}
\label{tab:app-c-b1-span}
\footnotesize
\renewcommand{\arraystretch}{1.08}
\setlength{\tabcolsep}{1.9pt}
\begin{tabular}{@{}lcccccccccc@{}}
\toprule
& \multicolumn{4}{c}{\textbf{Per-Model Repair \% ($k$)}} & \multicolumn{3}{c}{\textbf{Pooled ($\nsamp{=}97$)}} & \multicolumn{2}{c}{\textbf{Synergy (nats)}} & \\
\cmidrule(lr){2-5}\cmidrule(lr){6-8}\cmidrule(lr){9-10}
Arm (Span $w$) & \makecell{\QwenEight{}\\($25$)} & \makecell{\QwenFourteen{}\\($25$)} & \makecell{\QwenThirtyTwo{}\\($22$)} & \makecell{\Magistral{}\\($25$)} & \makecell{Repair\\\% ($k$)} & \makecell{9h\\Marg.} & \makecell{Attn\\\%} & \makecell{$\dq_{\mathrm{dir}}$\\$\cdot\dk$} & \makecell{$\dq_{\mathrm{rep}}$\\$\cdot\dk$} & \makecell{Replay\\Saved} \\
\midrule
\ArmVan{} & $0.0\%$ ($0$) & $0.0\%$ ($0$) & $0.0\%$ ($0$) & $0.0\%$ ($0$) & $0.0\%$ ($0$) & $-1.82$ & $14.3$ & --- & --- & --- \\
Sparse ($w{=}1$) & $0.0\%$ ($0$) & $0.0\%$ ($0$) & $0.0\%$ ($0$) & $\NumBOneMagSpanOneAcc\%$ ($3$) & $\NumBOneSpanOneAcc\%$ ($\NumBOneSpanOneK$) & $\NumBOneSpanOneMargin$ & $\NumBOneSpanOneAttn$ & $\NumBOneSpanOneDirSyn$ & $\NumBOneSpanOneRepSyn$ & $100.0\%$ \\
Sparse ($w{=}8$) & $20.0\%$ ($5$) & $16.0\%$ ($4$) & $22.7\%$ ($5$) & $16.0\%$ ($4$) & $\NumBOneSpanEightAcc\%$ ($\NumBOneSpanEightK$) & $\NumBOneSpanEightMargin$ & $\NumBOneSpanEightAttn$ & $\NumBOneSpanEightDirSyn$ & $\NumBOneSpanEightRepSyn$ & $98.2\%$ \\
Sparse ($w{=}16$) & $20.0\%$ ($5$) & $20.0\%$ ($5$) & $27.3\%$ ($6$) & $12.0\%$ ($3$) & $\NumBOneSpanSixteenAcc\%$ ($\NumBOneSpanSixteenK$) & $\NumBOneSpanSixteenMargin$ & $\NumBOneSpanSixteenAttn$ & $\NumBOneSpanSixteenDirSyn$ & $\NumBOneSpanSixteenRepSyn$ & $96.3\%$ \\
Sparse ($w{=}32$) & $24.0\%$ ($6$) & $20.0\%$ ($5$) & $27.3\%$ ($6$) & $44.0\%$ ($11$) & $\NumBOneSpanThirtyTwoAcc\%$ ($\NumBOneSpanThirtyTwoK$) & $\NumBOneSpanThirtyTwoMargin$ & $\NumBOneSpanThirtyTwoAttn$ & $\NumBOneSpanThirtyTwoDirSyn$ & $\NumBOneSpanThirtyTwoRepSyn$ & $92.3\%$ \\
\rowcolor{RowHighlight}
\textbf{Sparse ($w{=}64$)} & $\NumBOneEightBSpanSixtyFourAcc\%$ ($8$) & $\NumBOneFourteenBSpanSixtyFourAcc\%$ ($8$) & $\NumBOneThirtyTwoBSpanSixtyFourAcc\%$ ($10$) & $\mathbf{\NumBOneMagSpanSixtyFourAcc\%}$ ($23$) & $\mathbf{\NumBOneSpanSixtyFourAcc\%}$ ($\NumBOneSpanSixtyFourK$) & $\NumBOneSpanSixtyFourMargin$ & $\NumBOneSpanSixtyFourAttn$ & $\mathbf{\NumBOneSpanSixtyFourDirSyn}$ & $\NumBOneSpanSixtyFourRepSyn$ & $\mathbf{\NumBOneSpanSixtyFourSavedPct\%}$ \\
\midrule
Full ($w{=}1$) & $0.0\%$ ($0$) & $8.0\%$ ($2$) & $4.5\%$ ($1$) & $12.0\%$ ($3$) & $\NumBOneRrSpanOneAcc\%$ ($\NumBOneRrSpanOneK$) & $\NumBOneRrSpanOneMargin$ & $\NumBOneRrSpanOneAttn$ & --- & --- & $100.0\%$ \\
Full ($w{=}32$) & $40.0\%$ ($10$) & $40.0\%$ ($10$) & $63.6\%$ ($14$) & $52.0\%$ ($13$) & $\NumBOneRrSpanThirtyTwoAcc\%$ ($\NumBOneRrSpanThirtyTwoK$) & $\NumBOneRrSpanThirtyTwoMargin$ & $\NumBOneRrSpanThirtyTwoAttn$ & --- & --- & $92.3\%$ \\
\midrule
Sparse (Full) & $80.0\%$ ($20$) & $80.0\%$ ($20$) & $90.9\%$ ($20$) & $96.0\%$ ($24$) & $\NumBOneKvFullAcc\%$ ($\NumBOneKvFullK$) & $\NumBOneKvFullMargin$ & $\NumBOneKvFullAttn$ & $\NumBOneFullSyn$ & $+0.00$ & $0.0\%$ \\
\ArmRF{} & $88.0\%$ ($22$) & $84.0\%$ ($21$) & $\NumBOneThirtyTwoBRrFullAcc\%^{\ddagger}$ ($21$) & $96.0\%$ ($24$) & $\NumBOneRrFullAcc\%$ ($\NumBOneRrFullK$) & $\NumBOneRrFullMargin$ & $\NumBOneRrFullAttn$ & --- & --- & $0.0\%$ \\
\bottomrule
\end{tabular}

\vspace{3pt}
\begin{minipage}{\textwidth}
\scriptsize
\emph{Notes.} Pure-$K$ term $\qstat \cdot \dk = -4.15$ nats across every span; per-model $w{=}64$ savings: $\NumBOneEightBSpanSixtyFourSavedPct\%$ (\QwenEight{}), $\NumBOneFourteenBSpanSixtyFourSavedPct\%$ (\QwenFourteen{}), $\NumBOneThirtyTwoBSpanSixtyFourSavedPct\%$ (\QwenThirtyTwo{}), $\NumBOneMagSpanSixtyFourSavedPct\%$ (\Magistral{}). $^{\ddagger}$One borderline BF16 continuation flip in the separate span-sweep run on \QwenThirtyTwo{} \ArmRF{} ($21/22$ vs.\ $22/22$ in \Cref{tab:app-c-p0b}); \texttt{Sparse (Full)} matches \Cref{tab:app-c-p0b} on $97/97$ branches.
\end{minipage}
\end{table}

\needspace{5\baselineskip}
\subsection{End-to-End Online Sparse Refresh, Trigger Cadence, and \ArmRF{} Residual Misses}
\label{app:c-reread-p0c}

\Cref{tab:app-c-p0c} details end-to-end online sparse named-row refresh on the $\nclust = 12$ holdout tables ($\nsamp = 384$, updating mean max $\NumPzeroCSparseRows$ rows $= \NumPzeroCSparsePct\%$ of table; fixed $128$-tok cadence on \textup{\textsc{Qwen3}} vs.\ step-boundary triggering at $24$--$64$ tok on \Magistral{}), isolating sparse KV writeback sufficiency via full-table re-encoding with named-row writeback (compact short-buffer compute is analyzed in \Cref{app:p2_compute}). Online sparse refresh produces a directional lift across all $4/4$ primary models (pooled $\NumSecFiveVanAcc\% \to \NumPzeroCSparseAcc\%$, $+\NumPzeroCSparseGainPP\pp$ $[+1.04, +8.33]$, cluster Wilcoxon $p = \NumPzeroCSparseWilcP$, cluster McNemar $p = 0.0370$; H2P-first err $\NumSecFiveVanErr\% \to \NumPzeroCSparseErr\%$, $p_{\mathrm{swap}} = 0.0176$), nearly matching full \ArmCT{}'s rescues ($+\NumPzeroCSparseRescued$ vs.\ $+\NumSecFiveCtRescued$), yet breaking $\NumPzeroCSparseHarmed$ solved items ($17/37$ hitting the $3{,}072$-token cap) and leaving individual $\nclust = 12$ per-model swings non-significant ($p = 0.22$--$0.69$), exposing the mixed-cache lag and over-triggering barrier isolated in \Cref{sec:kv_surgery}.

\begin{table}[htbp]
\centering
\caption{\textbf{End-to-end 4-model online sparse refresh ledger} ($\nclust = 12$ holdout tables, $\nsamp = 96$/model; pooled $\nsamp = 384$) comparing static \ArmVan{}, zero-oracle online sparse named-row refresh ($\NumPzeroCSparsePct\%$ rows), and $100\%$ full-table \ArmCT{} ($\ncand = 1{,}000$ on \textup{\textsc{Qwen3}}; $\ncand = 2{,}000$ on \Magistral{}; H2P-1st = hop-2+ first-pass lookup misread rate; pooled stars denote two-sided cluster Wilcoxon $p < 0.05$ [$^{*}$] and $p < 0.01$ [$^{**}$] vs.\ \ArmVan{}).}
\label{tab:app-c-p0c}
\footnotesize
\renewcommand{\arraystretch}{1.06}
\setlength{\tabcolsep}{4.0pt}
\begin{tabular}{@{}llccccccc@{}}
\toprule
Model ($\ncand$) & Arm & \makecell{Acc\\\%} & \makecell{Cap\\\%} & \makecell{H2P-1st\\Err \%} & \makecell{Mean\\\thinktag{}} & \makecell{Max\\Named \%} & \makecell{Resc./Harm\\vs.\ Van.} & \makecell{Clus.\\Wilc.\ $p$} \\
\midrule
\multirow{3}{*}{\QwenEight{} ($1\mathrm{k}$)}
  & \ArmVan{} & $76.0$ & $14.6$ & $6.25$ & $973.3$ & $0.000$ & --- & --- \\
  & Online Sparse KV & $83.3$ & $11.5$ & $4.97$ & $967.0$ & $0.461$ & $+15/{-}8$ & $0.2227$ \\
  & \ArmCT{} ($100\%$) & $97.9$ & $2.1$ & $0.53$ & $529.8$ & $100.0$ & $+21/{-}0$ & $0.0020$ \\
\addlinespace[3pt]
\multirow{3}{*}{\QwenFourteen{} ($1\mathrm{k}$)}
  & \ArmVan{} & $85.4$ & $5.2$ & $8.57$ & $584.8$ & $0.000$ & --- & --- \\
  & Online Sparse KV & $88.5$ & $3.1$ & $6.36$ & $601.5$ & $0.350$ & $+13/{-}10$ & $0.6875$ \\
  & \ArmCT{} ($100\%$) & $97.9$ & $1.0$ & $1.69$ & $364.5$ & $100.0$ & $+13/{-}1$ & $0.0078$ \\
\addlinespace[3pt]
\multirow{3}{*}{\QwenThirtyTwo{} ($1\mathrm{k}$)}
  & \ArmVan{} & $85.4$ & $9.4$ & $3.47$ & $775.7$ & $0.000$ & --- & --- \\
  & Online Sparse KV & $89.6$ & $7.3$ & $2.73$ & $675.1$ & $0.382$ & $+12/{-}8$ & $0.2188$ \\
  & \ArmCT{} ($100\%$) & $97.9$ & $1.0$ & $1.08$ & $402.1$ & $100.0$ & $+13/{-}1$ & $0.0020$ \\
\addlinespace[3pt]
\multirow{3}{*}{\Magistral{} ($2\mathrm{k}$)}
  & \ArmVan{} (\ArmHigh{}) & $69.8$ & $5.2$ & $9.36$ & $332.1$ & $0.000$ & --- & --- \\
  & Online Sparse KV & $75.0$ & $8.3$ & $1.66$ & $421.8$ & $0.204$ & $+16/{-}11$ & $0.3711$ \\
  & \texttt{Curr.-Table} Step ($100\%$) & $84.4$ & $5.2$ & $1.05$ & $319.7$ & $100.0$ & $+19/{-}5$ & $0.0215$ \\
\midrule
\rowcolor{RowSummary}
  & \ArmVan{} & $\mathbf{\NumSecFiveVanAcc}$ & $8.6$ & $\mathbf{\NumSecFiveVanErr}$ & $666.5$ & $0.000$ & --- & --- \\
\rowcolor{RowSummary}
  & Online Sparse KV & $\mathbf{\NumPzeroCSparseAcc}$ & $7.6$ & $\mathbf{\NumPzeroCSparseErr}$ & $666.3$ & $0.349$ & $\mathbf{+\NumPzeroCSparseRescued/{-}\NumPzeroCSparseHarmed}$ & $\NumPzeroCSparseWilcP^{*}$ \\
\rowcolor{RowSummary}
\multirow{-3}{*}{\textbf{Pooled ($384$)}}
  & \ArmCT{} ($100\%$) & $\mathbf{\NumSecFiveCtAcc}$ & $2.3$ & $\mathbf{\NumSecFiveCtErr}$ & $404.0$ & $100.0$ & $\mathbf{+\NumSecFiveCtRescued/{-}\NumSecFiveCtHarmed}$ & ${\tighttimes{4.88\times 10^{-4}}}^{**}$ \\
\bottomrule
\end{tabular}
\end{table}

\paragraph{Trigger cadence on \Magistral{}.}
Trigger timing is equally decisive on \Magistral{} ($\ncand = 2{,}000$, mean $332$ \thinktag{} tok): fixed $128$-token cadence yields only $70.8\%$ accuracy and $8.82\%$ H2P-first error ($+1.04\pp$ vs.\ \ArmHigh{} $69.8\%$, $p = 1.000$) because Hop-2 often fires before token $128$, whereas step-boundary triggering at newline/step breaks ($24$--$64$ tok) lifts accuracy to $\NumSecFiveMagStepAcc\%$ ($+14.6\pp$, $p = 0.0215$; $+13.5\pp$ vs.\ \texttt{Fixed-128}, $p = 0.0156$) and cuts H2P-first error to $\NumSecFiveMagStepErr\%$ ($p_{\mathrm{swap}} = 0.0024$).

\paragraph{Audit of residual \ArmRF{} misses.}
Auditing all $8/97$ residual misses under full-table \ArmRF{} ($3$ on \QwenEight{}, $4$ on \QwenFourteen{}, $1$ on \Magistral{}) shows $0/8$ truncations or empty continuations: all $8/8$ emit an immediate wrong first extracted claim, split evenly between $4$ short/medium-prefix wrong-entity or parametric intrusions ($0.6\mathrm{k}$--$2.5\mathrm{k}$ chars: $3$ parametric, $1$ rival row) and $4$ long self-doubting prefixes ($6.3\mathrm{k}$--$10.1\mathrm{k}$ chars) whose prior reasoning syntax forces hedging or refusal even after full refresh.

\needspace{5\baselineskip}
\subsection{Static-KV Masking and Empirical \texorpdfstring{$\beta$}{Beta}-Sharpening (\texorpdfstring{$\nsamp = 97, \nclust = 47$}{N=97, G=47})}
\label{app:c-p4-baselines}

On the exact same $\nsamp = 97$ ($\nclust = 47$) frozen misread branches (\ArmVan{} exact match $97/97$, max $|\Delta\text{margin}| = 0.00000$), \Cref{tab:app-c-p4-baselines} tests two orthogonal baselines against sparse $K{+}V$ refresh:
\begin{enumerate}[label=(\arabic*),leftmargin=1.6em,itemsep=3pt,topsep=3pt]
  \item \textbf{Static-KV masking (\texttt{Quest}-style row-level sparse-selection proxy, zero KV rewrite):} Using exact RoPE-preserving KV slicing (keeping only \texttt{[header + selected rows + suffix + prefix]} with original post-RoPE keys, cross-verified against explicit 4D masks; a row-level proxy for \texttt{Quest} [\citealp{tang2024quest}], which selects pages dynamically per head/layer/step via min--max key bounds and keeps the first two layers dense), retaining only the zero-regex \texttt{Calib9} (nine synthetic \textup{\textsc{GraphWalks}}-format calibrated heads; \Cref{app:e-p2}) Top-$1.5\%$ rows ($95.9\%$ target recall) repairs just $\mathbf{16.5\%}$ ($16/97$) without replay and $\mathbf{32.0\%}$ ($31/97$) even with full prefix replay---trailing \ArmShortKV{} ($82.5\%$) on the identical $1.5\%$ rows by $-66.0\pp$ ($64{:}0$, cluster Wilcoxon $p = 2.91 \times 10^{-11}$, cluster McNemar $p = 1.74 \times 10^{-7}$, exact McNemar $p = 1.08 \times 10^{-19}$) and $-50.5\pp$ ($50{:}1$, cluster Wilcoxon $p = 9.31 \times 10^{-10}$, cluster McNemar $p = 4.97 \times 10^{-7}$, McNemar $p = 4.62 \times 10^{-14}$), because static scores retain the top static rival inside Top-$1.5\%$ (margin stays $-1.43$ over the $n = 93$ target-recalled branches). Even omnisciently keeping only mentioned rows (\texttt{Mask-Oracle}, deleting non-mentioned rows: $99.77\%$ of the table, including unmentioned $r_{\mathrm{peak}}$) reaches only $72.2\%$ ($69.1\%$ with replay), trailing All-Layer Sparse $K{+}V$ ($86.6\%$) by $-14.4\pp$ ($15{:}1$, cluster Wilcoxon $p = 4.88 \times 10^{-4}$, McNemar $p = 5.19 \times 10^{-4}$; Replay $19{:}2$, cluster Wilcoxon $p = 5.13 \times 10^{-3}$).
  \item \textbf{Empirical post-hoc $\beta$-sharpening (direct test of \Cref{cor:sharpening}):} Uniform logit scaling $s_i \mapsto \beta s_i$ across all heads peaks weakly at $21.6\%$ ($\beta = 2$) before collapsing to $11.3\%$ ($\beta = 4$) and $\mathbf{7.2\%}$ ($\beta = 8$, margin $-19.47$). Sharpening \emph{only} the nine retrieval heads (\texttt{Beta-Calib9}) stalls at $9.8\%$--$13.4\%$ across the $82/97$ negative-margin branches ($0/22 = 0.0\%$ on \QwenThirtyTwo{} for all $\beta$) while rescuing $53.3\%$ ($8/15$) of positive-margin branches; analytically across all $873$ head evaluations, target attention monotonically collapses from $6.95\%$ ($\beta = 1$) to $3.51\%$ ($\beta = 4$) and $\mathbf{1.38\%}$ ($\beta = 16$) on the $679$ negative-margin heads while rising from $39.97\%$ to $96.69\%$ on the $194$ positive-margin heads.
\end{enumerate}

\begin{table}[htbp]
\centering
\caption{\textbf{Static-KV masking and empirical $\beta$-sharpening baselines on the exact $\nsamp = 97$ ($\nclust = 47$) misread branches.} Panel~(a) reports per-model and pooled repair \% with $\nclust = 47$ $95\%$ cluster bootstrap CIs ($20\mathrm{k}$ draws), table-normalized / full-sequence 9-head attention, and margin (\texttt{Mask-Calib9} margins average over the $n = 93$ target-recalled branches); reference rows quote \Cref{tab:app-c-p0b} and \Cref{tab:app-e-p2a}. Panel~(b) stratifies empirical $\beta$-sharpening by static 9-head branch margin ($82$ negative vs.\ $15$ positive); in \texttt{Calib9}, pooled 9-head attention ($18.3\% \to 22.4\%$) averages collapsing negative-margin heads ($6.95\% \to 1.38\%$) with saturating positive-margin heads ($39.97\% \to 96.69\%$).}
\label{tab:app-c-p4-baselines}
\footnotesize
\renewcommand{\arraystretch}{1.24}
\setlength{\tabcolsep}{1.9pt}
\begin{tabular}{@{}lccccccc@{}}
\toprule
\multicolumn{8}{@{}l}{\textit{(a) Static-KV Masking (Zero KV Rewrite) vs.\ In-Place Sparse Refresh ($\nsamp = 97$)}} \\
\midrule
Intervention Arm & \makecell{\QwenEight{}\\($25$)} & \makecell{\QwenFourteen{}\\($25$)} & \makecell{\QwenThirtyTwo{}\\($22$)} & \makecell{\Magistral{}\\($25$)} & \makecell{\textbf{Pooled \% ($k$)}\\$[95\%\text{ CI}]$} & \makecell{Tab / Full\\Attn \%} & Margin \\
\midrule
\ArmVan{} (Static KV) & $0.0\%$ & $0.0\%$ & $0.0\%$ & $0.0\%$ & \makecell{$0.0\%$ ($0$)\\[-0.5pt]\scriptsize$[0.0, 0.0]$} & $14.3\tblslash 13.2$ & $-1.82$ \\
\addlinespace[2pt]
\texttt{Mask-Calib9} (NoReplay) & $16.0\%$ & $8.0\%$ & $13.6\%$ & $28.0\%$ & \makecell{$\mathbf{16.5\%}$ ($16$)\\[-0.5pt]\scriptsize$[8.7, 26.0]$} & $17.8\tblslash 15.0$ & $-1.43$ \\
\addlinespace[2pt]
\texttt{Mask-Calib9} (Replay) & $12.0\%$ & $36.0\%$ & $45.5\%$ & $36.0\%$ & \makecell{$\mathbf{32.0\%}$ ($31$)\\[-0.5pt]\scriptsize$[23.8, 41.0]$} & $19.5\tblslash 16.1$ & $-1.41$ \\
\addlinespace[2pt]
\texttt{Mask-Oracle} (NoReplay) & $76.0\%$ & $72.0\%$ & $81.8\%$ & $60.0\%$ & \makecell{$72.2\%$ ($70$)\\[-0.5pt]\scriptsize$[62.1, 82.1]$} & $54.8\tblslash 37.0$ & $+0.73$ \\
\addlinespace[2pt]
\texttt{Mask-Oracle} (Replay) & $56.0\%$ & $68.0\%$ & $81.8\%$ & $72.0\%$ & \makecell{$69.1\%$ ($67$)\\[-0.5pt]\scriptsize$[58.6, 80.0]$} & $61.6\tblslash 30.3$ & $+1.35$ \\
\midrule
\rowcolor{RowSummary}\emph{Ref: \ArmShortKV{}} & $64.0\%$ & $76.0\%$ & $90.9\%$ & $100.0\%$ & \makecell{$\mathbf{82.5\%}$ ($80$)\\[-0.5pt]\scriptsize$[74.0, 90.4]$} & --- & --- \\
\addlinespace[2pt]
\rowcolor{RowHighlight}\emph{Ref: Sparse $K{+}V$} & $80.0\%$ & $80.0\%$ & $90.9\%$ & $96.0\%$ & \makecell{$\mathbf{86.6\%}$ ($84$)\\[-0.5pt]\scriptsize$[80.2, 92.9]$} & $64.9\tblslash\text{---}$ & $\NumTabTwoKvMargin$ \\
\addlinespace[1.5pt]
\bottomrule
\end{tabular}

\vspace{6pt}
\renewcommand{\arraystretch}{1.06}
\setlength{\tabcolsep}{1.9pt}
\begin{tabular}{@{}lcccccccc@{}}
\toprule
\multicolumn{9}{@{}l}{\textit{(b) Empirical Post-Hoc $\beta$-Sharpening Sweep (\Cref{cor:sharpening} Test; All-Head vs.\ 9-Retrieval-Head Only)}} \\
\midrule
Sharpening & \QwenEight{} & \QwenFourteen{} & \QwenThirtyTwo{} & \Magistral{} & \makecell{\textbf{All}\\($97$)} & \makecell{\textbf{Neg.}\\($82/97$)} & \makecell{Pos.\\($15/97$)} & \makecell{9h Attn /\\Margin} \\
\midrule
\texttt{AllHeads} ($\beta{=}1.5$) & $28.0\%$ & $4.0\%$  & $13.6\%$ & $24.0\%$ & $17.5\%$ & $17.1\%$ & $20.0\%$ & $18.1\%\tblslash {-}2.51$ \\
\texttt{AllHeads} ($\beta{=}2.0$) & $20.0\%$ & $12.0\%$ & $27.3\%$ & $28.0\%$ & $21.6\%$ & $19.5\%$ & $33.3\%$ & $18.8\%\tblslash {-}3.46$ \\
\texttt{AllHeads} ($\beta{=}4.0$) & $12.0\%$ & $12.0\%$ & $18.2\%$ & $4.0\%$  & $11.3\%$ & $8.5\%$  & $26.7\%$ & $16.2\%\tblslash {-}8.34$ \\
\rowcolor{RowSummary}\texttt{AllHeads} ($\beta{=}8.0$) & $12.0\%$ & $4.0\%$  & $9.1\%$  & $4.0\%$  & $\mathbf{7.2\%}$ & $\mathbf{6.1\%}$ & $13.3\%$ & $13.1\%\tblslash {-}19.47$ \\
\addlinespace[2pt]
\texttt{Calib9} ($\beta{=}1.5$)   & $12.0\%$ & $20.0\%$ & $0.0\%$  & $20.0\%$ & $13.4\%$ & $9.8\%$  & $33.3\%$ & $18.3\%\tblslash {-}2.75$ \\
\texttt{Calib9} ($\beta{=}2.0$)   & $16.0\%$ & $20.0\%$ & $0.0\%$  & $28.0\%$ & $16.5\%$ & $11.0\%$ & $46.7\%$ & $20.1\%\tblslash {-}3.68$ \\
\texttt{Calib9} ($\beta{=}4.0$)   & $16.0\%$ & $20.0\%$ & $0.0\%$  & $40.0\%$ & $19.6\%$ & $13.4\%$ & $53.3\%$ & $21.8\%\tblslash {-}7.44$ \\
\rowcolor{RowSummary}\texttt{Calib9} ($\beta{=}8.0$)   & $16.0\%$ & $16.0\%$ & $0.0\%$  & $40.0\%$ & $\mathbf{18.6\%}$ & $\mathbf{12.2\%}$ & $53.3\%$ & $22.4\%\tblslash {-}14.99$ \\
\bottomrule
\end{tabular}
\end{table}

\FloatBarrier
\needspace{10\baselineskip}
\section{Wikipedia Prose Ledger and General-Domain \textup{\textsc{MuSiQue}} Evaluation}
\label{app:generalization}\label{app:d}

This appendix documents the complete empirical ledger behind \cref{sec:generalization}: (i)~full four-model metrics, equal-compute multi-trigger \ArmQO{} controls, paired thinking-cost inflation, and repeated-relation stratification on free-text Wikipedia multi-hop prose (\cref{app:d-p1}); (ii)~our general-domain reading-comprehension audit on bridge-opaque \textup{\textsc{MuSiQue}} (\cref{app:d-musique}); and (iii)~paragraph-level sparse $K{+}V$ surgery, rollback, and zero-regex routing on \textup{\textsc{MuSiQue}} (\cref{app:d-b2-musique}).

\subsection{Full Wikipedia Multi-Hop Prose Ledger (\texorpdfstring{$N=320, G=80$}{N=320, G=80})}
\label{app:d-p1}

Our natural-prose Wikipedia benchmark comprises $80$ pairwise-disjoint 3-hop questions built by extending 2-hop 2WikiMultiHopQA dev chains \citep{ho20202wiki} with a third matching dev triple over disjoint authentic Wikipedia paragraphs ($320$ passages per question, $25{,}600$ distinct passages total; mean prompt $22{,}081$ tokens vs.\ $1{,}568$ in the $20$-passage control; $0\%$ surface entity-name overlap between the initial question and hop-2/hop-3 supporting passages), yielding $54$ diverse-relation and $26$ ($32.5\%$) repeated-relation $3{\times}\text{father}$ chains (``\emph{father of the father of the father of X}''). Each primary model runs independently under greedy decoding ($\texttt{max\_new\_tokens} = 3{,}072$) across \texttt{20\_Vanilla}, \texttt{320\_Vanilla}, single-shot \texttt{320\_Question-Only}, and stateful mid-trace \texttt{320\_Current-Prose} (every $128$ tokens on \textup{\textsc{Qwen3}}; at sentence/step boundaries on \Magistral{}; \cref{tab:app-d-p1-full}).

\begin{table}[htbp]
\centering
\caption{\textbf{Full free-text Wikipedia multi-hop prose ledger across all four primary models} ($\nsamp = 80$ items/model; pooled $\nsamp = 320, \nclust = 80$). EM denotes strict SQuAD exact match \citep{rajpurkar2016squad}; F1 is token-level F1; Hop-3 Rec.\ is the fraction of traces mentioning the gold hop-3 bridge entity; Trunc.\ is the fraction hitting the $3{,}072$-token cap; Events and TFLOPs report mean re-encoding triggers and total forward compute per item.}
\label{tab:app-d-p1-full}
\footnotesize
\renewcommand{\arraystretch}{1.06}
\setlength{\tabcolsep}{4.6pt}
\begin{tabular}{@{}llccccccc@{}}
\toprule
& & \multicolumn{5}{c}{\textbf{Accuracy, Retrieval \& Truncation (\%)}} & \multicolumn{2}{c}{\textbf{Compute}} \\
\cmidrule(lr){3-7}\cmidrule(lr){8-9}
Model & Arm & Acc & EM & F1 & Hop-3 Rec. & Trunc. & Events & TFLOPs \\
\midrule
\multirow{4}{*}{\QwenEight}
  & \texttt{20\_Vanilla}        & $\NumPoneEightBTwentyAcc$ & $78.8$ & $93.5$ & $98.8$ & $0.0$  & $0.00$ & $32.2$ \\
  & \texttt{320\_Vanilla}       & $\NumPoneEightBVanAcc$    & $28.8$ & $48.8$ & $41.3$ & $5.0$  & $0.00$ & $490.8$ \\
  & \texttt{320\_Question-Only} & $\NumPoneEightBQoAcc$     & $53.8$ & $65.7$ & $68.8$ & $17.5$ & $1.00$ & $\NumPoneEightBQoTflops$ ($\NumPoneEightBQoOverVanX\times$) \\
  & \texttt{320\_Current-Prose} & $\mathbf{\NumPoneEightBCpAcc}$ & $\mathbf{76.3}$ & $\mathbf{89.5}$ & $\mathbf{92.5}$ & $2.5$ & $5.49$ & $3{,}116.7$ ($6.35\times$) \\
\midrule
\multirow{4}{*}{\QwenFourteen}
  & \texttt{20\_Vanilla}        & $\NumPoneFourteenBTwentyAcc$ & $80.0$ & $93.6$ & $100.0$ & $0.0$  & $0.00$ & $56.3$ \\
  & \texttt{320\_Vanilla}       & $\NumPoneFourteenBVanAcc$    & $47.5$ & $65.3$ & $65.0$  & $10.0$ & $0.00$ & $838.5$ \\
  & \texttt{320\_Question-Only} & $\NumPoneFourteenBQoAcc$     & $72.5$ & $87.0$ & $88.8$  & $1.3$  & $1.00$ & $\NumPoneFourteenBQoTflops$ ($\NumPoneFourteenBQoOverVanX\times$) \\
  & \texttt{320\_Current-Prose} & $\mathbf{\NumPoneFourteenBCpAcc}$ & $\mathbf{78.8}$ & $\mathbf{92.6}$ & $\mathbf{100.0}$ & $0.0$ & $3.62$ & $3{,}790.6$ ($4.52\times$) \\
\midrule
\multirow{4}{*}{\QwenThirtyTwo}
  & \texttt{20\_Vanilla}        & $\NumPoneThirtyTwoBTwentyAcc$ & $78.8$ & $92.5$ & $100.0$ & $0.0$ & $0.00$ & $126.3$ \\
  & \texttt{320\_Vanilla}       & $\NumPoneThirtyTwoBVanAcc$    & $63.8$ & $75.8$ & $81.3$  & $6.3$ & $0.00$ & $2{,}010.0$ \\
  & \texttt{320\_Question-Only} & $\NumPoneThirtyTwoBQoAcc$     & $\mathbf{78.8}$ & $87.2$ & $92.5$ & $5.0$ & $1.00$ & $\NumPoneThirtyTwoBQoTflops$ ($\NumPoneThirtyTwoBQoOverVanX\times$) \\
  & \texttt{320\_Current-Prose} & $\mathbf{\NumPoneThirtyTwoBCpAcc}$ & $77.5$ & $\mathbf{88.8}$ & $\mathbf{95.0}$ & $2.5$ & $3.91$ & $9{,}790.8$ ($4.87\times$) \\
\midrule
\multirow{4}{*}{\Magistral}
  & \texttt{20\_Vanilla}        & $\NumPoneMagTwentyAcc$ & $66.3$ & $78.5$ & $98.8$ & $13.8$ & $0.00$ & $117.5$ \\
  & \texttt{320\_Vanilla}       & $\NumPoneMagVanAcc$    & $48.8$ & $61.7$ & $83.8$ & $12.5$ & $0.00$ & $1{,}178.5$ \\
  & \texttt{320\_Question-Only} & $\NumPoneMagQoAcc$     & $45.0$ & $54.9$ & $97.5$ & $27.5$ & $1.00$ & $\NumPoneMagQoTflops$ ($\NumPoneMagQoOverVanX\times$) \\
  & \texttt{320\_Current-Prose} & $\mathbf{\NumPoneMagCpAcc}$ & $\mathbf{50.0}$ & $\mathbf{62.0}$ & $\mathbf{98.8}$ & $17.5$ & $11.03$ & $14{,}094.1$ ($11.96\times$) \\
\midrule
\rowcolor{RowSummary}
  & \texttt{20\_Vanilla}        & $\NumPonePooledTwentyAcc$ & $\NumPonePooledTwentyEm$ & $89.5$ & $99.4$ & $3.4$  & $0.00$ & $83.1$ \\
\rowcolor{RowSummary}
  & \texttt{320\_Vanilla}       & $\NumPonePooledVanAcc$    & $\NumPonePooledVanEm$    & $62.9$ & $67.8$ & $8.4$  & $0.00$ & $\NumPonePooledVanTflops$ \\
\rowcolor{RowSummary}
  & \texttt{320\_Question-Only} & $\NumPonePooledQoAcc$     & $\NumPonePooledQoEm$     & $73.7$ & $\NumPonePooledHopThreeQo$ & $12.8$ & $1.00$ & $\NumPonePooledQoTflops$ ($\NumPonePooledQoOverVanX\times$) \\
\rowcolor{RowSummary}
\multirow{-4}{*}{\textbf{4-Model Pooled}}
  & \texttt{320\_Current-Prose} & $\mathbf{\NumPonePooledCpAcc}$ & $\mathbf{\NumPonePooledCpEm}$ & $\mathbf{83.2}$ & $\mathbf{\NumPonePooledHopThreeCp}$ & $5.6$ & $6.01$ & $\NumPonePooledCpTflops$ ($6.82\times$) \\
\bottomrule
\end{tabular}

\vspace{3pt}
\begin{minipage}{\textwidth}
\scriptsize
\emph{Notes.} Bold highlights the highest $320$-passage arm per block. On pooled $\nclust{=}80, \nsamp{=}320$, scaling $20 \to 320$ passages reduces accuracy by $\NumPonePooledDropPP\pp$ ($\pholm{=}1.23{\times}10^{-14}$); \ArmCP{} recovers $+\NumPonePooledCpGainVanPP\pp$ over \texttt{320\_Vanilla} ($111/22$, $\pholm{=}2.19{\times}10^{-11}$; $+\NumPonePooledCpEmGainVanPP\pp$ EM) and $+\NumPonePooledCpGainQoPP\pp$ over stateless \ArmQO{} ($\NumPonePooledCpVsQoRescued/\NumPonePooledCpVsQoHarmed$, \mbox{$\pholm{=}\tighttimes{\NumPonePooledCpVsQoHolmP}$}; $+8.1\pp$ EM, $+9.7\pp$ Hop-3 recall).
\end{minipage}
\end{table}

\paragraph{Equal-compute multi-trigger stateless control (\cref{tab:app-d-b3-isoqo}a).}
Because single-shot \texttt{320\_Question-Only} uses $1.00$ refresh ($\NumPonePooledQoTflops$ TFLOPs, $\NumPonePooledQoOverVanX\times$ \texttt{320\_Vanilla}) vs.\ $3.62$--$11.03$ refreshes for \ArmCP{} ($\NumPonePooledCpTflops$ TFLOPs, $\NumPonePooledCpOverQoX\times$ \ArmQO{}), we run \texttt{320\_Question-Only-IsoCompute} on \QwenEight{} and \QwenFourteen{} ($\nsamp = 80$ each) at the identical periodic cadence (caching invariant $K_{\mathrm{ctx}}(Q), V_{\mathrm{ctx}}(Q)$ while logging full multi-trigger FLOPs). Periodic stateless re-triggering yields \emph{zero} gain over single-shot \ArmQO{} (\QwenEight{}: $\NumBThreeEightBVsQoDeltaPP\pp$, $2{:}1$, $p = 1.000$; uncapped $n = 66$: $+0.00\pp$; \QwenFourteen{}: $\NumBThreeFourteenBVsQoDeltaPP\pp$, $1{:}3$, $p = 0.625$) while spending $\NumBThreeEightBOverCpX\times$ (\QwenEight{}) and $\NumBThreeFourteenBOverCpX\times$ (\QwenFourteen{}) \emph{more} compute than \ArmCP{}, which still beats \texttt{IsoCompute} by $+\NumBThreeEightBCpVsIsoDeltaPP\pp$ ($20{:}0$, \mbox{$p = \tighttimes{\NumBThreeEightBCpVsIsoP}$}; uncapped $+\NumBThreeEightBCpVsIsoUncapDeltaPP\pp$, $11{:}0$, \mbox{$p = \tighttimes{\NumBThreeEightBCpVsIsoUncapP}$}) and $+\NumBThreeFourteenBCpVsIsoDeltaPP\pp$ ($10{:}2$, $p = \NumBThreeFourteenBCpVsIsoP$; $8{:}2$ uncapped, truncation $\le \NumBThreeFourteenBCap\%$).

\paragraph{Paired prose BCU thinking cost (\cref{tab:app-d-b3-isoqo}b).}
Paired BCU \thinktag{} inflation ($20 \to 320$ passages) reproduces \textup{\textsc{Qwen3}}'s monotonic lengthening ($+\NumPoneBcuEightBPct\% \to +\NumPoneBcuFourteenBPct\% \to +\NumPoneBcuThirtyTwoBPct\%$, pooled $+\NumPoneBcuQwenThreePct\%$), whereas \Magistral{} stays flat ($\NumPoneBcuMagSignedPct\%$, $p = 0.330$ NS; unconditional all-4 inflation $+\NumPoneBcuUncondPct\%$).

\paragraph{Repeated-relation template stratification (\cref{tab:app-d-b3-isoqo}c).}
Stratifying into the $26$ repetitive $3{\times}\text{father}$ items vs.\ $54$ diverse items isolates \Magistral{}'s flat overall accuracy ($\NumPoneMagVanAcc\% \to \NumPoneMagCpAcc\%$ despite $98.8\%$ Hop-3 recall): \textup{\textsc{Qwen3}} models achieve $92.3\%$--$100.0\%$ on $3{\times}\text{father}$ under \ArmCP{}, whereas \Magistral{} collapses solely on $3{\times}\text{father}$ ($57.7\% \to \NumPoneMagThreeFCollapseAcc\%$, truncation $26.9\%$, due to a mid-chain generation-count off-by-one error; verbatim trace via \PaperCodeLink) while improving directionally on the $54$ diverse items ($\NumPoneMagNonThreeFVanAcc\% \to \NumPoneMagNonThreeFCpAcc\%$, $+14.8\pp$, $13{:}5$, descriptive $p = 0.096$ vs.\ Vanilla; $+13.0\pp$, $14{:}7$ vs.\ Q-Only).

\begin{table}[htbp]
\centering
\caption{\textbf{Wikipedia prose follow-up diagnostics:} (a)~equal-compute multi-trigger stateless \texttt{320\_Question-Only-IsoCompute} control ($\nsamp = 80$/model; compare single-shot \ArmQO{} and \ArmCP{} in \cref{tab:app-d-p1-full}); (b)~paired BCU \thinktag{} inflation ($20 \to 320$ passages); and (c)~answer accuracy (\%) stratified by diverse 3-hop ($n = 54$/model) vs.\ repeated-relation $3{\times}\text{father}$ ($n = 26$/model) templates.}
\label{tab:app-d-b3-isoqo}\label{tab:app-d-p1-bcu}\label{tab:app-d-p1-3xfather}
\footnotesize
\renewcommand{\arraystretch}{1.08}
\setlength{\tabcolsep}{4.2pt}
\begin{tabular}{@{}llccccc@{}}
\toprule
\multicolumn{7}{@{}l}{\textit{(a) Equal-Compute Multi-Trigger Stateless Control (\textup{\texttt{320\_Q-Only-IsoComp.}}, $\nsamp = 80$/model)}} \\
\midrule
Model & Arm & Acc (\%) & EM / F1 (\%) & Hop-3 (\%) & Trunc.\ (\%) & Events / TFLOPs (vs.\ CP) \\
\midrule
\QwenEight    & \texttt{IsoComp.} & $\mathbf{\NumBThreeEightBAcc}$    & $\NumBThreeEightBEm$ / $\NumBThreeEightBFOne$       & $\NumBThreeEightBHopThree$    & $\NumBThreeEightBCap$    & $\NumBThreeEightBEvents$ / $\mathbf{\NumBThreeEightBTflops}$ ($\NumBThreeEightBOverCpX\times$) \\
\QwenFourteen & \texttt{IsoComp.} & $\mathbf{\NumBThreeFourteenBAcc}$ & $\NumBThreeFourteenBEm$ / $\NumBThreeFourteenBFOne$ & $\NumBThreeFourteenBHopThree$ & $\NumBThreeFourteenBCap$ & $\NumBThreeFourteenBEvents$ / $\mathbf{\NumBThreeFourteenBTflops}$ ($\NumBThreeFourteenBOverCpX\times$) \\
\midrule
\multicolumn{7}{@{}l}{\textit{(b) Paired Both-Correct Uncapped (BCU) \thinktag{} Inflation ($20 \to 320$ Passages)}} \\
\midrule
Model / Group & Scope & Paired $n$ & Mean ($20$p) & Mean ($320$p) & $\Delta$\thinktag{} (\%) & Note \\
\midrule
\QwenEight     & $20{\scriptstyle\to}320$p & $30$ & $465.4$ & $758.5$ & $+\NumPoneBcuEightBPct\%$ & Inflates \\
\QwenFourteen  & $20{\scriptstyle\to}320$p & $45$ & $384.7$ & $633.4$ & $+\NumPoneBcuFourteenBPct\%$ & Inflates \\
\QwenThirtyTwo & $20{\scriptstyle\to}320$p & $57$ & $325.1$ & $596.0$ & $+\NumPoneBcuThirtyTwoBPct\%$ & Monotonic with scale \\
\rowcolor{RowSummary}\textbf{\textup{\textsc{Qwen3}} Pooled} & Family & $\mathbf{132}$ & $\mathbf{377.3}$ & $\mathbf{645.7}$ & $\mathbf{+\NumPoneBcuQwenThreePct\%}$ & Positive family sign \\
\Magistral     & $20{\scriptstyle\to}320$p & $43$ & $393.9$ & $384.0$ & $\NumPoneBcuMagSignedPct\%$ & Flat ($p{=}0.330$, NS) \\
\rowcolor{RowSummary}\textbf{4-Model Pooled} & All BCU & $\mathbf{175}$ & $\mathbf{381.4}$ & $\mathbf{581.4}$ & $\mathbf{+\NumPoneBcuPooledPct\%}$ & All-320 uncond.: $+\NumPoneBcuUncondPct\%$ \\
\midrule
\multicolumn{7}{@{}l}{\textit{(c) Template Stratification: Diverse ($n{=}54$/model) vs.\ Repeated-Relation $3{\times}\text{father}$ ($n{=}26$/model) Answer Accuracy (\%)}} \\
\midrule
Model & Stratum & \texttt{20\_Van.} & \texttt{320\_Van.} & \texttt{320\_QO} & \texttt{320\_CP} & Note \\
\midrule
\QwenEight    & Div.\ / $3{\times}\text{f}$ & $96.3$ / $96.2$ & $38.9$ / $34.6$ & $59.3$ / $76.9$ & $\mathbf{90.7}$ / $\mathbf{92.3}$ & Zero collapse \\
\QwenFourteen & Div.\ / $3{\times}\text{f}$ & $94.4$ / $100.0$ & $55.6$ / $65.4$ & $87.0$ / $92.3$ & $\mathbf{94.4}$ / $\mathbf{100.0}$ & Zero collapse \\
\QwenThirtyTwo& Div.\ / $3{\times}\text{f}$ & $96.3$ / $92.3$ & $70.4$ / $76.9$ & $85.2$ / $\mathbf{96.2}$ & $\mathbf{90.7}$ / $92.3$ & Zero collapse \\
\Magistral    & Div.\ / $3{\times}\text{f}$ & $87.0$ / $73.1$ & $\NumPoneMagNonThreeFVanAcc$ / $57.7$ & $64.8$ / $\NumPoneMagThreeFCollapseAcc$ & $\mathbf{\NumPoneMagNonThreeFCpAcc}$ / $\NumPoneMagThreeFCollapseAcc$ & Off-by-one miscount \\
\rowcolor{RowSummary}\textbf{4-Model Pooled} & $216$ / $104$ & $93.5$ / $90.4$ & $56.9$ / $58.7$ & $74.1$ / $74.0$ & $\mathbf{88.4}$ / $\mathbf{78.8}$ & Diverse $+31.5\pp$ vs.\ Van. \\
\bottomrule
\end{tabular}
\end{table}

\needspace{5\baselineskip}
\subsection{Bridge-Opaque \textup{\textsc{MuSiQue}} General-Domain Audit (\texorpdfstring{\QwenEight{}, $G=37, N=120$}{Qwen3-8B, G=37, N=120})}
\label{app:d-musique}

On $\nsamp = 120$ bridge-opaque 3- and 4-hop \textup{\textsc{MuSiQue-Ans}} reading-comprehension questions \citep{trivedi2022musique} ($\nclust = 37$ terminal-hop clusters, EM $\mathrm{ICC} = 0.57$--$0.59$) on \QwenEight{}, modifying its native $20$-paragraph context to expand $10 \to 50$ distractor paragraphs ($13$--$14 \to 53$--$54$ total) cuts strict EM by $10.0\pp$ ($43.3\% \to 33.3\%$, cluster Wilcoxon $p = 0.0032$; F1 $55.6\% \to 47.5\%$; containment $60.0\% \to 51.7\%$) and Hop-3 gold recall from $75.8\%$ to $\NumMusiqueHopThreeVanRec\%$ (Hop-2 $93.3\% \to 90.8\%$; \thinktag{} $1{,}056 \to 1{,}193$).

At $50$ distractor paragraphs, stateful refresh delivers broad recovery over \texttt{50\_Vanilla}: $+8.3\pp$ strict EM ($33.3\% \to \NumMusiqueEmCt\%$), $+7.1\pp$ F1 ($47.5\% \to 54.6\%$), $+10.0\pp$ containment ($51.7\% \to 61.7\%$), and $+\NumMusiqueHopThreeCtVsVanPP\pp$ format-independent Hop-3 recall ($\NumMusiqueHopThreeVanRec\% \to \NumMusiqueHopThreeCtRec\%$, $28{:}5$, clustered $p = \NumMusiqueHopThreeCtVsVanObuchP$; Hop-2 $90.8\% \to 97.5\%$; \thinktag{} $1{,}193 \to 1{,}112$), while \texttt{NoWait} ($33.3\%$ EM, $50.8\%$ F1, $65.0\%$ Hop-3, $541$ tok) and \texttt{Question-First} (question prepended before paragraphs at prefill; $38.3\%$ EM, $51.2\%$ F1, $75.0\%$ Hop-3) lag behind.

Over stateless \ArmQO{} ($\NumMusiqueEmQo\%$ EM, $54.7\%$ F1, $60.8\%$ containment, $\NumMusiqueHopThreeQoRec\%$ Hop-3, $1{,}223$ \thinktag{} tok), stateful refresh further lifts Hop-3 recall by $+\NumMusiqueHopThreeCtVsQoPP\pp$ ($15{:}5$, exact McNemar $p = \NumMusiqueHopThreeCtVsQoMcNemarP$, clustered $p = \NumMusiqueHopThreeCtVsQoObuchP$ across $\nclust = 37$ high-ICC clusters), while terminal strict EM stays matched ($\NumMusiqueEmCt\%$ vs.\ $\NumMusiqueEmQo\%$). Auditing Hop-3-recalled $\mathrm{EM} = 0$ items isolates two general-domain noise sources absent from 2Wiki: label-granularity mismatch (e.g., ``Warner Bros.\ Records Nashville'' vs.\ ``Warner Bros.\ Records'') and entity homonymy causing conservative abstention.

\needspace{5\baselineskip}
\subsection{General-Domain Paragraph-Level Sparse \texorpdfstring{$K{+}V$}{K+V} Surgery and Zero-Regex Routing on \textup{\textsc{MuSiQue}}}
\label{app:d-b2-musique}

To test whether the sparse cross-layer $K{+}V$ channel and \textup{\textsc{GraphWalks}}-calibrated heads transfer to general-domain multi-sentence prose beyond relation templates, we run offline paragraph-level KV surgery on our bridge-opaque \textup{\textsc{MuSiQue}} suite ($53$--$54$ paragraphs/item, $\approx 6.7\text{k}$ tokens) across \QwenEight{} and \QwenFourteen{} (\QwenFourteen{} 50-distractor baseline: $94.2\%$ Hop-2 / $81.7\%$ Hop-3 recall). After strict zero-leak filtering (removing any branch with prior gold-entity/alias mentions: $7$ on 8B, $1$ on 14B) and excluding $7$ branches ($4$ on 8B, $3$ on 14B) where BF16 replay tie-flips resolved the static error at the cut point, we obtain $\nsamp{=}\NumBTwoPooledN$ active leak-free branches ($\NumBTwoEightBN$ on \QwenEight{} [$18$ 3-hop, $11$ 4-hop]; $\NumBTwoFourteenBN$ on \QwenFourteen{} [$16$ 3-hop, $7$ 4-hop]; $0.0\%$ leak) and score format-independent failing-hop entity recovery (\texttt{HopRep}) over a $1{,}024$-token continuation budget (\texttt{max\_cont\_tokens} $= 1{,}024$; per-model mean $563.8$--$791.5$ tokens across surgical arms).

\begin{figure}[htbp]
  \centering
  \includegraphics[width=\textwidth]{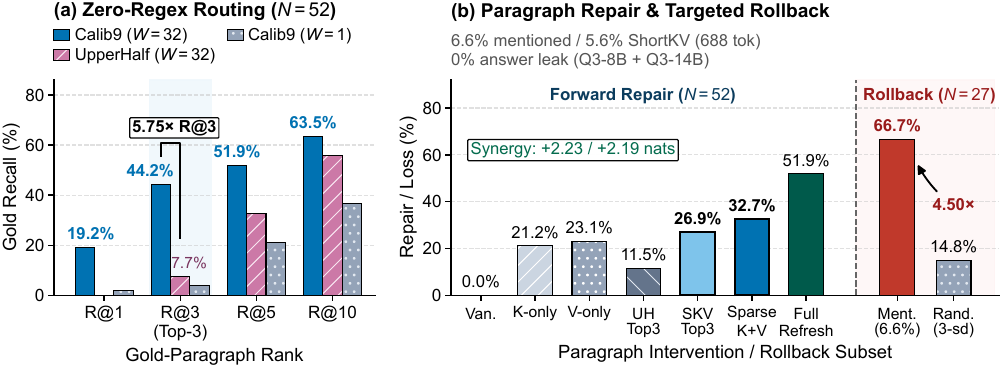}
  \caption{\textbf{General-domain \textup{\textsc{MuSiQue}} paragraph-level causal surgery and zero-regex routing} across \QwenEight{} ($n = \NumBTwoEightBN$) and \QwenFourteen{} ($n = \NumBTwoFourteenBN$; pooled $\nsamp = \NumBTwoPooledN$, $0\%$ answer leak). \textbf{(a)}~Zero-regex gold-paragraph recall from the frozen static cache: the nine \textup{\textsc{GraphWalks}}-calibrated heads (\texttt{Calib9}, $W = 32$) reach $\NumBTwoPoolCalibRThree\%$ R@3 vs.\ $\NumBTwoPoolUhRThree\%$ for uncalibrated upper-half heads ($\NumBTwoPoolCalibVsUhRThreeX\times$) and $\NumBTwoPoolWOneRThree\%$ for $W = 1$. \textbf{(b)}~Forward hop-entity repair (\texttt{Sparse-Para K+V} $\NumBTwoPoolSparseKvHopRep\%$, \texttt{ShortKV-Calib9-Top3} $\NumBTwoPoolShortKvHopRep\%$ vs.\ \texttt{UpperHalf-Top3} $\NumBTwoPoolUhShortKvHopRep\%$, \ArmRF{} $\NumBTwoPoolReReadHopRep\%$), targeted reverse rollback destruction ($\NumBTwoPoolRollbackMentPct\%$ Mentioned vs.\ $\NumBTwoPoolRollbackRandPct\%$ Random, $\NumBTwoPoolRollbackRatioX\times$, $n = \NumBTwoPoolRollbackN$), and positive bilinear synergy ($\NumBTwoPoolSparseSyn$ / $\NumBTwoPoolShortKvSyn$ nats).}
  \label{fig:app-d-musique-b2}
\end{figure}

\cref{fig:app-d-musique-b2} and \cref{tab:app-d-b2-surgery} replicate zero-regex routing transfer, sparse paragraph repair, targeted rollback, and positive bilinear synergy on general-domain paragraphs:
\begin{enumerate}[label=(\arabic*),leftmargin=1.6em,itemsep=3pt,topsep=3pt]
  \item \textbf{Cross-task routing transfer:} Zero-regex \texttt{Calib9} ($W = 32$) transfers directly from \textup{\textsc{GraphWalks}} edges to \textup{\textsc{MuSiQue}} paragraphs ($\NumBTwoPoolCalibRThree\%$ R@3, median rank $4.5$; $\NumBTwoPoolCalibVsUhRThreeX\times$ \texttt{UpperHalf} $W = 32$ and $11.5\times$ $W = 1$).
  \item \textbf{Sparse paragraph repair:} Refreshing only the $\NumBTwoMentionedParaPct\%$ mentioned paragraphs ($3.54$ paragraphs / $\NumBTwoMentionedTokPct\%$ tokens; \texttt{Sparse-Para K+V}) recovers $\NumBTwoPoolSparseKvHopRep\%$ of hop failures ($\NumBTwoPoolSparseCapturePct\%$ of the $\NumBTwoPoolReReadHopRep\%$ \ArmRF{} ceiling, bilinear synergy $\NumBTwoPoolSparseSyn$ nats, $\max\text{err} \le 9 \times 10^{-6}$), while zero-regex \texttt{ShortKV-Calib9-Top3} ($\NumBTwoShortKvParaPct\%$ paragraphs / $\NumBTwoShortKvTokPct\%$ tokens in a $\NumBTwoShortKvBufTok$-token short buffer) recovers $\NumBTwoPoolShortKvHopRep\%$ ($\NumBTwoPoolShortKvVsUhX\times$ \texttt{UpperHalf-Top3}'s $\NumBTwoPoolUhShortKvHopRep\%$, synergy $\NumBTwoPoolShortKvSyn$ nats). Single-side \texttt{K-only} and \texttt{V-only} edits trail pooled \texttt{Sparse-Para K+V} ($\NumBTwoPoolKOnlyHopRep\%$ and $\NumBTwoPoolVOnlyHopRep\%$ vs.\ $\NumBTwoPoolSparseKvHopRep\%$); even where \texttt{V-only} numerically ties on \QwenFourteen{} ($26.1\%$), single-side perturbation induces noisy off-path flips over free-form continuations (Jaccard $= 0.091$, $1/11$ overlap with \texttt{Sparse-Para K+V}; only $2/6$ align with \ArmRF{} vs.\ $5/6$ for \texttt{Sparse-Para K+V}).
  \item \textbf{Targeted rollback \& evaluation scope:} Reverting only those $\NumBTwoMentionedParaPct\%$ mentioned paragraphs on all $n = \NumBTwoPoolRollbackN$ \ArmRF{}-repaired branches ($15$ on \QwenEight{}, $12$ on \QwenFourteen{}) destroys $\NumBTwoPoolRollbackMentPct\%$ of repairs vs.\ $\NumBTwoPoolRollbackRandPct\%$ for equal-sized 3-seed random sets ($\NumBTwoPoolRollbackRatioX\times$ specificity). Because single-hop offline surgery leaves downstream hops on a frozen cache, \cref{tab:app-d-b2-surgery} evaluates format-independent failing-hop recovery (\texttt{HopRep}), matching \cref{tab:kv_matrix}'s next-hop protocol.
\end{enumerate}

\begin{table}[htbp]
\centering
\caption{\textbf{General-domain \textup{\textsc{MuSiQue}} paragraph routing, causal KV surgery, rollback, and bilinear synergy} ($\nsamp = \NumBTwoPooledN$ leak-free failures; \texttt{SKV-C9} = \texttt{ShortKV-Calib9} in $\NumBTwoShortKvBufTok$ tok; \texttt{SKV-UH} = \texttt{ShortKV-UpperHalf}; rollback $n = \NumBTwoPoolRollbackN$; bilinear $\max\text{err} \le 9 \times 10^{-6}$).}
\label{tab:app-d-b2-routing}\label{tab:app-d-b2-surgery}
\footnotesize
\renewcommand{\arraystretch}{1.08}
\setlength{\tabcolsep}{4.8pt}
\begin{tabular}{@{}lcccccc@{}}
\toprule
\multicolumn{7}{@{}l}{\textit{(a) Zero-Regex Static-Cache Paragraph Routing (\textup{\textsc{GraphWalks}}-Calibrated \textup{\texttt{Calib9}}, Zero \textup{\textsc{MuSiQue}} Tuning)}} \\
\midrule
Static-Cache Probe & \makecell{\QwenEight{}\\R@1 / R@3} & \makecell{\QwenEight{}\\R@5 / Med} & \makecell{\QwenFourteen{}\\R@1 / R@3} & \makecell{\QwenFourteen{}\\R@5 / Med} & \makecell{\textbf{Pooled ($52$)}\\R@1 / R@3 / R@5} & \makecell{\textbf{Pooled}\\R@10 / Med} \\
\midrule
\rowcolor{RowHighlight}\texttt{Calib9} ($W{=}32$) & $\mathbf{13.8}\tblslash\mathbf{41.4}$ & $\mathbf{55.2}\tblslash\mathbf{4.0}$ & $\mathbf{26.1}\tblslash\mathbf{47.8}$ & $47.8\tblslash\mathbf{6.0}$ & $\mathbf{\NumBTwoPoolCalibROne}\tblslash\mathbf{\NumBTwoPoolCalibRThree}\tblslash\mathbf{\NumBTwoPoolCalibRFive}$ & $\mathbf{\NumBTwoPoolCalibRTen}\tblslash\mathbf{4.5}$ \\
\texttt{UpperHalf} ($W{=}32$) & $0.0\tblslash 10.3$ & $20.7\tblslash 7.0$ & $0.0\tblslash 4.3$ & $47.8\tblslash 7.0$ & $0.0\tblslash\NumBTwoPoolUhRThree\tblslash\NumBTwoPoolUhRFive$ & $55.8\tblslash 7.0$ \\
\texttt{Calib9} ($W{=}1$) & $0.0\tblslash 3.4$ & $17.2\tblslash 16.0$ & $4.3\tblslash 4.3$ & $26.1\tblslash 17.0$ & $1.9\tblslash\NumBTwoPoolWOneRThree\tblslash 21.2$ & $36.5\tblslash 16.5$ \\
\bottomrule
\end{tabular}

\vspace{6pt}
\setlength{\tabcolsep}{6.5pt}
\begin{tabular}{@{}lccc@{}}
\toprule
\multicolumn{4}{@{}l}{\textit{(b) Paragraph-Level Causal KV Surgery, Targeted Rollback, and 3-Term Bilinear Co-Alignment ($\nsamp = \NumBTwoPooledN$, $0\%$ Leak)}} \\
\midrule
Arm / Diagnostic & \makecell{\QwenEight{} ($\NumBTwoEightBN$)\\HopRep} & \makecell{\QwenFourteen{} ($\NumBTwoFourteenBN$)\\HopRep} & \makecell{\textbf{Pooled ($\NumBTwoPooledN$)}\\\textbf{HopRep}} \\
\midrule
\ArmVan{} (Static) & $0.0\%$ ($0/29$) & $0.0\%$ ($0/23$) & $0.0\%$ ($0/52$) \\
\texttt{K-only} (Mentioned) & $24.1\%$ ($7/29$) & $17.4\%$ ($4/23$) & $\NumBTwoPoolKOnlyHopRep\%$ ($11/52$) \\
\texttt{V-only} (Mentioned) & $20.7\%$ ($6/29$) & $26.1\%$ ($6/23$) & $\NumBTwoPoolVOnlyHopRep\%$ ($12/52$) \\
\texttt{SKV-UH-Top3} ($5.6\%$) & $17.2\%$ ($5/29$) & $4.3\%$ ($1/23$) & $\NumBTwoPoolUhShortKvHopRep\%$ ($\NumBTwoPoolUhShortKvK/52$) \\
\rowcolor{RowSummary}\texttt{SKV-C9-Top3} ($\NumBTwoShortKvParaPct\%$) & $34.5\%$ ($10/29$) & $17.4\%$ ($4/23$) & $\mathbf{\NumBTwoPoolShortKvHopRep\%}$ ($\NumBTwoPoolShortKvK/52$) \\
\rowcolor{RowHighlight}\texttt{Sparse-Para K+V} ($\NumBTwoMentionedParaPct\%$) & $\mathbf{37.9\%}$ ($11/29$) & $\mathbf{26.1\%}$ ($6/23$) & $\mathbf{\NumBTwoPoolSparseKvHopRep\%}$ ($\NumBTwoPoolSparseKvK/52$) \\
\ArmRF{} ($100\%$ ceiling) & $51.7\%$ ($15/29$) & $52.2\%$ ($12/23$) & $\NumBTwoPoolReReadHopRep\%$ ($\NumBTwoPoolReReadK/52$) \\
\midrule
\textbf{Rollback} (Ment.\ / Rand.) & $\mathbf{\NumBTwoEightBRollbackMentPct\%}\tblslash\NumBTwoEightBRollbackRandPct\%$ ($n{=}15$) & $\mathbf{\NumBTwoFourteenBRollbackMentPct\%}\tblslash\NumBTwoFourteenBRollbackRandPct\%$ ($n{=}12$) & $\mathbf{\NumBTwoPoolRollbackMentPct\%}\tblslash\NumBTwoPoolRollbackRandPct\%$ ($\mathbf{\NumBTwoPoolRollbackRatioX\times}$, $n{=}\NumBTwoPoolRollbackN$) \\
\addlinespace[2pt]
\texttt{Sparse-Para} Bilinear (nats) & {\scriptsize$\medmuskip=2mu\thickmuskip=3mu +1.53 = -0.10 - 0.65 + \mathbf{2.29}$} & {\scriptsize$\medmuskip=2mu\thickmuskip=3mu +1.30 = +0.01 - 0.86 + \mathbf{2.15}$} & {\scriptsize$\medmuskip=2mu\thickmuskip=3mu \NumBTwoPoolSparseTot = -0.05 - 0.75 + \mathbf{2.23}$} \\
\texttt{SKV-C9-Top3} Bilinear (nats) & {\scriptsize$\medmuskip=2mu\thickmuskip=3mu +0.90 = -0.72 - 0.22 + \mathbf{1.84}$} & {\scriptsize$\medmuskip=2mu\thickmuskip=3mu +0.95 = -0.89 - 0.78 + \mathbf{2.62}$} & {\scriptsize$\medmuskip=2mu\thickmuskip=3mu \NumBTwoPoolShortKvTot = -0.79 - 0.47 + \mathbf{2.19}$} \\
\bottomrule
\end{tabular}
\end{table}

\FloatBarrier
\needspace{10\baselineskip}
\section{Zero-Regex Short-Buffer Compute Anatomy and Majority-Voting Pareto Analysis}
\label{app:p2_compute}\label{app:e}

\subsection{Offline/Online \texorpdfstring{\ShortKV{}}{ShortKV} Ledger and Exact Forward FLOPs Decomposition}
\label{app:e-p2}\label{app:e-flops}

For each primary model, $9$ retrieval heads (\texttt{Calib9}) are calibrated once on $24$ synthetic low-load \textup{\textsc{GraphWalks}}-format BFS dev items (\texttt{rlg\_dev}, built with the prompt template and 10-hex edge schema of \citealp{openai2025graphwalks}; strictly disjoint from both the $96$ nested \textup{\textsc{GraphWalks}}-format evaluation items and official \textup{\textsc{GraphWalks}} instances, with zero 2Wiki/\textup{\textsc{MuSiQue}} overlap) by ranking all $(l, h)$ pairs across full-attention layers by mean target-row softmax attention mass $\frac{1}{24}\sum_{d=1}^{24}\sum_{i \in r_d^*} p_{l,h}^{(d)}(i)$ and taking the top~$9$. At each probe step, candidate slots are scored by taking the maximum post-RoPE query--key logit over tokens inside each slot and over the trailing $W = 32$-token window, averaged across the selected heads, to pick the Top-$1.5\%$ rows ($k = 15$ at $1\mathrm{k}$; $k = 30$ at $2\mathrm{k}$), which are re-encoded in a compact $\NumPtwoABufMinTok$--$\NumPtwoABufMaxTok$-token short buffer ($\NumPtwoACompMinX\times$--$\NumPtwoACompMaxX\times$ compression) with FP32 RoPE writeback (\ArmShortKV{}, summarized in \cref{alg:shortkv}). Online \ArmShortKV{} probes inside \thinktag{} at sentence/step breaks (\texttt{min\_gap}${=}32$, \texttt{max\_gap}${=}80$ tok on \textup{\textsc{Qwen3}}; $24$--$64$ on \Magistral{}), triggering a refresh whenever $\ge 2$ of the Top-$1.5\%$ slots are newly selected (capped at $\texttt{max\_events}{=}12$). Refreshed $(K, V)$ slots persist cumulatively in the working cache across triggers, explaining \cref{tab:app-e-p2b}b's $4.55\%$--$6.10\%$ cumulative slots (pooled $\NumPtwoBCumSlotsPct\%$) vs.\ $1.5\%$ per pass.

\cref{tab:app-e-p2a} unifies offline local feasibility, online 12-table evaluation, and exact per-item forward FLOPs (per $S_{\text{q}}$-token forward pass over $S_{\text{past}}$ cached tokens: dense transformer-layer $2 N_{\text{layer}} S_{\text{q}}$ plus final-token LM head + exact causal quadratic attention $4 L_{\text{layers}} (n_q d_h)\,[S_{\text{q}} S_{\text{past}} + S_{\text{q}}(S_{\text{q}} + 1)/2]$), establishing two barriers for training-free external patching:
\begin{enumerate}[label=(\arabic*),leftmargin=1.6em,itemsep=3pt,topsep=3pt]
  \item \textbf{Local routing strength vs.\ online over-triggering:} Locally, static heads carry strong routing signal ($\NumPtwoACalibNineRecallPct\%$ Top-$1.5\%$ recall, $\NumPtwoACalibNineRepairPct\%$ repair, $+\NumPtwoACalibVsUpperPP\pp$ $[24.2, 43.7]$ over \ArmUpperHalf{}, $p = 1.94 \times 10^{-5}$; $\NumPtwoACalibNineCapturePct\%$ of regex $K{+}V$, $p = 0.445$). Online, \ArmShortKV{} halves Hop-2+ misreads ($\NumSecFiveVanErr\% \to \NumPtwoBOnlineErr\%$, $\pholm = 0.0117$) and truncation ($\NumPtwoBVanCapPct\% \to \NumPtwoBOnlineCapPct\%$, $\pholm = 0.0117$), while end-to-end accuracy ($+\NumPtwoBOnlineGainPP\pp$, $\NumPtwoBRescued/\NumPtwoBHarmed$ rescues/harms) reaches $p = \pholm = \NumPtwoBOnlineWilcP$ under cluster Wilcoxon ($p = \NumPtwoBOnlineObuchP$ under cluster McNemar; $95\%$ CI $[+0.52, +7.03]$). Auditing all $\NumPtwoBHarmed$ harmed items across the four models isolates $18$ false refusals, $10$ caps, and $8$ wrong entities, with $27/36$ ($75.0\%$) hitting the $\texttt{max\_events} = 12$ ceiling vs.\ $38/348$ ($10.9\%$) among non-harmed items---directly confirming that late, repeated triggering drives the online harms.
  \item \textbf{Suffix-replay compute dominance:} Retroactive suffix replay takes $77.2$--$286.6$ TFLOPs (exceeding short-buffer re-encoding itself on \QwenEight{}, $\NumPtwoBEightBReplayTflops$ vs.\ $\NumPtwoBEightBReencTflops$~TFLOPs), placing total forward compute at $\NumPtwoBSameLenMinX\times$--$\NumPtwoBSameLenMaxX\times$ same-length \ArmVan{} ($\NumPtwoBCheaperThanFullX\times$ below full \ArmCT{} on \QwenEight{}).
\end{enumerate}

\begin{table}[htbp]
\centering
\caption{\textbf{Unified \ShortKV{} feasibility, online holdout, and forward FLOPs ledger:} (a)~offline feasibility ($\nsamp = \NumTabTwoN, \nclust = \NumTabTwoG$; full context $15.3\mathrm{k}$--$30.1\mathrm{k}$ tok; \texttt{SKV} = \ShortKV{}); (b)~online 12-table holdout ($\nsamp = \NumTabOnePooledN$, 3-endpoint Holm; H2P-1st = hop-2+ first-pass lookup misread rate; pooled ${}^{*}$ denotes $\pholm < 0.05$, per-model $p$-values unadjusted); and (c)~per-item exact forward FLOPs (TFLOPs, incl.\ quadratic attention) vs.\ same-length \ArmVan{} (SL-Van.).}
\label{tab:app-e-p2a}\label{tab:app-e-p2b}\label{tab:app-e-flops}
\footnotesize
\renewcommand{\arraystretch}{1.08}
\setlength{\tabcolsep}{6.0pt}
\begin{tabular}{@{}lccccccc@{}}
\toprule
\multicolumn{8}{@{}l}{\textit{(a) Offline Local Short-Buffer Feasibility ($\nsamp = \NumTabTwoN, \nclust = \NumTabTwoG$; \textup{\texttt{UH}} = UpperHalf, \textup{\texttt{C9}} = Calib9)}} \\
\midrule
Model ($n$) & \makecell{Buf Tok.\\(Comp.)} & \makecell{Top-1.5\% Rec.\\(\texttt{UH}/\texttt{C9})} & \makecell{SKV\\(\texttt{UH})} & \makecell{\textbf{SKV}\\(\texttt{C9},W32)} & \makecell{SKV\\(\texttt{C9},W1)} & \makecell{Regex\\$K{+}V$} & \makecell{ReRead-\\Full} \\
\midrule
\QwenEight{} ($25$)     & $655$ ($23.9\times$) & $24.0/92.0\%$ & $40.0\%$ & $\mathbf{64.0\%}$ & $64.0\%$ & $80.0\%$ & $88.0\%$ \\
\QwenFourteen{} ($25$)  & $650$ ($24.3\times$) & $48.0/96.0\%$ & $40.0\%$ & $\mathbf{76.0\%}$ & $68.0\%$ & $80.0\%$ & $84.0\%$ \\
\QwenThirtyTwo{} ($22$) & $591$ ($26.0\times$) & $22.7/95.5\%$ & $50.0\%$ & $\mathbf{90.9\%}$ & $81.8\%$ & $90.9\%$ & $100.0\%$ \\
\Magistral{} ($25$)     & $808$ ($37.3\times$) & $68.0/100.0\%$ & $64.0\%$ & $\mathbf{100.0\%}$ & $80.0\%$ & $96.0\%$ & $96.0\%$ \\
\midrule
\rowcolor{RowSummary}\textbf{Pooled ($\NumTabTwoN$)} & \makecell{$\mathbf{\NumPtwoABufMinTok\text{--}\NumPtwoABufMaxTok}$\\[-0.5pt]($\NumPtwoACompMinX\text{--}\NumPtwoACompMaxX\times$)} & $41.2/\mathbf{\NumPtwoACalibNineRecallPct\%}$ & $\NumPtwoAUpperHalfRepairPct\%$ & $\mathbf{\NumPtwoACalibNineRepairPct\%}$ & $73.2\%$ & $\NumTabTwoKvAcc\%$ & $\NumTabTwoReReadFullAcc\%$ \\
\bottomrule
\end{tabular}

\vspace{6pt}
\setlength{\tabcolsep}{5.0pt}
\begin{tabular}{@{}lccccccc@{}}
\toprule
\multicolumn{8}{@{}l}{\textit{(b) Online End-to-End Zero-Regex \ShortKV{} ($12$ Held-Out Tables, $\nsamp = 96$/model, Pooled $\nsamp = \NumTabOnePooledN$)}} \\
\midrule
Model ($\ncand$) & \makecell{Acc \%\\(Van${\to}$SKV)} & \makecell{H2P-1st \%\\(Van${\to}$SKV)} & \makecell{Trunc.\ \%\\(Van${\to}$SKV)} & \makecell{Events /\\Slots} & \makecell{Resc./\\Harm.} & \makecell{Acc\\$p_{\mathrm{Wilc}}$} & \makecell{Err\\$p_{\mathrm{swap}}$} \\
\midrule
\QwenEight{} ($1\mathrm{k}$)     & $76.0\!\to\!81.3$ & $6.25\!\to\!3.91$ & $14.6\!\to\!6.3$ & $8.64/6.10\%$ & $18/13$ & $0.227$ & $0.108$ \\
\QwenFourteen{} ($1\mathrm{k}$)  & $85.4\!\to\!88.5$ & $8.57\!\to\!3.11$ & $5.2\!\to\!1.0$  & $7.19/5.24\%$ & $12/9$  & $0.613$ & $0.112$ \\
\QwenThirtyTwo{} ($1\mathrm{k}$) & $85.4\!\to\!88.5$ & $3.47\!\to\!3.37$ & $9.4\!\to\!3.1$  & $8.67/6.04\%$ & $7/4$   & $0.594$ & $0.899$ \\
\Magistral{} ($2\mathrm{k}$)     & $69.8\!\to\!74.0$ & $9.36\!\to\!3.83$ & $5.2\!\to\!6.3$  & $5.71/4.55\%$ & $14/10$ & $0.354$ & $0.049$ \\
\midrule
\rowcolor{RowSummary}\textbf{Pooled ($\NumTabOnePooledN$)} & $\mathbf{\NumSecFiveVanAcc\!\to\!\NumPtwoBOnlineAcc}$ & $\mathbf{\NumSecFiveVanErr\!\to\!\NumPtwoBOnlineErr}$ & $\mathbf{\NumPtwoBVanCapPct\!\to\!\NumPtwoBOnlineCapPct}$ & $\mathbf{\NumPtwoBMeanEvents/\NumPtwoBCumSlotsPct\%}$ & $\mathbf{\NumPtwoBRescued/\NumPtwoBHarmed}$ & $\NumPtwoBOnlineWilcP$ & $\mathbf{\NumPtwoBOnlineErrSwapP}^{*}$ \\
\bottomrule
\end{tabular}

\vspace{6pt}
\setlength{\tabcolsep}{7.2pt}
\begin{tabular}{@{}lccccccc@{}}
\toprule
\multicolumn{8}{@{}l}{\textit{(c) Per-Item Forward FLOPs for Online \ArmShortKV{} (TFLOPs; Highlight: \QwenEight{} Replay $>$ Re-enc.)}} \\
\midrule
Model ($\ncand$) & Prefill & \makecell{Short\\Re-enc.} & \makecell{Suffix\\Replay} & \makecell{Probe /\\Decode} & \makecell{Total\\TFLOPs} & \makecell{SL-Van.\\Total} & \makecell{Total /\\SL-Van.} \\
\midrule
\rowcolor{RowHighlight}\textbf{\QwenEight{} ($1\mathrm{k}$)} & $\mathbf{306.4}$ & $\mathbf{\NumPtwoBEightBReencTflops}$ & $\mathbf{\NumPtwoBEightBReplayTflops}$ & $8.0/19.2$ & $\mathbf{\NumPtwoBEightBTotalTflops}$ & $325.9$ & $\mathbf{1.49\times}$ \\
\QwenFourteen{} ($1\mathrm{k}$)  & $542.3$ & $111.5$ & $99.1$  & $10.6/20.9$ & $784.4$     & $563.5$   & $1.39\times$ \\
\QwenThirtyTwo{} ($1\mathrm{k}$) & $1{,}302.5$ & $323.7$ & $286.6$ & $29.9/70.2$ & $2{,}013.0$ & $1{,}373.7$ & $1.47\times$ \\
\Magistral{} ($2\mathrm{k}$)     & $1{,}670.3$ & $223.6$ & $89.2$  & $12.2/30.4$ & $2{,}025.7$ & $1{,}701.1$ & $1.19\times$ \\
\bottomrule
\end{tabular}
\end{table}

\needspace{13\baselineskip}
\refstepcounter{algbox}\label{alg:shortkv}%
\par\vspace{4pt}\noindent\fcolorbox{black!40}{TraceBodyBg}{%
  \begin{minipage}{\dimexpr\textwidth-2\fboxsep-2\fboxrule\relax}
  \footnotesize
  \textbf{Algorithm~\thealgbox: Zero-Regex \ShortKV{} Routing and RoPE-Restored Sparse $K{+}V$ Refresh (PyTorch-Style).}\vspace{3pt}
  \hrule height 0.4pt \vspace{3pt}
  {\ttfamily\scriptsize
  \begin{tabular}{@{}r@{\hspace{0.8em}}l@{}}
  \textcolor{black!55}{1}  & \textbf{def} sparse\_kv\_refresh(model, kv\_cache, header\_ids, draft\_ids, row\_spans, calib\_heads, top\_frac=0.015): \\
  \textcolor{black!55}{2}  & \hspace{1.2em}\textcolor{black!65}{\# (1) Zero-regex routing via trailing W=32 max post-RoPE logits from 9 calibrated static heads} \\
  \textcolor{black!55}{3}  & \hspace{1.2em}scores = max\_post\_rope\_logit(model, kv\_cache, draft\_ids[-32:], row\_spans, heads=calib\_heads) \\
  \textcolor{black!55}{4}  & \hspace{1.2em}sel\_rows = topk\_rows(scores, k=ceil(top\_frac * len(row\_spans))) \textcolor{black!65}{\# or mentioned rows} \\
  \textcolor{black!55}{5}  & \hspace{1.2em}\textcolor{black!65}{\# (2) Re-encode compact buffer [header, Q+recent-trace lens, selected rows] across all layers} \\
  \textcolor{black!55}{6}  & \hspace{1.2em}buf\_ids, buf\_pos, orig\_pos = pack\_short\_buffer(header\_ids, make\_lens(draft\_ids), sel\_rows) \\
  \textcolor{black!55}{7}  & \hspace{1.2em}buf\_kv = model.prefill(buf\_ids) \textcolor{black!65}{\# all-layer K+V (early + late); zero cache growth} \\
  \textcolor{black!55}{8}  & \hspace{1.2em}\textcolor{black!65}{\# (3) FP32 RoPE phase shift to original indices; cumulative paired K+V writeback} \\
  \textcolor{black!55}{9}  & \hspace{1.2em}\textbf{for} layer \textbf{in} range(model.num\_layers): \\
  \textcolor{black!55}{10} & \hspace{2.4em}k\_rot = rope\_rotate\_fp32(buf\_kv[layer].K[buf\_pos], delta=orig\_pos - buf\_pos) \\
  \textcolor{black!55}{11} & \hspace{2.4em}kv\_cache[layer].K[orig\_pos], kv\_cache[layer].V[orig\_pos] = k\_rot, buf\_kv[layer].V[buf\_pos] \\
  \textcolor{black!55}{12} & \hspace{1.2em}\textcolor{black!65}{\# (4) Replay question suffix + reasoning trace so queries co-align with refreshed keys} \\
  \textcolor{black!55}{13} & \hspace{1.2em}\textbf{return} model.replay\_suffix(kv\_cache, draft\_ids) \\
  \end{tabular}}
  \end{minipage}%
}\par\vspace{6pt}

\needspace{4\baselineskip}
\subsection{\texorpdfstring{\QwenEight{}}{Qwen3-8B} \texttt{Maj@4/8/16} Pareto Comparison and \texorpdfstring{$7/96$}{7/96} Zero-Hit Blind Spots}
\label{app:e-pareto}

\cref{tab:app-e-pareto} compares stateful probes against frozen-cache self-consistency majority voting (\texttt{Maj@k}, $T = 0.6$, \citealp{wang2023selfconsistency}) on the same $12$ held-out $1\mathrm{k}$ tables ($\nsamp = 96$, shared prefill $306.4$ TFLOPs; reporting exact first-$k$ and linear $k/16$ FLOPs). On average accuracy, \texttt{Maj@4} ($\NumMajFourAcc\%$ at $\NumMajFourTflops$ TFLOPs) and \texttt{Maj@8} ($\NumMajEightAcc\%$ at $\NumMajEightTflops$ TFLOPs) Pareto-dominate training-free online \ArmShortKV{} ($81.25\%$ at $\NumPtwoBEightBTotalTflops$ TFLOPs), while full \ArmCT{} reaches $97.92\%$ at $\NumPtwoBEightBFullCtTflops$ TFLOPs ($2.3\times$ \texttt{Maj@16} total FLOPs).

Yet \texttt{Maj@k} plateaus completely at $k = 8 \to 16$ ($88.54\%$), and even an omniscient \texttt{Oracle Pass@16} verifier selecting any correct trajectory among $16$ static rollouts reaches only $89/96$ ($92.71\%$, still $5.21\pp$ below single-rollout full \ArmCT{} at $97.92\%$), because $\NumMajBlindTotal/96$ items are zero-hit static-KV blind spots ($0/16$ rollouts correct; $5/7$ are solved under static KV by all three other models, confirming model-specific quenched disorder rather than item impossibility; \cref{tab:app-e-pareto}b). Stateful KV refresh breaks directly through this static ceiling, unlocking $\NumMajBlindShortKvCured/\NumMajBlindTotal$ blind spots via zero-regex \ArmShortKV{} and $\NumMajBlindCtCured/\NumMajBlindTotal$ via full \ArmCT{} (verbatim Trace~3 in \cref{app:f-traces} for \texttt{w2v2\_hold\_10 q=4}).

\begin{table}[htbp]
\centering
\caption{\textbf{\QwenEight{} compute--accuracy Pareto frontier and zero-hit static-KV blind spots} ($12$ held-out $1\mathrm{k}$ tables, $\nsamp = 96$, shared prefill $306.4$ TFLOPs). Top: compute--accuracy frontier (parentheses show $k/16$ linear-scaled TFLOPs). Bottom: complete inventory of all $\NumMajBlindTotal/96$ \texttt{Maj@16} ($0/16$) blind spots (\texttt{SKV} = Online \ArmShortKV{}, \texttt{CT} = Full \ArmCT{}).}
\label{tab:app-e-pareto}\label{tab:app-e-blindspots}
\footnotesize
\renewcommand{\arraystretch}{1.08}
\setlength{\tabcolsep}{6.2pt}
\begin{tabular}{@{}lccccc@{}}
\toprule
\multicolumn{6}{@{}l}{\textit{(a) Compute--Accuracy Pareto Comparison on \QwenEight{} ($12$ Held-Out $1\mathrm{k}$ Tables, $\nsamp = 96$)}} \\
\midrule
Method & Correct & Acc (\%) & Total TFLOPs (Lin.\ $k/16$) & Inc.\ TFLOPs & Blind ($/7$) \\
\midrule
Static \ArmVan{} (greedy)              & $73/96$ & $76.04$ & $\NumPtwoBEightBVanTflops$ & $26.5$   & $0/7$ \\
Static \texttt{Maj@4} ($T{=}0.6$)      & $84/96$ & $\NumMajFourAcc$ & $\NumMajFourTflops$ ($\NumMajFourLinearTflops$) & $84.2$ & $0/7$ \\
Static \texttt{Maj@8} ($T{=}0.6$)      & $85/96$ & $\NumMajEightAcc$ & $\NumMajEightTflops$ ($\NumMajEightLinearTflops$) & $171.5$ & $0/7$ \\
Static \texttt{Maj@16} ($T{=}0.6$)     & $85/96$ & $\NumMajSixteenAcc$ & $\NumMajSixteenTflops$ & $347.0$ & $0/7$ \\
Static \texttt{Oracle Pass@16} ($T{=}0.6$) & $89/96$ & $92.71$ & $\NumMajSixteenTflops$ & $347.0$ & $0/7$ \\
\addlinespace[2pt]
\rowcolor{RowHighlight}
Online \ArmShortKV{} (zero-regex)      & $78/96$ & $81.25$ & $\NumPtwoBEightBTotalTflops$ & $177.9$ & $\mathbf{\NumMajBlindShortKvCured/\NumMajBlindTotal}$ \\
\ArmCT{} Full Re-encode (upper bound)  & $94/96$ & $97.92$ & $\NumPtwoBEightBFullCtTflops$ & $1{,}191.0$ & $\mathbf{\NumMajBlindCtCured/\NumMajBlindTotal}$ \\
\bottomrule
\end{tabular}

\vspace{6pt}
\setlength{\tabcolsep}{5.2pt}
\begin{tabular}{@{}llcc@{\hspace{2.8em}}llcc@{}}
\toprule
\multicolumn{8}{@{}l}{\textit{(b) All $\NumMajBlindTotal/96$ Zero-Hit Static-KV Blind Spots (\textup{\texttt{w2v2\_hold\_*}}; \ArmVan{}: \nomark{}; \textup{\texttt{Maj@16}}: $0/16$ on every item)}} \\
\midrule
ID (q) & Gold Answer & \texttt{SKV} & \texttt{CT} & ID (q) & Gold Answer & \texttt{SKV} & \texttt{CT} \\
\midrule
\texttt{02} (0) & Geoffrey II, Count of Perche & \yesmark & \yesmark & \texttt{07} (3) & Dorothea Maria of Anhalt & \yesmark & \yesmark \\
\texttt{03} (0) & Stephen III, Duke of Bavaria & \nomark  & \yesmark & \texttt{09} (7) & Wei\ss{}enfels           & \nomark  & \yesmark \\
\texttt{05} (4) & Philip III of France         & \yesmark & \yesmark & \texttt{10} (4) & 20 September 1948        & \yesmark & \yesmark \\
\texttt{06} (2) & John of Gravina              & \yesmark & \nomark  & \multicolumn{2}{@{}l}{\textbf{Total Unlocked (vs.\ $0/7$ static)}} & $\mathbf{\NumMajBlindShortKvCured/7}$ & $\mathbf{\NumMajBlindCtCured/7}$ \\
\bottomrule
\end{tabular}
\end{table}

\FloatBarrier
\needspace{10\baselineskip}
\section{Reproducibility Protocol and Representative Reasoning Traces}
\label{app:repro_traces}\label{app:f}

\subsection{Reproducibility Summary}
\label{app:f-repro}

All code, deterministic analysis scripts, evaluation ledgers, and all ten annotated verbatim reasoning traces are available via \PaperCodeLink; every paper number is recomputed from raw logs into a single-source JSON ledger driving our \LaTeX{} macros and tables.

\paragraph{Models, precision, and decoding.}
Primary evaluations (\cref{sec:scaling,sec:kv_channel,sec:generalization}) use four unmodified open-weight checkpoints in BF16: \QwenEight{}, \QwenFourteen{}, \QwenThirtyTwo{} \citep{yang2025qwen3}, and \Magistral{} (\texttt{Magistral-\allowbreak Small-\allowbreak 2509}; \citealp{mistral2025magistral}); \cref{sec:theory} adds \QwenFour{}, \LlamaEight{} (\texttt{DeepSeek-\allowbreak R1-\allowbreak Distill-\allowbreak Llama-8B}, a \textsc{Llama-3.1-8B}-based distilled reasoning checkpoint; \citealp{guo2025deepseekr1,grattafiori2024llama3}), and \GemmaFour{} (\texttt{E4B/12B/31B-it}; \citealp{gemma2026gemma4}). Unless labeled $T{=}0.6$ (top-$p{=}0.95$) or \texttt{Maj@k} (\cref{app:scaling_stats}, \cref{app:e-pareto}), all runs use greedy decoding (\texttt{do\_sample=False}) with a shared $\texttt{max\_new\_tokens}=3{,}072$ cap per independent question (zero bonus budget; shared prefill cache; $4{,}096$ on the \QwenEight{} online \textsc{MuSiQue} audit in \cref{app:d-musique}, and $128$/$1{,}024$ on surgical continuations) and FP32 RoPE key rotation \citep{su2024roformer} for KV writeback (max logit discrepancy $2.86 \times 10^{-4}$).

\paragraph{Statistics, seeds, and control invariants.}
Following the shared-context clustering principle of \citet{miller2024adding} ($\nclust \in \{12, 24, 37, 47, 80\}$), we compute nonparametric $95\%$ CIs via $20{,}000$-draw cluster bootstrap resampling over tables or passage clusters, while proportion panels in \cref{fig:mechanism}c and \cref{fig:generalization}b report $95\%$ Wilson score intervals. Paired accuracy uses exact dynamic-programming (DP) cluster Wilcoxon \citep{wilcoxon1945} and uncentered cluster-sum McNemar score tests ($Z = \sum_g d_g / \sqrt{\sum_g d_g^2}$ over cluster discordant nets $d_g$, cf.\ \citealp{obuchowski1998comparison}); lookup errors use cluster arm-swap randomization (exact enumeration for $\le 16$ active clusters, and $50{,}000$-draw Monte Carlo with the valid $(b{+}1)/(M{+}1)$ $p$-value bound otherwise; \citealp{phipson2010permutation}); multi-hypothesis families apply step-down Holm--Bonferroni control \citep{holm1979simple}; finite-$\ndist$ Random Energy Model (REM) Monte Carlo uses \texttt{seed=42}. Equal-length table controls hold tokenized prompt length strictly equal ($0$-token difference) and align the eight hop-2 target rows per table ($0$-token offset across all $96/96$ \ArmRep{} items and all non-zero-gap \ArmPad{} segments, and $\le 6$ tokens [$< 0.04\%$ of the $\sim 16\mathrm{k}$-token prompt] only when two target rows sit directly adjacent with zero inter-row gap): \ArmPad{} pads $60$ facts with inert row boilerplate, while \ArmRep{} repeats non-target rows from those $60$ facts (zero new token IDs). Wikipedia prose (\cref{app:d-p1}) presents $20$ or $320$ passages with $0\%$ question--bridge entity overlap. Generation-budget sensitivity (\cref{app:a-controls}) re-runs all $12$ held-out high-load tables at $\texttt{max\_new\_tokens}=8{,}192$, and static-KV masking and post-hoc $\beta$-sharpening baselines (\cref{app:c-p4-baselines}) evaluate the identical $\nsamp = 97$ surgical branches.

\needspace{14\baselineskip}
\subsection{Three Representative Verbatim Reasoning Traces}
\label{app:f-traces}

Below are three side-by-side raw greedy traces (two surgical KV repairs and one frozen-cache blind-spot recovery; zero paraphrasing; whole-word clips marked \texttt{[...]}); all ten annotated traces (including equal-length controls, BCU inflation/contraction, \texttt{NoWait}, trigger cadence, Wikipedia prose, and repeated-relation miscounting) are released via \PaperCodeLink.

\needspace{12\baselineskip}
\noindent\textbf{Trace~1 (\cref{sec:kv_surgery} / \cref{tab:kv_matrix}): Static-KV Misread vs.\ Sparse $K{+}V$ Repair (\Magistral{}).}\nopagebreak[4]\\
{\footnotesize Item: \texttt{w2v2\_\allowbreak{}exp\_\allowbreak{}00 q=4 hop=2} \,|\, Target: \textbf{Baldev Raj Chopra} \,|\, Mentioned: $2/2\mathrm{k}$ rows ($0.10\%$; mean $0.23\%$) \,|\, $\lsplit = 18$}\nopagebreak[4]
\par\vspace{3pt}\noindent{\setlength{\tabcolsep}{5pt}\renewcommand{\arraystretch}{1.10}\begin{tabular}{p{\dimexpr\textwidth-10pt\relax}}
\rowcolor{TraceHeaderBg}\scriptsize\raggedright\rule{0pt}{2.2ex}\textbf{Frozen Surgical Prefix Tail (ending at ``\texttt{ is}'')} --- First, we need to identify the director of Dahleez. Let's look for the relevant fact in the table. Fact: The director of Dahleez is Ravi Chopra. Next, we need to find the father of Ravi Chopra. Let's look for that information. Fact: The father of Ravi Chopra is\rule[-1.0ex]{0pt}{0pt}\tabularnewline
\end{tabular}}
\par\vspace{3pt}\noindent{\setlength{\tabcolsep}{5pt}\renewcommand{\arraystretch}{1.10}\begin{tabular}{p{\dimexpr0.5\textwidth-15pt\relax}p{0pt}p{\dimexpr0.5\textwidth-15pt\relax}}
\cellcolor{TraceFailHdr}\scriptsize\raggedright\rule{0pt}{2.2ex}\textbf{Static \& Single-Half Arms (All failed)}\rule[-0.8ex]{0pt}{0pt} & & \cellcolor{TraceHeaderBg}\scriptsize\raggedright\rule{0pt}{2.2ex}\textbf{Cross-Layer Co-Aligned Arms (Repaired)}\rule[-0.8ex]{0pt}{0pt} \tabularnewline
\cellcolor{TraceBodyBg}\scriptsize\raggedright\rule{0pt}{2.2ex}\texttt{Vanilla} ($-0.08$); \texttt{Late-Layer KV Only} ($-3.58$); \texttt{Early-Layer KV Only} ($-1.13$) --- identical wrong hop-2 continuation (\texttt{K-only}\,/\,\texttt{V-only} likewise fail on $93.8\%$--$95.9\%$ of branches, \cref{tab:app-c-p0b}): \par\vspace{2pt} Yash Chopra. Now, we need to find the date of death of Yash Chopra. Let's look for that information. \par\vspace{1.2pt} Fact: The date of death of Yash Chopra is 21 October 2012. \par\vspace{1.2pt} Final Answer: [21 October 2012]\rule[-1.0ex]{0pt}{0pt} & & \cellcolor{TraceBodyBg}\scriptsize\raggedright\rule{0pt}{2.2ex}\texttt{Early K+V + Late K} ($+1.17$) and \texttt{All-Layer Sparse K+V} ($+2.04$) --- refreshing only the $2$ mentioned rows restores retrieval margin and yields an identical repaired continuation: \par\vspace{2pt} Baldev Raj Chopra. Now, we need to find the date of death of Baldev Raj Chopra. Let's look for that information. \par\vspace{1.2pt} Fact: The date of death of Baldev Raj Chopra is 5 November 2008. \par\vspace{1.2pt} Final Answer: [5 November 2008]\rule[-1.0ex]{0pt}{0pt} \tabularnewline
\end{tabular}}

\vspace{8pt}

\needspace{15\baselineskip}
\noindent\textbf{Trace~2 (\cref{sec:kv_surgery} / \cref{app:c-32b-heads}): \QwenThirtyTwo{} Deep Static-$V$ Poisoning Collapse in \texttt{Early K+V + Late K}.}\nopagebreak[4]\\
{\footnotesize Item: \texttt{w2v2\_\allowbreak{}exp\_\allowbreak{}42 q=0 hop=2} \,|\, Target: \textbf{Mechtild of Nassau} \,|\, Mentioned: $2/1\mathrm{k}$ rows ($0.20\%$) \,|\, $\lsplit = 45$}\nopagebreak[4]
\par\vspace{3pt}\noindent{\setlength{\tabcolsep}{5pt}\renewcommand{\arraystretch}{1.10}\begin{tabular}{p{\dimexpr\textwidth-10pt\relax}}
\rowcolor{TraceHeaderBg}\scriptsize\raggedright\rule{0pt}{2.2ex}\textbf{Frozen Surgical Prefix Tail (ending at ``\texttt{ is}'')} --- [...] there's a fact about the mother of Rudolf II, Count Palatine of the Rhine. Wait, no, I don't see that. Maybe there's another way. Let me check if there's any other information related to Rudolf II. Alternatively, maybe there's a fact about the mother of someone named Rudolf II. Let me scan through the table again. Wait, there's a fact: The mother of Rudolf II, Count Palatine of the Rhine is\rule[-1.0ex]{0pt}{0pt}\tabularnewline
\end{tabular}}
\par\vspace{3pt}\noindent{\setlength{\tabcolsep}{5pt}\renewcommand{\arraystretch}{1.10}\begin{tabular}{p{\dimexpr0.5\textwidth-15pt\relax}p{0pt}p{\dimexpr0.5\textwidth-15pt\relax}}
\cellcolor{TraceFailHdr}\scriptsize\raggedright\rule{0pt}{2.2ex}\texttt{Vanilla} (\textbf{Failed}; $-1.19$; \mbox{$\texttt{L45H11}{=}{-}0.26$}, \mbox{$\texttt{L47}\text{--}\texttt{54}{=}{-}1.30$})\rule[-0.8ex]{0pt}{0pt} & & \cellcolor{TraceHeaderBg}\scriptsize\raggedright\rule{0pt}{2.2ex}\texttt{Early-Layer KV Only} (\textbf{Repaired}; $+1.05$; \mbox{$\texttt{L45H11}{=}{+}2.46$}, \mbox{$\texttt{L47}\text{--}\texttt{54}{=}{+}0.87$})\rule[-0.8ex]{0pt}{0pt} \tabularnewline
\cellcolor{TraceBodyBg}\scriptsize\raggedright\rule{0pt}{2.2ex}Blanche of Anjou. Oh, there it is! So the mother of Rudolf II is Blanche of Anjou. Now, the next step is to find the father of Blanche of Anjou. \par\vspace{1.2pt} Looking for Blanche of Anjou's father. Let me check the facts again. There's a fact: The mother of Blanche of Anjou is... Wait, no, maybe the father. Let me see. Wait, the facts might not directly mention Blanche of Anjou's father. [...]\rule[-1.0ex]{0pt}{0pt} & & \cellcolor{TraceBodyBg}\scriptsize\raggedright\rule{0pt}{2.2ex}Mechtild of Nassau. Oh, there it is! So the mother of Rudolf II is Mechtild of Nassau. Now, the next step is to find the father of Mechtild of Nassau. [...]\rule[-1.0ex]{0pt}{0pt} \tabularnewline
\end{tabular}}
\par\vspace{3pt}\noindent{\setlength{\tabcolsep}{5pt}\renewcommand{\arraystretch}{1.10}\begin{tabular}{p{\dimexpr0.5\textwidth-15pt\relax}p{0pt}p{\dimexpr0.5\textwidth-15pt\relax}}
\cellcolor{TraceFailHdr}\scriptsize\raggedright\rule{0pt}{2.2ex}\texttt{Early K+V + Late K} (\textbf{Failed}; $-6.36$; \mbox{$\texttt{L45H11}{=}{+}9.31$}, \mbox{$\texttt{L47}\text{--}\texttt{54}{=}{-}8.32$})\rule[-0.8ex]{0pt}{0pt} & & \cellcolor{TraceHeaderBg}\scriptsize\raggedright\rule{0pt}{2.2ex}\texttt{All-Layer Sparse K+V} (\textbf{Repaired}; $+5.48$; \mbox{$\texttt{L45H11}{=}{+}9.31$}, \mbox{$\texttt{L47}\text{--}\texttt{54}{=}{+}5.00$})\rule[-0.8ex]{0pt}{0pt} \tabularnewline
\cellcolor{TraceBodyBg}\scriptsize\raggedright\rule{0pt}{2.2ex}Ermengarde de Beaumont. Oh, there it is! So the mother of Rudolf II is Ermengarde de Beaumont. Now, the next step is to find the father of Ermengarde de Beaumont. \par\vspace{1.2pt} Looking for Ermengarde de Beaumont's father. Let me check the facts again. There's a fact: The mother of Ermengarde de Beaumont is... Wait, no, the facts might not mention her father directly. Let me check all the entries again. [...]\rule[-1.0ex]{0pt}{0pt} & & \cellcolor{TraceBodyBg}\scriptsize\raggedright\rule{0pt}{2.2ex}Mechtild of Nassau. Oh, there it is! So the mother of Rudolf II is Mechtild of Nassau. Now, the next step is to find the father of Mechtild of Nassau. [...]\rule[-1.0ex]{0pt}{0pt} \tabularnewline
\end{tabular}}

\vspace{8pt}

\needspace{15\baselineskip}
\noindent\textbf{Trace~3 (\cref{sec:gen_shortkv} / \cref{app:e-pareto}): Frozen-Cache Blind-Spot Recovery (\QwenEight{}, $0/16$ Static \texttt{Maj@16} vs.\ Single-Rollout \ArmShortKV{}).}\nopagebreak[4]\\
{\footnotesize\raggedright Item: \texttt{w2v2\_\allowbreak{}hold\_\allowbreak{}10 q=4} ($1\mathrm{k}$ rows) \,|\, Gold: \textbf{20 September 1948} \,|\, \texttt{Maj@16}: \textbf{0/16} (mean $831.7$ tok) \,|\, Full \ArmCT{}: \textbf{Correct} ($690$ tok)\par}\nopagebreak[4]
\par\vspace{3pt}\noindent{\setlength{\tabcolsep}{5pt}\renewcommand{\arraystretch}{1.10}\begin{tabular}{p{\dimexpr\textwidth-10pt\relax}}
\rowcolor{TraceHeaderBg}\scriptsize\raggedright\rule{0pt}{2.2ex}\textbf{Frozen-Cache \texttt{Maj@16} ($T{=}0.6$, $0/16$ correct; mean $831.7$ \thinktag{} tok):} Majority prediction ``Not available in the provided facts'' ($7/16$), followed by ``Not found in the provided facts'' ($5/16$) and ``Not found in provided facts'' ($1/16$). Sampling over the same stale prefill keys yields $0/16$ correct answers (predominantly abstentions).\rule[-1.0ex]{0pt}{0pt}\tabularnewline
\end{tabular}}
\par\vspace{3pt}\noindent{\setlength{\tabcolsep}{5pt}\renewcommand{\arraystretch}{1.10}\begin{tabular}{p{\dimexpr0.5\textwidth-15pt\relax}p{0pt}p{\dimexpr0.5\textwidth-15pt\relax}}
\cellcolor{TraceFailHdr}\scriptsize\raggedright\rule{0pt}{2.2ex}\ArmVan{} (\textbf{Failed}; $343$ tok; pred: ``Not found in provided facts'')\rule[-0.8ex]{0pt}{0pt} & & \cellcolor{TraceHeaderBg}\scriptsize\raggedright\rule{0pt}{2.2ex}\ArmShortKV{} (\textbf{Cured}; $303$ tok; $7$ events, $6.6\%$ cum.\ slots)\rule[-0.8ex]{0pt}{0pt} \tabularnewline
\cellcolor{TraceBodyBg}\scriptsize\raggedright\rule{0pt}{2.2ex}Okay, let's tackle this question. The user is asking for the date of birth of the father of the director of Kajraare. \par\vspace{1.2pt} First, I need to find out who the director of Kajraare is. Looking through the facts provided, I see one that says: ``The director of Kajraare is M. Krishnan Nair.'' So, the director is M. Krishnan Nair. \par\vspace{1.2pt} Next, I need to find the father of M. Krishnan Nair. Wait, the facts don't directly mention the father of M. Krishnan Nair. Hmm, maybe I need to check if there's any other information related to him. Let me scan through the list again. \par\vspace{1.2pt} Looking through the facts, I don't see any entries that mention the father of M. Krishnan Nair. The facts provided include various relationships like fathers, directors, dates of birth, etc., but not specifically about M. Krishnan Nair's father. \par\vspace{1.2pt} Wait, maybe I missed something. Let me check again. The facts include things like ``The father of Robert I is Robert II of France,'' but that's about a different person. There's also ``The father of Alan Rufus is Odo, Count of Penthi\`{e}vre,'' but again, not related to M. Krishnan Nair. [...]\rule[-1.0ex]{0pt}{0pt} & & \cellcolor{TraceBodyBg}\scriptsize\raggedright\rule{0pt}{2.2ex}Okay, let's tackle this question. The user is asking for the date of birth of the father of the director of Kajraare. \par\vspace{1.2pt} First, I need to find out who the director of Kajraare is. Let me look through the facts provided. Scanning the list, I see: ``The director of Kajraare is Pooja Bhatt.'' So the director is Pooja Bhatt. \par\vspace{1.2pt} Next, I need to find the father of Pooja Bhatt. Wait, the facts mention ``The father of [someone] is [someone else].'' Let me check if there's a fact that states the father of Pooja Bhatt. \par\vspace{1.2pt} Looking through the list again, I find: ``The father of Pooja Bhatt is Mahesh Bhatt.'' So Mahesh Bhatt is the father of Pooja Bhatt. \par\vspace{1.2pt} Now, the question is asking for the date of birth of Mahesh Bhatt. Let me check if there's a fact about the date of birth of Mahesh Bhatt. \par\vspace{1.2pt} Looking through the facts, I see: ``The date of birth of Mahesh Bhatt is 20 September 1948.'' \par\vspace{1.2pt} So putting it all together: The director of Kajraare is Pooja Bhatt, her father is Mahesh Bhatt, and Mahesh Bhatt was born on 20 September 1948. Therefore, the answer should be that date.\rule[-1.0ex]{0pt}{0pt} \tabularnewline
\end{tabular}}\par

\end{document}